\documentclass{article} 
\usepackage{iclr2027_conference,times}

\definecolor{alpsrow}{rgb}{0.91,0.91,0.98}
\newcommand{\geo}{ALPS-geo}

\usepackage{amsmath,amsfonts,bm}

\def\eqref#1{equation~\ref{#1}}

\def\1{\bm{1}}

\DeclareMathAlphabet{\mathsfit}{\encodingdefault}{\sfdefault}{m}{sl}
\SetMathAlphabet{\mathsfit}{bold}{\encodingdefault}{\sfdefault}{bx}{n}

\usepackage{graphicx}
\usepackage{tikz}
\usetikzlibrary{patterns,arrows.meta,decorations.pathreplacing,plotmarks,shapes.geometric}
\usepackage{hyperref}
\usepackage{url}
\usepackage[capitalize]{cleveref}
\usepackage{booktabs}
\crefname{section}{Sec.}{Secs.}
\Crefname{section}{Section}{Sections}
\Crefname{table}{Table}{Tables}
\crefname{table}{Tab.}{Tabs.}
\Crefname{figure}{Figure}{Figures}
\crefname{figure}{Fig.}{Figs.}
\crefname{appendix}{App.}{Apps.}
\Crefname{appendix}{Appendix}{Appendices}
\crefname{appendixsubsection}{App.}{Apps.}
\Crefname{appendixsubsection}{Appendix}{Appendices}
\usepackage{multirow}

\usepackage{colortbl}
\usepackage{xspace}
\usepackage{tabularx}

\newcolumntype{C}{>{\centering\arraybackslash}X}
\newcolumntype{Y}{>{\centering\arraybackslash}X}
\newcolumntype{L}{>{\raggedright\arraybackslash}X}

\definecolor{highlight}{RGB}{230, 230, 255}

\newcommand{\ie}{\textit{i.e.}}
\newcommand{\eg}{\textit{e.g.}}

\definecolor{orange}{HTML}{D55E00}
\definecolor{blue}{HTML}{0072B2}
\definecolor{green}{HTML}{009E73}
\definecolor{pink}{HTML}{CC79A7}
\definecolor{cyan}{HTML}{56B4E9}
\definecolor{yellow}{HTML}{B79F00}
\definecolor{red}{HTML}{C43C39}
\definecolor{gray}{HTML}{536B7E}

\usepackage{amsthm}

\theoremstyle{definition}
\newtheorem{definition}{Definition}
\theoremstyle{plain}
\newtheorem{proposition}{Proposition}
\newtheorem{corollary}{Corollary}

\title{Same Budget, Different Learner: Schedule Gap in Active Learning}

 \author{%
Julia Machnio$^{1,}$\thanks{Equal contribution.} \quad
Dustin Carrión-Ojeda$^{2,3,}$\footnotemark[1] \quad
Simone Schaub-Meyer$^{2,3}$ \\
\textbf{Mads Nielsen$^{1}$} \quad
\textbf{Mostafa Mehdipour Ghazi$^{1}$} \\[4pt]
$^{1}$Pioneer Centre for AI, University of Copenhagen \\
$^{2}$Technical University of Darmstadt \\
$^{3}$hessian.AI \\[2pt]
{\small\texttt{\{juma,madsn,ghazi\}@di.ku.dk}} \\
{\small\texttt{\{dustin.carrion,simone.schaub\}@visinf.tu-darmstadt.de}}
}

\iclrfinalcopy 
\begin{document}

\maketitle

\begin{abstract}
Active learning (AL) aims to reduce labeling effort by selecting examples for annotation. 
AL methods are commonly compared by accuracy at the same annotation budget. 
However, many small acquisition batches or a few large ones can reach the same budget with different model updates and potentially different accuracies.
We study this schedule dependence in Deep AL by defining the schedule gap, which measures the average accuracy difference between acquisition schedules at shared cumulative budgets.
Across ten methods and five natural and medical image classification datasets, the mean schedule gap ranges from $1.42\%$ to $4.26\%$, and methods with low schedule sensitivity do not necessarily achieve the strongest predictive performance.
Motivated by this observation, we introduce ALPS, a scheduler that distributes each acquisition batch across representativeness, coverage, and uncertainty using the estimated learner state. 
ALPS achieves the highest average predictive performance while maintaining a mean schedule gap of $1.78\%$, with its largest gains on the medical imaging datasets. 
Our results show that cumulative budget reflects acquired supervision, but does not fully characterize the learner state or which acquisition strategy is most useful next.


\end{abstract}
\section{Introduction} \label{sec:introduction}

Active learning (AL) aims to achieve strong predictive performance with as few annotations as possible by selecting which examples to label~\citep{settles:2011:theories,li:2025:survey}. 
AL acquisition methods are therefore commonly compared through learning curves that report accuracy against the cumulative number of acquired labels~\citep{bae:2025:uncertainty,yehuda:2022:active,machnio:2025:label}. 
Comparing methods at the same cumulative budget makes annotation cost explicit, but does not capture the learning trajectory leading to that budget, \ie, the sequence of acquisitions and model updates.

\begin{figure}[t]
\centering

\begingroup


\def\panelAWidth{4.74}
\def\panelBWidth{5.08}
\def\panelCWidth{6.28}
\def\panelLabelInset{0.12}
\def\figureHeight{5.67}
\def\panelShift{-4.15}

\pgfmathsetmacro{\panelBStart}{\panelAWidth}
\pgfmathsetmacro{\panelCStart}{\panelAWidth+\panelBWidth}
\pgfmathsetmacro{\figureWidth}{\panelAWidth+\panelBWidth+\panelCWidth}

\colorlet{bten}{blue}
\colorlet{bhundred}{green}

\def\labelFont{\fontsize{7}{8}\selectfont}
\def\blockFont{\fontsize{6}{7}\selectfont}
\def\axisFont{\fontsize{7}{8}\selectfont}
\def\headingFont{\fontsize{8}{9}\selectfont\bfseries}
\def\panelFont{\fontsize{8}{9}\selectfont\bfseries}
\def\resultFont{\fontsize{6.5}{7.5}\selectfont}

\def\curveWidth{0.95pt}
\def\axisWidth{0.45pt}
\def\arrowWidth{0.5pt}
\def\smallDot{0.75pt}
\def\largeDot{1.85pt}


\def\axisXMin{0}
\def\axisXMax{5000}
\def\axisYMin{0}
\def\axisYMax{100}

\def\plotBottom{2.03}
\def\plotHeight{3.10}
\def\plotBLeft{4.99}
\def\plotBWidth{3.55}

\def\legendX{5.08}
\def\legendY{4.82}
\def\gapLabelX{7.72}
\def\gapLabelY{4.91}

\def\zoomBudgetLeft{2150}
\def\zoomBudgetRight{3200}
\def\zoomAccuracyLow{55}
\def\zoomAccuracyHigh{75}

\def\insetLeft{4.28}
\def\insetRight{8.74}
\def\insetBottom{0.08}
\def\insetTop{1.28}
\def\cadenceSmallY{0.92}
\def\cadenceLargeY{0.34}
\def\sharedBudgetPositions{5.28,6.31,7.35,8.42}


\def\traditionalY{4.56}
\def\traditionalBlockWidth{0.98}
\def\traditionalBlockHeight{0.74}

\def\tradPoolX{9.61}
\def\tradFixedX{10.86}
\def\tradBatchX{12.11}
\def\tradModelX{13.36}


\def\ResultWidth{5.15}
\def\ResultHeight{3.80}
\def\ResultXMin{-0.3}
\def\ResultXMax{6.3}
\def\ResultYMin{-0.3}
\def\ResultYMax{7.3}


\newcommand{\TeaserMethodData}[4]{%
  \expandafter\def\csname TeaserFamily#1\endcsname{#2}%
  \expandafter\edef\csname TeaserMeanAulc#1\endcsname{#3}%
  \expandafter\edef\csname TeaserMeanGap#1\endcsname{#4}%
}

\TeaserMethodData{ALPS}{5}{0.956938}{1.422240}
\TeaserMethodData{ALPS-val}{6}{0.000000}{1.182667}
\TeaserMethodData{BADGE}{3}{0.741354}{2.876667}
\TeaserMethodData{TypiClust}{1}{4.442084}{2.366334}
\TeaserMethodData{UHerding}{3}{2.891980}{2.687667}
\TeaserMethodData{Random}{4}{2.676979}{1.373333}
\TeaserMethodData{CoreSet}{1}{3.503750}{2.193000}
\TeaserMethodData{Margin}{2}{3.158959}{5.674667}
\TeaserMethodData{Uncertainty}{2}{3.181875}{5.436000}
\TeaserMethodData{Entropy}{2}{4.460833}{6.389000}
\TeaserMethodData{TCM}{3}{1.316236}{1.987491}


\def\BadgeTenPath{(0.00199475,0.08075267) -- (0.01199578,0.17701148) -- (0.02199656,0.23052620) -- (0.03199966,0.26554972) -- (0.04200070,0.29314593) -- (0.05200173,0.33043663) -- (0.06199410,0.34617697) -- (0.07199501,0.37510931) -- (0.08199604,0.39408414) -- (0.09199695,0.41043814) -- (0.10199785,0.43150483) -- (0.11199889,0.44351186) -- (0.12200199,0.45897105) -- (0.13200290,0.46257138) -- (0.14199539,0.47768597) -- (0.15199630,0.48408545) -- (0.16199734,0.50013414) -- (0.17199824,0.51248577) -- (0.18199915,0.52404542) -- (0.19200018,0.53831055) -- (0.20200109,0.54559580) -- (0.21199565,0.55871525) -- (0.22199669,0.56977914) -- (0.23199759,0.57275367) -- (0.24199863,0.58364223) -- (0.25199940,0.59488444) -- (0.26200044,0.59541346) -- (0.27200147,0.60848757) -- (0.28200225,0.61639856) -- (0.29199695,0.62377753) -- (0.30199785,0.62670672) -- (0.31199889,0.63226888) -- (0.32199979,0.64035824) -- (0.33200070,0.65444500) -- (0.34200173,0.67017325) -- (0.35200277,0.66732870) -- (0.36199514,0.67137635) -- (0.37199604,0.67333823) -- (0.38199915,0.68279693) -- (0.39200018,0.68613729) -- (0.40200109,0.69541762) -- (0.41200199,0.69848893) -- (0.42200303,0.70501842) -- (0.43200406,0.71088893) -- (0.44199643,0.71328610) -- (0.45199734,0.71698011) -- (0.46199837,0.72346425) -- (0.47200135,0.72439533) -- (0.48200238,0.73600332) -- (0.49200329,0.73671371) -- (0.50200432,0.74337321) -- (0.51199669,0.74991478) -- (0.52199772,0.75578227) -- (0.53199863,0.75848779) -- (0.54199966,0.76390788) -- (0.55200044,0.77479340) -- (0.56200354,0.78186704) -- (0.57200458,0.77799467) -- (0.58200561,0.78395888) -- (0.59199798,0.78849326) -- (0.60199889,0.79688790) -- (0.61199992,0.79867143) -- (0.62200096,0.80640405) -- (0.63200173,0.80453892) -- (0.64200277,0.81467174) -- (0.65200587,0.81240455) -- (0.66199837,0.82400045) -- (0.67199928,0.82760075) -- (0.68200018,0.83652742) -- (0.69200122,0.84098017) -- (0.70200212,0.84279696) -- (0.71200303,0.84733134) -- (0.72200406,0.84773337) -- (0.73200510,0.85231611) -- (0.74199966,0.85431125) -- (0.75200057,0.85458330) -- (0.76200147,0.86395739) -- (0.77200238,0.86773603) -- (0.78200354,0.87101892) -- (0.79200445,0.87227041) -- (0.80200510,0.87355816) -- (0.81199772,0.88107011) -- (0.82200070,0.87827090) -- (0.83200186,0.88222487) -- (0.84200277,0.88844906) -- (0.85200367,0.88636021) -- (0.86200484,0.88848533) -- (0.87200574,0.89386914) -- (0.88200639,0.89538060) -- (0.89199902,0.89449489) -- (0.90199992,0.89915925) -- (0.91200290,0.89996335) -- (0.92200406,0.90417729) -- (0.93200497,0.90941903) -- (0.94200613,0.90768388) -- (0.95200678,0.91324604) -- (0.96200768,0.91427384) -- (0.97200031,0.91302236) -- (0.98200122,0.91195829) -- (0.99200212,0.92191275) -- (1.00000000,0.91808876)}
\def\BadgeHundredPath{(0.01999353,0.21936858) -- (0.03999754,0.30879253) -- (0.05999948,0.35061762) -- (0.08000129,0.39275105) -- (0.09999470,0.41212796) -- (0.11999664,0.43404412) -- (0.14000065,0.44946401) -- (0.16000259,0.46710575) -- (0.17999599,0.49630715) -- (0.19999793,0.50688736) -- (0.22000194,0.51599237) -- (0.23999547,0.53009126) -- (0.25999728,0.54266661) -- (0.27999922,0.56101874) -- (0.30000103,0.56942544) -- (0.31999664,0.58315855) -- (0.33999858,0.59293470) -- (0.36000052,0.60039826) -- (0.38000233,0.61271364) -- (0.39999793,0.62360216) -- (0.41999987,0.62892552) -- (0.44000181,0.64040358) -- (0.46000362,0.65115003) -- (0.47999909,0.65666385) -- (0.50000116,0.66351375) -- (0.52000298,0.66381906) -- (0.54000492,0.67546335) -- (0.55999832,0.68911487) -- (0.58000233,0.69443823) -- (0.60000427,0.69929302) -- (0.61999767,0.70910539) -- (0.63999961,0.72013301) -- (0.66000362,0.72547147) -- (0.68000556,0.73195262) -- (0.69999897,0.74155340) -- (0.72000091,0.74661981) -- (0.74000259,0.75609062) -- (0.76000673,0.76275010) -- (0.78000026,0.77186721) -- (0.80000233,0.77408604) -- (0.82000388,0.78213909) -- (0.84000802,0.79058210) -- (0.86000155,0.79084207) -- (0.88000336,0.79421868) -- (0.90000517,0.79662794) -- (0.91999871,0.80413687) -- (0.94000285,0.81595951) -- (0.96000466,0.81840202) -- (0.98000647,0.82782444) -- (1.00000000,0.82862854)}
\def\BadgeGapPolygon{(0.00199475,0.08075267) -- (0.01199578,0.17701148) -- (0.02199656,0.23052620) -- (0.03199966,0.26554972) -- (0.04200070,0.29314593) -- (0.05200173,0.33043663) -- (0.06199410,0.34617697) -- (0.07199501,0.37510931) -- (0.08199604,0.39408414) -- (0.09199695,0.41043814) -- (0.10199785,0.43150483) -- (0.11199889,0.44351186) -- (0.12200199,0.45897105) -- (0.13200290,0.46257138) -- (0.14199539,0.47768597) -- (0.15199630,0.48408545) -- (0.16199734,0.50013414) -- (0.17199824,0.51248577) -- (0.18199915,0.52404542) -- (0.19200018,0.53831055) -- (0.20200109,0.54559580) -- (0.21199565,0.55871525) -- (0.22199669,0.56977914) -- (0.23199759,0.57275367) -- (0.24199863,0.58364223) -- (0.25199940,0.59488444) -- (0.26200044,0.59541346) -- (0.27200147,0.60848757) -- (0.28200225,0.61639856) -- (0.29199695,0.62377753) -- (0.30199785,0.62670672) -- (0.31199889,0.63226888) -- (0.32199979,0.64035824) -- (0.33200070,0.65444500) -- (0.34200173,0.67017325) -- (0.35200277,0.66732870) -- (0.36199514,0.67137635) -- (0.37199604,0.67333823) -- (0.38199915,0.68279693) -- (0.39200018,0.68613729) -- (0.40200109,0.69541762) -- (0.41200199,0.69848893) -- (0.42200303,0.70501842) -- (0.43200406,0.71088893) -- (0.44199643,0.71328610) -- (0.45199734,0.71698011) -- (0.46199837,0.72346425) -- (0.47200135,0.72439533) -- (0.48200238,0.73600332) -- (0.49200329,0.73671371) -- (0.50200432,0.74337321) -- (0.51199669,0.74991478) -- (0.52199772,0.75578227) -- (0.53199863,0.75848779) -- (0.54199966,0.76390788) -- (0.55200044,0.77479340) -- (0.56200354,0.78186704) -- (0.57200458,0.77799467) -- (0.58200561,0.78395888) -- (0.59199798,0.78849326) -- (0.60199889,0.79688790) -- (0.61199992,0.79867143) -- (0.62200096,0.80640405) -- (0.63200173,0.80453892) -- (0.64200277,0.81467174) -- (0.65200587,0.81240455) -- (0.66199837,0.82400045) -- (0.67199928,0.82760075) -- (0.68200018,0.83652742) -- (0.69200122,0.84098017) -- (0.70200212,0.84279696) -- (0.71200303,0.84733134) -- (0.72200406,0.84773337) -- (0.73200510,0.85231611) -- (0.74199966,0.85431125) -- (0.75200057,0.85458330) -- (0.76200147,0.86395739) -- (0.77200238,0.86773603) -- (0.78200354,0.87101892) -- (0.79200445,0.87227041) -- (0.80200510,0.87355816) -- (0.81199772,0.88107011) -- (0.82200070,0.87827090) -- (0.83200186,0.88222487) -- (0.84200277,0.88844906) -- (0.85200367,0.88636021) -- (0.86200484,0.88848533) -- (0.87200574,0.89386914) -- (0.88200639,0.89538060) -- (0.89199902,0.89449489) -- (0.90199992,0.89915925) -- (0.91200290,0.89996335) -- (0.92200406,0.90417729) -- (0.93200497,0.90941903) -- (0.94200613,0.90768388) -- (0.95200678,0.91324604) -- (0.96200768,0.91427384) -- (0.97200031,0.91302236) -- (0.98200122,0.91195829) -- (0.99200212,0.92191275) -- (1.00000000,0.91808876) -- (1.00000000,0.82862854) -- (0.98000647,0.82782444) -- (0.96000466,0.81840202) -- (0.94000285,0.81595951) -- (0.91999871,0.80413687) -- (0.90000517,0.79662794) -- (0.88000336,0.79421868) -- (0.86000155,0.79084207) -- (0.84000802,0.79058210) -- (0.82000388,0.78213909) -- (0.80000233,0.77408604) -- (0.78000026,0.77186721) -- (0.76000673,0.76275010) -- (0.74000259,0.75609062) -- (0.72000091,0.74661981) -- (0.69999897,0.74155340) -- (0.68000556,0.73195262) -- (0.66000362,0.72547147) -- (0.63999961,0.72013301) -- (0.61999767,0.70910539) -- (0.60000427,0.69929302) -- (0.58000233,0.69443823) -- (0.55999832,0.68911487) -- (0.54000492,0.67546335) -- (0.52000298,0.66381906) -- (0.50000116,0.66351375) -- (0.47999909,0.65666385) -- (0.46000362,0.65115003) -- (0.44000181,0.64040358) -- (0.41999987,0.62892552) -- (0.39999793,0.62360216) -- (0.38000233,0.61271364) -- (0.36000052,0.60039826) -- (0.33999858,0.59293470) -- (0.31999664,0.58315855) -- (0.30000103,0.56942544) -- (0.27999922,0.56101874) -- (0.25999728,0.54266661) -- (0.23999547,0.53009126) -- (0.22000194,0.51599237) -- (0.19999793,0.50688736) -- (0.17999599,0.49630715) -- (0.16000259,0.46710575) -- (0.14000065,0.44946401) -- (0.11999664,0.43404412) -- (0.09999470,0.41212796) -- (0.08000129,0.39275105) -- (0.05999948,0.35061762) -- (0.03999754,0.30879253) -- (0.01999353,0.21936858)}


\tikzset{
  teaser axis/.style={draw=black,line width=\axisWidth},
  teaser flow/.style={->,draw=black,line width=\arrowWidth},
  teaser block/.style={
    draw=blue!100,
    fill=blue!15,
    line width=.5pt,
    rounded corners=1.6pt
  },
  teaser orange block/.style={
    draw=orange,
    fill=orange!15,
    line width=.75pt,
    rounded corners=2pt
  },
  teaser orange subblock/.style={
    draw=orange,
    fill=orange!15,
    line width=.45pt,
    rounded corners=1.5pt
  },
  traditional block/.style={
    teaser block,
    minimum width=\traditionalBlockWidth cm,
    minimum height=\traditionalBlockHeight cm,
    font=\blockFont,
    align=center
  },
  traditional green block/.style={
    traditional block,
    draw=green,
    fill=green!15,
    line width=.6pt
  },
  alps block/.style={
    teaser block,
    minimum width=1.15cm,
    minimum height=0.64cm,
    font=\blockFont,
    align=center
  },
  alps state block/.style={
    traditional green block,
    minimum width=1.15cm,
    minimum height=0.64cm,
    font=\blockFont\bfseries,
    align=center
  },
  allocation subblock/.style={
    teaser orange subblock,
    minimum width=0.8cm,
    minimum height=0.45cm,
    font=\blockFont\bfseries,
    align=center
  },
  result grid/.style={
    black!14,
    dash pattern=on 2pt off 3pt,
    line width=.35pt
  },
  result frame/.style={
    black!45,
    line width=.4pt
  },
  result label/.style={
    font=\resultFont,
    inner sep=.6pt,
    text=black,
    fill=white,
    fill opacity=.9,
    text opacity=1
  }
}

\newcommand{\PanelTag}[2]{%
  \node[font=\panelFont,anchor=north west]
    at ({#1+\panelLabelInset},\figureHeight+0.05) {(#2)};%
}

\newcommand{\SetResultFamilyStyle}[1]{%
  \ifcase#1\relax
  \or \def\ResultMark{triangle*}\def\ResultColor{green}%
  \or \def\ResultMark{*}\def\ResultColor{blue}%
  \or \def\ResultMark{square*}\def\ResultColor{pink}%
  \or \def\ResultMark{diamond*}\def\ResultColor{red}%
  \fi
}

\newcommand{\TeaserPoint}[4]{%
  \edef\ResultFamily{\csname TeaserFamily#1\endcsname}%
  \edef\ResultAulc{\csname TeaserMeanAulc#1\endcsname}%
  \edef\ResultGap{\csname TeaserMeanGap#1\endcsname}%
  \pgfmathsetmacro{\xx}{%
    \ResultWidth*(\ResultAulc-\ResultXMin)/(\ResultXMax-\ResultXMin)
  }%
  \pgfmathsetmacro{\yy}{%
    \ResultHeight*(\ResultGap-\ResultYMin)/(\ResultYMax-\ResultYMin)
  }%
    \ifnum\ResultFamily>4
    \ifnum\ResultFamily=5 \def\StarFill{orange}\else \def\StarFill{white}\fi
    \node[
      star,
      star points=5,
      star point ratio=2.25,
      minimum size=9pt,
      inner sep=0pt,
            draw=orange,
      line width=.6pt,
      fill=\StarFill
    ] at (\xx,\yy) {};%
    \node[
      result label,
      anchor=#4,
      text=orange,
      font=\resultFont\bfseries
    ] at ([xshift=#2mm,yshift=#3mm]\xx,\yy) {#1};%
  \else
    \SetResultFamilyStyle{\ResultFamily}%
    \draw[draw=\ResultColor,fill=\ResultColor]
      plot[
        only marks,
        mark=\ResultMark,
        mark size=3pt
      ] coordinates {(\xx,\yy)};%
    \node[result label,anchor=#4]
      at ([xshift=#2mm,yshift=#3mm]\xx,\yy) {#1};%
  \fi
}


\newcommand{\DrawScheduleSensitivityPanel}{%
  \begin{scope}[xshift=\panelShift cm]

    \begin{scope}[
      shift={(\plotBLeft,\plotBottom)},
      x=\plotBWidth cm,
      y=\plotHeight cm
    ]
      \draw[teaser axis] (0,1)--(0,0)--(1.03,0);

      \foreach \value/\lab in {
        0/0,
        1000/1K,
        2000/2K,
        3000/3K,
        4000/4K,
        5000/5K
      } {
        \pgfmathsetmacro{\xx}{(\value-\axisXMin)/(\axisXMax-\axisXMin)}%
        \draw[teaser axis] (\xx,0)--(\xx,-.023);
        \node[font=\axisFont,anchor=north] at (\xx,-.04) {\lab};
      }

      \foreach \lab in {0,20,40,60,80,100} {
        \pgfmathsetmacro{\yy}{(\lab-\axisYMin)/(\axisYMax-\axisYMin)}%
        \draw[teaser axis] (0,\yy)--(-.020,\yy);
        \node[font=\axisFont,anchor=east] at (-.030,\yy) {\lab};
      }

      \pgfmathsetmacro{\pathXShift}{%
        -\axisXMin/(\axisXMax-\axisXMin)*\plotBWidth
      }%
      \pgfmathsetmacro{\pathXScale}{5000/(\axisXMax-\axisXMin)}%
      \pgfmathsetmacro{\pathYShift}{%
        (10-\axisYMin)/(\axisYMax-\axisYMin)*\plotHeight
      }%
      \pgfmathsetmacro{\pathYScale}{75/(\axisYMax-\axisYMin)}%

      \begin{scope}[
        xshift=\pathXShift cm,
        xscale=\pathXScale,
        yshift=\pathYShift cm,
        yscale=\pathYScale
      ]
        \begin{scope}
          \clip (.02,-.14) rectangle (1,1.2);
          \path[fill=orange!4] \BadgeGapPolygon -- cycle;
          \path[
            pattern=north east lines,
            pattern color=orange!75
          ] \BadgeGapPolygon -- cycle;
        \end{scope}

        \draw[bten,line width=\curveWidth,line join=round] \BadgeTenPath;
        \draw[bhundred,line width=\curveWidth,line join=round] \BadgeHundredPath;
      \end{scope}
    \end{scope}

    \node at (6.74,1.48) {Cumulative labels};
    \node[rotate=90] at (4.43,3.58) {Test accuracy (\%)};

    \draw[
      draw=gray!55,
      fill=white,
      line width=.4pt,
      rounded corners=1pt
    ] (\legendX,\legendY-.27)
      rectangle
      (\legendX+1.9,\legendY+.31);

    \draw[bten,line width=\curveWidth]
      (\legendX+.12,\legendY+.13)--(\legendX+.49,\legendY+.13);
    \node[anchor=west]
      at (\legendX+.56,\legendY+.13) {$b^{\pi_1}=10$};

    \draw[bhundred,line width=\curveWidth]
      (\legendX+.12,\legendY-.11)--(\legendX+.49,\legendY-.11);
    \node[anchor=west]
      at (\legendX+.56,\legendY-.11) {$b^{\pi_2}=100$};

    \node[font=\resultFont]
      at (\gapLabelX,\gapLabelY-.10) {Schedule gap};
    \draw[
      teaser flow,
      orange,
      rounded corners=1pt
    ] (8.4,4.82)--(8.74,4.82)--(8.74,4.38)--(8.52,4.38);

    \pgfmathsetmacro{\zoomLeft}{%
      \plotBLeft+\plotBWidth*(\zoomBudgetLeft-\axisXMin)/(\axisXMax-\axisXMin)
    }%
    \pgfmathsetmacro{\zoomRight}{%
      \plotBLeft+\plotBWidth*(\zoomBudgetRight-\axisXMin)/(\axisXMax-\axisXMin)
    }%
    \pgfmathsetmacro{\zoomBottom}{%
      \plotBottom+\plotHeight*(\zoomAccuracyLow-\axisYMin)/(\axisYMax-\axisYMin)
    }%
    \pgfmathsetmacro{\zoomTop}{%
      \plotBottom+\plotHeight*(\zoomAccuracyHigh-\axisYMin)/(\axisYMax-\axisYMin)
    }%

    \draw[gray,dashed,line width=.65pt]
      (\zoomLeft,\zoomBottom) rectangle (\zoomRight,\zoomTop);
    \draw[gray,dashed,line width=.65pt]
      (\zoomLeft,\zoomBottom)--(\insetLeft,\insetTop)
      (\zoomRight,\zoomBottom)--(\insetRight,\insetTop);
    \draw[gray,dashed,line width=.65pt]
      (\insetLeft,\insetBottom) rectangle (\insetRight,\insetTop);

    \node[text=bten,font=\blockFont,anchor=west]
      at (4.31,\cadenceSmallY) {$b{=}10$};
    \node[text=bhundred,font=\blockFont,anchor=west]
      at (4.31,\cadenceLargeY) {$b{=}100$};

    \draw[bten!70,line width=.45pt]
      (5.28,\cadenceSmallY)--(8.42,\cadenceSmallY);
    \draw[bhundred!70,line width=.45pt]
      (5.28,\cadenceLargeY)--(8.42,\cadenceLargeY);

    \foreach \left/\right in {
      5.28/6.31,
      6.31/7.35,
      7.35/8.42
    } {
      \foreach \i in {1,...,9} {
        \pgfmathsetmacro{\dotX}{\left+(\right-\left)*\i/10}%
        \fill[bten] (\dotX,\cadenceSmallY) circle (\smallDot);
      }
    }

    \foreach \xx in \sharedBudgetPositions {
      \fill[bten] (\xx,\cadenceSmallY) circle (\smallDot);
      \fill[bhundred] (\xx,\cadenceLargeY) circle (\largeDot);
      \draw[<->,black,line width=.45pt]
        (\xx,\cadenceLargeY+.10)--(\xx,\cadenceSmallY-.07);
      \node[anchor=west,font=\labelFont\bfseries]
        at (\xx+.005,.64) {$B$};
    }

  \end{scope}
}

\newcommand{\DrawAdaptiveAcquisitionPanel}{%
  \begin{scope}[xshift=\panelShift cm]

    \node[anchor=west,font=\headingFont]
      at (9.07,5.25) {Traditional active learning (AL)};

    \node[traditional block]
      at (\tradPoolX,\traditionalY) {Unlabeled\\set};
    \node[traditional green block]
      at (\tradFixedX,\traditionalY) {Fixed\\rule};
    \node[traditional block]
      at (\tradBatchX,\traditionalY) {Selected\\batch};
    \node[traditional block]
      at (\tradModelX,\traditionalY) {Update\\model};

    \foreach \left/\right in {
      10.09/10.37,
      11.35/11.63,
      12.60/12.88
    } {
      \draw[teaser flow] (\left,\traditionalY)--(\right,\traditionalY);
    }

    \node at (11.46,3.88) {One objective throughout};

    \draw[gray!45,dashed,line width=.6pt]
      (9.04,3.52)--(13.88,3.52);

    \node[anchor=west,font=\headingFont]
      at (9.07,3.20) {ALPS (ours)};

    \node[alps block] at (9.68,2.60) {Unlabeled\\set};
    \draw[teaser flow] (9.68,2.269)--(9.68,1.92);

    \node[alps state block] at (11.48,2.60) {Learner\\state};
    \draw[teaser flow] (11.48,2.269)--(11.48,1.92);

    \draw[teaser orange block]
      (9.11,0.91) rectangle (12.05,1.91);
    \node[font=\blockFont\bfseries]
      at (10.59,1.7) {State-aware allocation};
    \draw[teaser flow] (10.58,0.9)--(10.58,0.68);

    \node[allocation subblock] at (9.65,1.25) {Rep.};
    \node[allocation subblock] at (10.58,1.25) {Cov.};
    \node[allocation subblock] at (11.51,1.25) {Unc.};

    \node[alps block] at (10.58,0.36) {Selected\\batch};
    \draw[teaser flow] (11.16,0.36)--(11.62,0.36);

    \node[alps block] at (12.2,0.36) {Update\\model};
    \draw[teaser flow,rounded corners=5pt]
      (12.78,.36)--(13.0,.36)--(13.0,2.60)--(12.06,2.60);

    \node[
      align=left,
      font=\fontsize{5.5}{6.5}\selectfont\itshape,
      anchor=east
    ] at (13.8,1.55) {Adapts\\over\\learning};

  \end{scope}
}

\newcommand{\DrawAggregatePanel}{%
  \node[
    star,
    star points=5,
    star point ratio=2.25,
    minimum size=9pt,
    inner sep=0pt,
    draw=orange,
    line width=.6pt,
    fill=orange
  ] at (11.0,5.3) {};
  \node[anchor=west,font=\resultFont]
    at (11.15,5.3) {ALPS};
    \node[star,star points=5,star point ratio=2.25,minimum size=9pt,inner sep=0pt,draw=orange,line width=.6pt,fill=white] at (12.05,5.3) {};
  \node[anchor=west,font=\resultFont]
    at (12.2,5.3) {ALPS-val};

  \foreach \family/\x/\y/\label in {
    3/13.4/5.3/{Hybrid},
    2/14.5/5.3/{Uncertainty},
    1/11.0/4.9/{Representativeness / Coverage},
    4/14.5/4.9/{Random}
  } {
    \SetResultFamilyStyle{\family}%
    \draw[draw=\ResultColor,fill=\ResultColor]
      plot[
        only marks,
        mark=\ResultMark,
        mark size=3pt
      ] coordinates {(\x,\y)};
    \node[anchor=west,font=\resultFont]
      at (\x+.15,\y) {\label};
  }

  \begin{scope}[shift={(10.78,.82)}]

    \foreach \tick in {0,1,2,3,4,5,6} {
      \pgfmathsetmacro{\xx}{%
        \ResultWidth*(\tick-\ResultXMin)/(\ResultXMax-\ResultXMin)
      }%
      \draw[result grid] (\xx,0)--(\xx,\ResultHeight);
      \draw[result frame] (\xx,0)--(\xx,-.04);
      \node[anchor=north,font=\axisFont,inner sep=1pt]
        at (\xx,-.07)
        {\pgfmathprintnumber[
          fixed,
          fixed zerofill,
          precision=1
        ]{\tick}};
    }

    \foreach \tick in {0,1,2,3,4,5,6,7} {
      \pgfmathsetmacro{\yy}{%
        \ResultHeight*(\tick-\ResultYMin)/(\ResultYMax-\ResultYMin)
      }%
      \draw[result grid] (0,\yy)--(\ResultWidth,\yy);
      \draw[result frame] (0,\yy)--(-.04,\yy);
      \node[anchor=east,font=\axisFont,inner sep=1pt]
        at (-.07,\yy)
        {\pgfmathprintnumber[
          fixed,
          fixed zerofill,
          precision=1
        ]{\tick}};
    }

    \draw[result frame] (0,0) rectangle (\ResultWidth,\ResultHeight);

    \node at (\ResultWidth/2,-.55)
      {AULC deficit (\%, $\downarrow$)};
    \node[rotate=90] at (-.73,\ResultHeight/2)
      {Schedule gap (\%, $\downarrow$)};

    \TeaserPoint{ALPS}{1.8}{0.0}{west}
    \TeaserPoint{ALPS-val}{-1.2}{-1.6}{north west}
    \TeaserPoint{BADGE}{1.6}{0.0}{west}
    \TeaserPoint{TCM}{1.6}{0.0}{west}
    \TeaserPoint{UHerding}{0.0}{2.5}{center}
    \TeaserPoint{CoreSet}{0.0}{-2.0}{center}
    \TeaserPoint{TypiClust}{1.6}{0.0}{west}
    \TeaserPoint{Random}{0.0}{-2.0}{center}
    \TeaserPoint{Margin}{-1.7}{0.0}{east}
    \TeaserPoint{Uncertainty}{1.6}{0.0}{west}
    \TeaserPoint{Entropy}{-1.6}{0.0}{east}

  \end{scope}
}


\resizebox{\textwidth}{!}{%
\begin{tikzpicture}[
  x=1cm,
  y=1cm,
  >=Stealth,
  every node/.style={font=\labelFont,inner sep=1.2pt}
]

  \path[use as bounding box]
    (0,0) rectangle (\figureWidth,\figureHeight);

  \draw[gray!50,line width=.45pt]
    (\panelBStart,0)--(\panelBStart,\figureHeight);
  \draw[gray!50,line width=.45pt]
    (\panelCStart,0)--(\panelCStart,\figureHeight);

  \PanelTag{0}{a}
  \PanelTag{\panelBStart}{b}
  \PanelTag{\panelCStart}{c}

  \DrawScheduleSensitivityPanel
  \DrawAdaptiveAcquisitionPanel
  \DrawAggregatePanel

\end{tikzpicture}%
}
\endgroup

\caption{\textbf{The same annotation budget can result in different test accuracies.} 
(a) Different acquisition schedules ($b^{\pi_1}{=}10$ and $b^{\pi_2}{=}100$) can reach the same cumulative budget $B$ with different numbers of model updates. 
This can lead to varying accuracies, whose differences we refer to as the schedule gap. 
(b) Traditional AL uses the same acquisition objective throughout learning, while ALPS estimates the learner state and adaptively allocates each batch across representativeness (Rep.), coverage (Cov.), and uncertainty (Unc.) branches.
(c) Averaging over two medical datasets (ISIC2019~\citep{gessert:2020:skin} and BRISC2025~\citep{fateh:2026:brisc}), ALPS lies in the favorable lower-left region, combining low predictive performance deficit with low schedule sensitivity.}
\label{fig:teaser}

\end{figure}
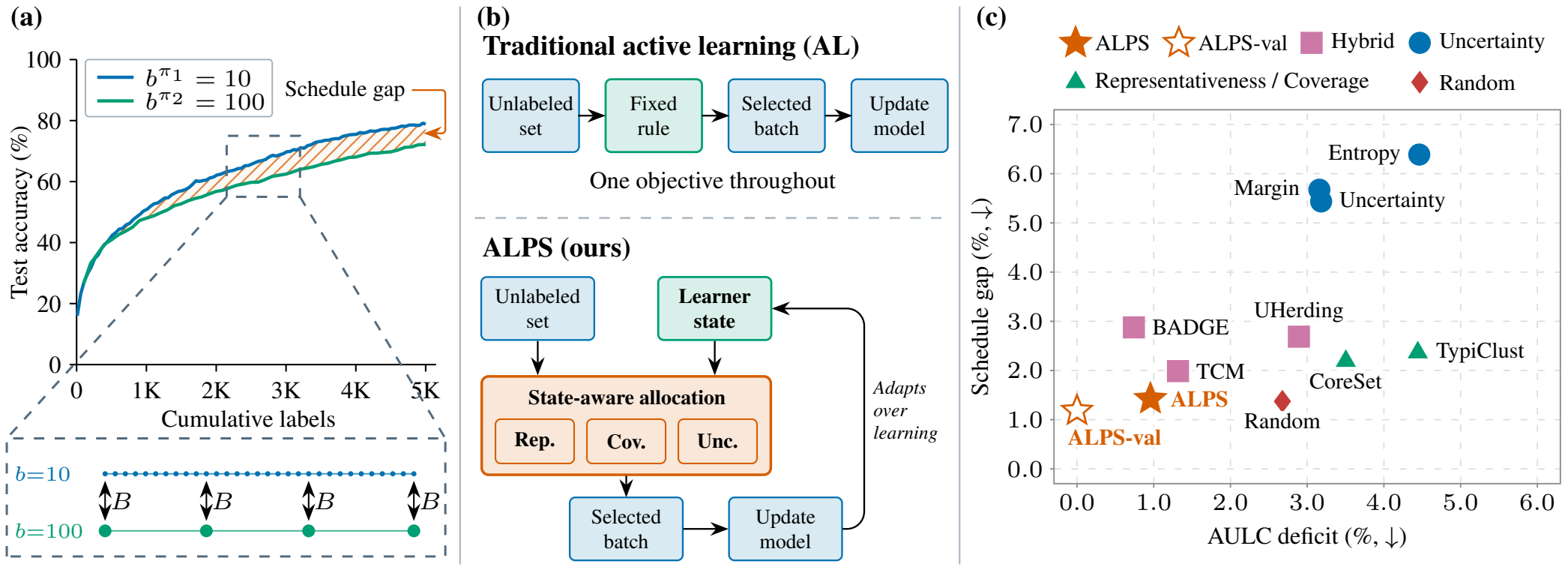

For example, as shown in \cref{fig:teaser}(a), a cumulative budget of $400$ labels can be reached through forty batches of $10$ or four batches of $100$. 
These acquisition schedules differ in how often the model is updated and how often the acquisition method can react to those updates.
Consequently, the same AL method can follow different learning trajectories and achieve different accuracies at the same annotation budget depending on the acquisition schedule used to reach it. 
Although batching has been studied in AL theory~\citep{golovin:2011:adaptive,chen:2013:near,esfandiari:2021:adaptivity}, deep AL methods are often evaluated under a single acquisition schedule, and the effects of schedule choice on accuracy are rarely reported.

Schedule dependence matters when deploying AL on new datasets or under new conditions.
An appropriate schedule is rarely known in advance, and the one used in a benchmark may not remain suitable elsewhere. 
Therefore, schedule sensitivity introduces a deployment risk 
because a method that performs well under one schedule may use the same budget less effectively under another.

To capture this property, we formalize schedule consistency as invariance of accuracy to the acquisition schedule at shared cumulative budgets. 
We quantify deviations from this ideal using the \emph{schedule gap}, defined as the mean absolute accuracy difference at cumulative budgets shared by two schedules. 
Evaluating schedule gap alongside accuracy reveals how consistently a method uses a given annotation budget across different acquisition schedules.

If different acquisition schedules can place the learner in different states at the same cumulative budget, then acquisition decisions based only on budget may become misaligned with the current needs of the learner.
Prior work shows that the relative usefulness of acquisition mechanisms changes throughout the learning trajectory~\citep{machnio:2026:mechanism,hacohen:2023:select}. 
When supervision is scarce, representative sampling can reduce distribution discrepancy; as labeled coverage expands, targeting under-represented regions can become more useful; and once a meaningful decision boundary has formed, uncertainty sampling can reduce empirical error. 
Thus, the relevant question becomes \emph{which acquisition mechanism is useful for the model in its current learning state}, rather than which acquisition rule is best for a dataset at a cumulative budget.

To answer this question, we evaluate widely used AL methods under different acquisition schedules to compare how their accuracy depends on the frequency of acquisitions and model updates.
We find that schedule sensitivity is often substantial and varies considerably across methods, establishing the acquisition schedule as an evaluation axis that is not captured by conventional budget-based comparisons.
We also introduce ALPS (Active Learning Phase Scheduler), illustrated in \cref{fig:teaser}(b), a modular state-conditioned acquisition scheduler that adapts the composition of each query batch as learning progresses. 
ALPS estimates the learner state from geometric coverage of the labeled set and the classifier's predictive deficit, and dynamically allocates each batch across representativeness, coverage, and uncertainty mechanisms.
This adaptive allocation is designed to reduce schedule sensitivity while maintaining predictive performance.
Our results indicate that \emph{annotation budget describes how much supervision has been acquired, but does not fully describe the learner state.} 

\textbf{Contributions.} We 
(i) formalize schedule consistency with respect to the AL acquisition schedule, \ie, how labels are acquired across acquisition rounds, and quantify deviations from it through the schedule gap; 
(ii) empirically characterize schedule sensitivity across widely used acquisition methods, showing that equal annotation budgets can correspond to different learning trajectories and accuracies; 
and (iii) introduce ALPS, a state-conditioned scheduler that dynamically allocates each externally specified acquisition batch across representativeness, coverage, and uncertainty based on the current learner state.

\section{Related Work} \label{sec:related_work}

\textbf{AL evaluation} commonly compares acquisition methods through their accuracy at different annotation budgets, but the results can depend strongly on the acquisition schedule. 
\citet{munjal:2022:towards} show that stochastic variation and regularization can substantially affect reported gains over random sampling. 
\citet{luth:2023:navigating} identify broader evaluation drawbacks, including the choice of acquisition batch size, and propose a framework for comparing methods across datasets, acquisition settings, and training paradigms. 
\citet{machnio:2025:label} complement these studies by modeling learning trajectories through interpretable parameters describing achievable accuracy, coverage efficiency, early performance, and scalability. 
Our work complements these evaluations by quantifying accuracy disagreement of several AL methods across schedules at shared cumulative budgets, making schedule consistency an explicit consideration alongside predictive performance.

\textbf{Batching and adaptivity} have been extensively studied in AL theory.
\citet{golovin:2011:adaptive} established performance guarantees for adaptive greedy policies under adaptive submodularity, while \citet{chen:2013:near} extend this analysis to batch selection.
\citet{esfandiari:2021:adaptivity} further show that near-optimal performance can be achieved with a polylogarithmic number of adaptive rounds for objectives satisfying their assumptions.
For online AL, \citet{amin:2020:understanding} analyze the effect of delayed batch feedback on label complexity, while
\citet{balcan:2006:agnostic} study label-efficient querying in agnostic AL.
These works establish important properties of batching and adaptivity under specific theoretical assumptions, but do not characterize how the test accuracy of deep AL methods varies across acquisition schedules at the same cumulative budget.
Our schedule gap addresses this empirical question, while ALPS takes the acquisition batch size as given and adapts its composition rather than the schedule itself.


\textbf{Acquisition methods} can be grouped by the mechanisms they use to select examples for labeling. 
Representativeness-based methods favor examples that expand the labeled support set through typicality-based clustering~\citep{hacohen:2022:active} or a combination of informativeness and representativeness~\citep{huang:2010:active}. 
Coverage-based approaches summarize the data distribution via CoreSet selection~\citep{sener:2018:active}, probability~\citep{yehuda:2022:active}, or generalization in representation space~\citep{bae:2024:generalized}.
Uncertainty-based methods rely on model predictions, using Bayesian uncertainty~\citep{gal:2017:deep}, ensemble disagreement~\citep{beluch:2018:power}, or joint information gain within a batch~\citep{kirsch:2019:batchbald}. 
These categories are not mutually exclusive, and batch selection can additionally promote diversity among selected examples to reduce redundancy.
For instance, BADGE~\citep{ash:2020:deep} combines uncertainty with diversity in gradient-embedding space, while large-scale batch selection uses diversity to avoid redundant acquisitions~\citep{citovsky:2021:batch}.
Our proposed scheduler, ALPS, builds on established acquisition mechanisms by controlling how each acquisition batch is divided among representativeness, coverage, and uncertainty.

\textbf{Learning regimes} help explain why the relative effectiveness of these mechanisms changes as supervision increases. 
\citet{hacohen:2022:active} show that typical examples are most useful at low budgets, while atypical become more useful as the labeled set grows.
More recently, \citet{machnio:2026:mechanism} connect acquisition effectiveness to data-, transition-, and model-driven regimes, and introduce measurable proxies for changes in the dominant learning bottleneck. 
Their post hoc analysis explains when different acquisition mechanisms become useful, but it leaves open how to translate these observations into an adaptive scheduler that remains effective across different acquisition schedules.
Based on those insights, we condition ALPS's allocation on measurements of the learner state.

\textbf{Adaptive acquisition} changes the selection strategy during learning rather than committing to one acquisition objective. 
\citet{baram:2004:online} formulate online selection among active learners as a multi-armed bandit problem, while ALBL~\citep{hsu:2015:learning} learns to combine strategies using estimates of their performance.
SelectAL~\citep{hacohen:2023:select} selects an acquisition strategy according to the problem and available budget. 
TCM~\citep{doucet:2024:bridging} starts with TypiClust and switches entirely to Margin according to a predefined labeled-budget threshold. 
Uncertainty Herding~\citep{bae:2025:uncertainty} combines coverage and uncertainty in a single objective across different budget regimes.
Unlike predefined strategy transitions or performance-based strategy selection, ALPS explicitly estimates the learner state from geometric and predictive deficits and uses it to allocate each batch across three separate acquisition branches.
It additionally integrates multiple within-batch state estimates to account for changes in the estimated learner state across larger batches, while keeping the acquisition schedule externally specified.

\section{Schedule-Consistent Active Learning}
\label{sec:schedule_consistency}

In this section, we formalize schedule consistency, a property of AL evaluation, as invariance of the accuracy to the acquisition schedule at shared cumulative budgets. 
To quantify this consistency, we introduce the schedule gap and motivate adapting acquisition to the learner state rather than to the annotation budget alone.

\subsection{Schedule Consistency and Schedule Gap}
\label{sec:schedule_gap}

Let $\pi$ denote an acquisition schedule with initial labeled budget $B^\pi_0\geq 0$, consisting of $T^{\pi}$ acquisition rounds, with a fixed batch size of $b^{\pi}$ labels per round.
The set of cumulative budgets reached by $\pi$ is $\mathcal{B}(\pi)=\left\{B^\pi_0+tb^\pi\,\middle|\,t=1,\ldots,T^\pi\right\}.$
For two schedules $\pi_i$ and $\pi_j$, we define their shared cumulative budgets as $\widetilde{\mathcal{B}}_{ij}=\mathcal{B}(\pi_i)\cap\mathcal{B}(\pi_j)$.
Let $\operatorname{Acc}(\mathsf{M},\pi,B)$ denote the test accuracy of an AL method $\mathsf{M}$ under schedule $\pi$ at cumulative budget $B$.

\begin{definition}[Schedule gap]
\label{def:schedule_gap}
For any $\pi_i,\pi_j$ such that $\widetilde{\mathcal{B}}_{ij}\neq\emptyset$, the \emph{schedule gap} of $\mathsf{M}$ is
\begin{equation}
\label{eq:schedule_gap}
\Delta_{\pi}(\pi_i,\pi_j)
=
\frac{1}{|\widetilde{\mathcal{B}}_{ij}|}
\sum_{B\in\widetilde{\mathcal{B}}_{ij}}
\left|
\operatorname{Acc}(\mathsf{M},\pi_i,B)
-
\operatorname{Acc}(\mathsf{M},\pi_j,B)
\right|.
\end{equation}
\end{definition}

An AL method $\mathsf{M}$ is then schedule consistent with respect to $\pi_i$ and $\pi_j$ if $\Delta_{\pi}(\pi_i,\pi_j)=0$.
However, a small gap alone does not make a method desirable, since its accuracy may be consistently low.
Therefore, our proposed evaluation considers the gap alongside the test accuracy and the area under the learning curve (AULC), computed over a common budget interval. 
Together, these metrics describe predictive performance and its sensitivity to the acquisition schedule.

\subsection{From Schedule Gap to Adaptive Acquisition}
\label{sec:transition_to_phase_aware}

As shown in \cref{fig:teaser}(a), different schedules provide different opportunities to update the model, potentially leaving learners in different states at the same cumulative budget. 
Since the usefulness of acquisition mechanisms changes over learning~\citep{machnio:2026:mechanism}, an objective that is effective along one trajectory may be less suitable along another. 
This motivates adapting the composition of each selected batch based on the learner state. 
An \emph{acquisition scheduler} determines this composition while respecting the externally specified batch size.

\begin{definition}[Acquisition scheduler]
\label{def:acquisition_scheduler}
Let $\mathcal{M}=\{M_1,\ldots,M_K\}$ denote a set of $K$ acquisition mechanisms and let $\pi$ be an externally specified acquisition schedule. 
An acquisition scheduler $\Gamma$ maps the available information $\mathcal{I}^t$ at round $t$ and the requested batch size $b^\pi$ to allocation weights
\begin{equation}
    \Gamma(\mathcal{I}^t,b^\pi)=\mathbf{w}^t\in[0,1]^K,
    \qquad
    \sum_{k=1}^{K}w^{t}_{k}=1,
    \label{eq:acquisition_scheduler}
\end{equation}
where $\mathcal{I}^t$ can include learner-state measurements, and $w^t_k$ is the fraction of the batch allocated to $M_k$. 
These weights are converted into integer branch budgets $b^t_k$, satisfying $\sum_{k=1}^{K}b^t_k=b^{\pi}$, which are used by the mechanisms to jointly select $b^\pi$ distinct examples.
\end{definition}

A scheduler is \emph{state-conditioned} if its allocation depends on measurements of the current learner state, and \emph{state-agnostic} if the allocation is fixed or depends only on variables such as cumulative budget or batch size. 
This distinction only concerns allocation across mechanisms, while the mechanisms themselves may still use additional information. 
Although state conditioning allows different allocations at the same budget when estimated states differ, it does not guarantee a smaller schedule gap because its value depends on whether the measurements guide useful acquisition choices. 

\section{ALPS: Active Learning Phase Scheduler}
\label{sec:ALPS}

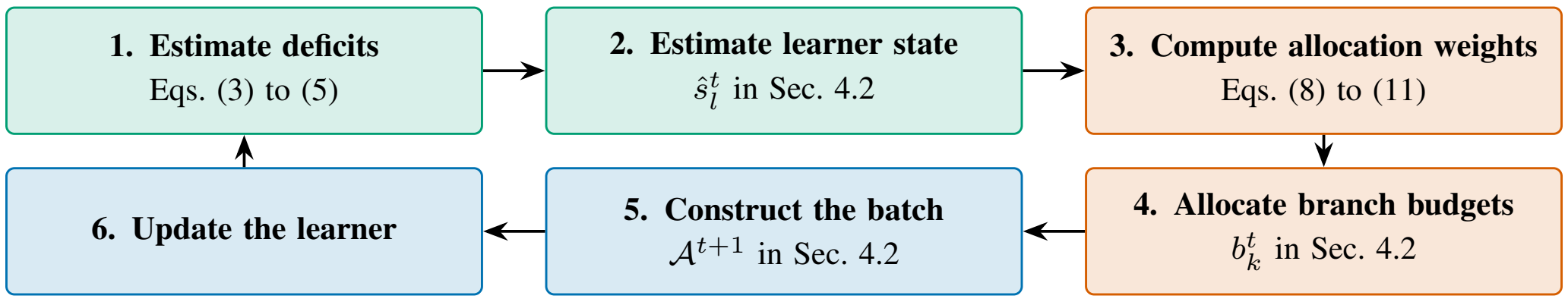
\begin{figure}[t]
\centering
\begingroup

\def\cycleColumnSep{4.7}
\def\cycleRowSep{1.4}
\def\cycleBoxWidth{4cm}
\def\cycleBoxHeight{1.1cm}

\ifdefined\XeTeXversion\fontfamily{lmr}\selectfont\fi
\def\cycleFont{\fontsize{8}{9}\selectfont}
\newcommand{\cycleTitle}[1]{\textbf{#1}\\[2pt]}

\begin{tikzpicture}[x=1cm,y=1cm,>=Stealth,
    box/.style={
        draw=blue!75,
        line width=.55pt,
        rounded corners=2pt,
        fill=blue!3,
        align=center,
        text width=\cycleBoxWidth,
        minimum height=\cycleBoxHeight,
        inner sep=2pt,
        font=\cycleFont
    },
    estimation/.style={
        box,
        draw=green,
        fill=green!15
    },
    construction/.style={
        box,
        draw=orange,
        fill=orange!15
    },
    update/.style={
        box,
        draw=blue!100,
        fill=blue!15
    },
    flow/.style={
        ->,
        line width=.7pt
    }
]

\node[estimation] (inputs) at (0,0)
  {\cycleTitle{1. Estimate deficits}\cref{eq:geometric_deficit,eq:validation_error,eq:predictive_deficit}};

\node[estimation] (states) at (\cycleColumnSep,0)
  {\cycleTitle{2. Estimate learner state}$\hat{s}^t_l$ in \cref{sec:alps_allocation}};

\node[construction] (weights) at (2*\cycleColumnSep,0)
  {\cycleTitle{3. Compute allocation weights}\cref{eq:allocation_scores,eq:allocation_simplex,eq:allocation_sharpening,eq:integrated_allocation}};

\node[construction] (query) at (2*\cycleColumnSep,-\cycleRowSep)
  {\cycleTitle{4. Allocate branch budgets}$b^t_k$ in \cref{sec:alps_allocation}};

\node[update] (batch) at (\cycleColumnSep,-\cycleRowSep)
  {\cycleTitle{5. Construct the batch}$\mathcal{A}^{t+1}$ in \cref{sec:alps_allocation}};

\node[update] (learn) at (0,-\cycleRowSep)
  {\cycleTitle{6. Update the learner}};
  
\draw[flow] (inputs)--(states);
\draw[flow] (states)--(weights);
\draw[flow] (weights)--(query);
\draw[flow] (query)--(batch);
\draw[flow] (batch)--(learn);
\draw[flow] (learn)--(inputs);
\end{tikzpicture}
\endgroup
\caption{\textbf{ALPS acquisition cycle.}
The green blocks (1--2) estimate the geometric and predictive deficits and the resulting learner state.
The orange blocks (3--4) compute allocation weights and convert them into budgets for the representativeness, coverage, and uncertainty branches.
The blue blocks (5--6) merge and deduplicate branch selections to construct a batch of distinct examples, request labels, update the labeled and unlabeled sets, and retrain the classifier.}
\label{fig:alps_cycle}
\end{figure}

We propose ALPS, an active learning phase scheduler which instantiates the acquisition scheduler $\Gamma$ from \cref{def:acquisition_scheduler} by allocating each batch across representativeness, coverage, and uncertainty. 
It preserves the externally specified batch size $b^\pi$ and uses established acquisition methods within each branch.
The controller adapts their relative shares using measurements of the current learner state, then averages allocations over estimated intermediate states within the batch.
State conditioning adapts acquisition to differences in the estimated learner state, while within-batch %
integration approximates how the allocation may evolve during a large acquisition batch.
\cref{fig:alps_cycle} provides a detailed view of the ALPS acquisition cycle summarized in \cref{fig:teaser}(b).

\subsection{Estimating the Learner State}
\label{sec:alps_state}

At acquisition round $t$, the learner has a labeled set $\mathcal{L}^t$, an unlabeled set $\mathcal{U}^t$, and a classifier $h^t$ trained on $\mathcal{L}^t$.
ALPS estimates the learner state using two normalized deficits that capture geometric coverage of the labeled set and predictive performance of the classifier.

\textbf{Geometric deficit.}
Following \citet{machnio:2026:mechanism}, we define feature discrepancy ($\operatorname{FD}$) as the mean nearest-neighbor cosine distance between the features from $\mathcal{L}^t$ and those from a reference subset $\mathcal{R} \subset \mathcal{V}$, where $\mathcal{V}$ is a validation set disjoint from $\mathcal{L}^t$, $\mathcal{U}^t$, and the test set.
Thus, $\operatorname{FD}$ measures how well the labeled set covers the reference feature distribution.
We normalize $\operatorname{FD}$ to obtain the geometric deficit defined as
\begin{equation}
    r^t(\mathcal{L}^t)
    =
    \operatorname{clip}_{[0,1]}
    \left(
        \frac{\operatorname{FD}(\mathcal{L}^t)}
             {\operatorname{FD}(\mathcal{C})}
    \right),
    \label{eq:geometric_deficit}
\end{equation}
where $\operatorname{FD}(\mathcal{C})>0$ denotes the discrepancy estimated from random subsets.
Both $\mathcal{R}$ and $\operatorname{FD}(\mathcal{C})$ remain fixed across all acquisition rounds, and their detailed definitions are provided in \cref{app:alps_state_details}.
\cref{eq:geometric_deficit} does not require class labels because $\operatorname{FD}$ depends only on features extracted from the images.

\textbf{Predictive deficit.}
The geometric deficit alone does not establish that $h^t$ is accurate. 
Therefore, we also measure its error on the fixed validation set:
\begin{equation}
    \operatorname{err}^t(h^t)
    =
    \frac{1}{|\mathcal{V}|}
    \sum_{(x,y)\in\mathcal{V}}
    \mathbb{I}\left[h^t(x)\neq y\right],
    \label{eq:validation_error}
\end{equation}
where $h^t(x)$ is the predicted class.
Normalizing by the expected error of uniform prediction gives
\begin{equation}
    \rho^t(h^t)
    =
    \operatorname{clip}_{[0,1]}
    \left(
        \frac{\operatorname{err}^t(h^t)}
             {1-1/C}
    \right).
    \label{eq:predictive_deficit}
\end{equation}

\textbf{Joint learner state.}
We combine the normalized deficits using their geometric mean:
\begin{equation}
    s^t(\mathcal{L}^t,h^t)
    =
    \sqrt{r^t(\mathcal{L}^t)\rho^t(h^t)}
    \in[0,1].
    \label{eq:learner_state}
\end{equation}
For readability, we omit the explicit arguments and write $r^t$, $\rho^t$, and $s^t$ for $r^t(\mathcal{L}^t)$, $\rho^t(h^t)$, and $s^t(\mathcal{L}^t,h^t)$, respectively.
A high $s^t$ value requires both deficits to be large, while a low value can result from either one being small. 
We interpret $s^t$ as a scalar estimate of the learner state, jointly reflecting geometric coverage and predictive performance.
It is recomputed after each model update and is not expected to vary monotonically across acquisition rounds.

\subsection{State-Conditioned Acquisition Allocation}
\label{sec:alps_allocation}

Motivated by the changing usefulness of acquisition mechanisms throughout learning~\citep{machnio:2026:mechanism,hacohen:2022:active}, ALPS instantiates the scheduler in \cref{def:acquisition_scheduler} with $K=3$ mechanisms. 
Specifically, $M_1$, $M_2$, and $M_3$ correspond to representativeness, coverage, and uncertainty, implemented using TypiClust~\citep{hacohen:2022:active}, CoreSet~\citep{sener:2018:active}, and Margin~\citep{scheffer:2001:active}, respectively. 

A single batch allocation computed from the learner state at the beginning of a round treats the allocation as fixed over the entire acquisition batch. 
However, for large batches geometric coverage may change substantially as more examples are added.
To approximate how the state dependent allocation evolves over the batch, ALPS evaluates the learner state at five representative progress points, corresponding to midpoints of five equal portions of the requested batch.
These occur at approximately $10\%$, $30\%$, $50\%$, $70\%$, and $90\%$ of the batch.
For $l=0,\ldots,4$, let
\begin{equation}
    u_l^t
    =
    \left\lfloor
    \frac{b^\pi(l+1/2)}{5}
    \right\rceil
    \label{eq:midpoints}
\end{equation}
denote the number of examples that will be temporarily added at midpoint $l$ to the labeled set to estimate the learner state, where $\left\lfloor \cdot \right\rceil$ denotes rounding to the nearest integer.

At the beginning of the round, we construct a seeded random ordering of $\mathcal{U}^t$.
At midpoint $l$, we temporarily compute the geometric deficit using $\mathcal{L}^t$ together with the first $u_l^t$ examples from this ordering.
These examples remain unlabeled, since feature discrepancy depends only on their extracted features.
The predictive deficit $\rho^t$ stays fixed because the classifier is not retrained during this approximation. 
Let $\hat{s}_l^t$ denote the resulting estimated learner state at midpoint $l$.

For each midpoint, ALPS assigns the mechanism scores
\begin{equation}
    \mathbf{a}^t_l
    =
    \left(
        ({\hat{s}^t_l})^2,\;
        \hat{s}^t_l(1-\hat{s}^t_l),\;
        (1-\hat{s}^t_l)^2
    \right),
    \label{eq:allocation_scores}
\end{equation}
which are normalized as
\begin{equation}
    w^t_{l,k}
    =
    \frac{a^t_{l,k}}
         {\sum_{m=1}^3a^t_{l,m}},
    \qquad k\in\{1,2,3\}.
    \label{eq:allocation_simplex}
\end{equation}
The representativeness branch receives the largest weight when $\hat{s}_l^t>1/2$, whereas the uncertainty branch receives the largest weight when $\hat{s}_l^t<1/2$.
The coverage branch reaches its maximum weight of $1/3$ at $\hat{s}_l^t=1/2$, where all three mechanisms are weighted equally.
Thus, the mapping allows mechanisms to overlap rather than imposing three discrete acquisition phases.

We suppress small weights and sharpen the remaining midpoint allocations using
\begin{equation}
    \tilde{w}^t_{l,k}
    =\frac{\max\left(w^t_{l,k}-\tau,0\right)^\beta}
    {\sum_{m=1}^{3}\max\left(w^t_{l,m}-\tau,0\right)^\beta},
    \qquad \tau=0.03,\quad\beta=1.4,\quad k\in\{1,2,3\}.
    \label{eq:allocation_sharpening}
\end{equation}
The resulting midpoint allocations $\mathbf{\tilde{w}}^t_l$ are averaged to obtain the round-level allocation
\begin{equation}
    \mathbf{w}^t
    =
    \frac{1}{5}
    \sum_{l=0}^{4}
    \mathbf{\tilde{w}}^t_{l}.
    \label{eq:integrated_allocation}
\end{equation}
This yields an allocation conditioned on the estimated evolution of the learner state across the upcoming batch, without relying on predefined transition budgets.
The midpoint approximation does not predict branch selections or the classifier response after retraining.

For an ideal $L$-Lipschitz allocation trajectory, $n$-point midpoint integration approximates the interval-average allocation with error at most $Lb^\pi/(4n)$, compared with $Lb^\pi/2$ for an allocation computed only at the beginning of the round (\cref{app:alps_theory}).
This bound concerns allocation approximation and therefore does not guarantee a smaller schedule gap.
In particular, the midpoint states are themselves estimated, and different schedules may induce different learning trajectories.

Finally, largest-remainder rounding converts $b^\pi\mathbf{w}^t$ into integer branch budgets $b_k^t$ satisfying
$\sum_{k=1}^{3} b_k^t=b^\pi$.
The three branches independently select candidates according to their allocated budgets, 
but branches with $b^t_k=0$ are not executed.
The candidate sets are merged in the fixed order and deduplicated.
Any remaining positions are filled using frozen-feature typicality, followed by seeded uniform sampling if necessary, yielding
$\mathcal{A}^{t+1}\subseteq\mathcal{U}^t$
with $|\mathcal{A}^{t+1}|=b^\pi$.

At cold start, when no trained classifier is available, we estimate the learner state from the geometric deficit alone, \ie, $s^t=r^t$.
We disable the uncertainty branch, redistribute its share proportionally between representativeness and coverage, and use frozen self-supervised features for CoreSet.
After labeling $\mathcal{A}^{t+1}$, we update $\mathcal{L}^{t+1}=\mathcal{L}^t\cup\mathcal{A}^{t+1}$ and $\mathcal{U}^{t+1}=\mathcal{U}^t\setminus\mathcal{A}^{t+1}$ and retrain the classifier.
The next acquisition round then recomputes the learner state from the updated model and data.

\section{Experiments and ALPS Analysis} \label{sec:experiments}

\subsection{Experimental Setup} \label{sec:experimental_setup}
To isolate the effect of the acquisition trajectory, we keep the dataset, initial labeled set, model architecture, and training protocol fixed across schedules.
We use three random seeds per method and schedule.
Methods share data splits and evaluation budgets within each schedule, and comparisons across schedules use their shared cumulative budgets.
Full details of the experimental setup are provided in \cref{app:experimental_details}.

\textbf{Datasets and models.}
We use CIFAR-10 and CIFAR-100~\citep{krizhevsky:2009:learning}, 
SVHN~\citep{netzer:2011:reading}, ISIC2019~\citep{gessert:2020:skin}, and the classification task of BRISC2025~\citep{fateh:2026:brisc}. 
These datasets cover general-purpose image classification and medical image classification.
All main experiments use ResNet-18 classifiers~\citep{he:2016:deep}.

\textbf{Acquisition methods.}
We compare ALPS with Random sampling; TypiClust~\citep{hacohen:2022:active} for representativeness; CoreSet~\citep{sener:2018:active} and ProbCover~\citep{yehuda:2022:active} for coverage; Margin~\citep{scheffer:2001:active}, Entropy~\citep{settles:2009:active}, and Uncertainty~\citep{lewis:1995:sequential} for uncertainty; and the hybrid methods BADGE~\citep{ash:2020:deep} and UHerding~\citep{bae:2025:uncertainty}.
We additionally include TCM~\citep{doucet:2024:bridging}, an adaptive baseline that uses a predefined transition from TypiClust to Margin.
All methods use validation labels for checkpoint selection, and ALPS additionally uses validation error to estimate its learner state (\cref{app:experimental_details}).

\textbf{Metrics.}
We measure predictive performance using the normalized area under the learning curve ($\mathrm{AULC}$) over a common budget interval and report the $\mathrm{AULC}$ deficit defined as the difference from the method with the highest $\mathrm{AULC}$ on a dataset, where lower is better.
For analyses emphasizing the low-budget regime, we use normalized $\mathrm{AULC}_{\log}$ computed on a logarithmic budget axis~\citep{guyon:2011:results}.
Schedule sensitivity is measured using the schedule gap from \cref{sec:schedule_gap}.

\begin{figure}[t]
\centering
\begingroup

\def\PlotWidth{5.92}
\def\PanelOffset{6.1}
\def\RowSpacing{0.39}
\def\AxisTop{0.21}
\def\AxisBottom{-3.7-.4}
\def\TickBottom{-3.77-.4}
\def\TickLabelY{-3.86-.4}
\def\AxisLabelY{-4.06-.4}

\def\MethodLabelX{-0.10}
\def\MeanLabelOffset{0.16}
\def\LegendTopY{0.8}
\def\LegendBottomY{0.44}

\def\PerfMin{-1.0}
\def\PerfMax{27.0}
\def\PerfTicks{0.0,5.0,10.0,15.0,20.0,25.0}

\def\GapMin{-1.0}
\def\GapMax{31.0}
\def\GapTicks{0.0,5.0,10.0,15.0,20.0,25.0,30.0}

\tikzset{
  summary grid/.style={
    black!14,
    dash pattern=on 2pt off 3pt,
    line width=.35pt
  },
  summary frame/.style={
    black!45,
    line width=.4pt
  },
  summary tick/.style={
    black!50,
    line width=.4pt
  },
  summary range/.style={
    black!50,
    line width=.65pt
  },
  method mean/.style={
    draw=blue,
    fill=blue,
    line width=.25pt
  }
}

\newcommand{\DrawLinearSummaryAxis}[4]{%
  \begin{scope}[shift={(#1,0)}]
    \edef\TickList{#4}%
    \foreach \tick in \TickList {%
      \pgfmathsetmacro{\TickX}{\PlotWidth*(\tick-#2)/(#3-#2)}%
      \draw[summary grid] (\TickX,\AxisTop) -- (\TickX,\AxisBottom);%
      \draw[summary tick] (\TickX,\AxisBottom) -- (\TickX,\TickBottom);%
      \node[anchor=north,inner sep=0pt,text=black]
        at (\TickX,\TickLabelY)
        {\pgfmathprintnumber[fixed,fixed zerofill,precision=1]{\tick}};%
    }%
    \draw[summary frame] (0,\AxisTop) rectangle (\PlotWidth,\AxisBottom);%
  \end{scope}%
}

\newcommand{\DrawGapAxis}{%
  \DrawLinearSummaryAxis{\PanelOffset}{\GapMin}{\GapMax}{\GapTicks}%
}

\newcommand{\SetPanelCoordinates}[1]{%
  \ifnum#1=0
    \pgfmathsetmacro{\CurrentScale}{\PlotWidth/(\PerfMax-\PerfMin)}%
    \pgfmathsetmacro{\CurrentOrigin}{-\PerfMin*\CurrentScale}%
  \else
    \pgfmathsetmacro{\CurrentScale}{\PlotWidth/(\GapMax-\GapMin)}%
    \pgfmathsetmacro{\CurrentOrigin}{\PanelOffset-\GapMin*\CurrentScale}%
  \fi
}

\newcommand{\MapValueX}[2]{%
  \pgfmathsetmacro{\MappedX}{\CurrentOrigin+#2*\CurrentScale}%
}

\newcommand{\SetDatasetMarker}[1]{%
  \ifcase#1
  \or \def\DatasetMark{*}%
  \or \def\DatasetMark{square*}%
  \or \def\DatasetMark{triangle*}%
  \or \def\DatasetMark{pentagon*}%
  \or \def\DatasetMark{x}%
  \fi
}

\newcommand{\SetDatasetColor}[1]{%
  \ifcase#1
  \or \def\DatasetColor{cyan!40}%
  \or \def\DatasetColor{pink!40}%
  \or \def\DatasetColor{green!70}%
  \or \def\DatasetColor{yellow!40}%
  \or \def\DatasetColor{red!40}%
  \fi
}

\newcommand{\DrawDatasetValues}[3]{%
  \foreach \value [count=\DatasetIndex] in {#1} {%
    \SetDatasetMarker{\DatasetIndex}%
    \SetDatasetColor{\DatasetIndex}%
    \ifnum\DatasetIndex=5
      \def\DatasetMarkSize{2.2pt}%
    \def\DatasetLineWidth{1.5pt}%
    \else
      \def\DatasetMarkSize{1.65pt}%
      \def\DatasetLineWidth{0.5pt}%
    \fi
    
    \MapValueX{#3}{\value}%
    \draw[line width=\DatasetLineWidth,draw=\DatasetColor,fill=\DatasetColor]
      plot[only marks,mark=\DatasetMark,mark size=\DatasetMarkSize]
      coordinates {(\MappedX,#2)};%
  }%
}

\newcommand{\DrawSummaryRow}[7]{%
  \SetPanelCoordinates{#1}%
  \pgfmathsetmacro{\RowY}{-#2*\RowSpacing}%
  \ifnum#1=0
    \ifnum#2=0
      \node[anchor=east,inner sep=0pt,text=black,font=\fontsize{7}{8}\selectfont\bfseries]
        at (\MethodLabelX,\RowY) {\bfseries #3};%
    \else
      \node[anchor=east,inner sep=0pt,text=black,font=\fontsize{7}{8}\selectfont]
        at (\MethodLabelX,\RowY) {#3};%
    \fi
  \fi

  \MapValueX{#1}{#4}\let\RangeMinX\MappedX
  \MapValueX{#1}{#5}\let\RangeMaxX\MappedX
  \draw[summary range] (\RangeMinX,\RowY) -- (\RangeMaxX,\RowY);%

  \DrawDatasetValues{#7}{\RowY}{#1}%

  \MapValueX{#1}{#6}%
  \ifnum#2=0
    \node[star,star points=5,star point ratio=2.25,inner sep=0pt,
      minimum size=10pt,draw=none,fill=orange]
      at (\MappedX,\RowY) {};%
  \else
    \draw[method mean]
      plot[only marks,mark=diamond*,mark size=3.5pt]
      coordinates {(\MappedX,\RowY)};%
  \fi

  \pgfmathsetmacro{\RangeWidth}{#5-#4}%
  \node[anchor=west,inner sep=0pt,text=black,font=\fontsize{7}{8}\selectfont]
    at ({\RangeMaxX+\MeanLabelOffset},\RowY)
    {\pgfmathprintnumber[fixed,fixed zerofill,precision=1]{\RangeWidth}};%
}

\newcommand{\PerfRow}[6]{%
  \DrawSummaryRow{0}{#1}{#2}{#3}{#4}{#5}{#6}%
}

\newcommand{\GapRow}[6]{%
  \DrawSummaryRow{1}{#1}{#2}{#3}{#4}{#5}{#6}%
}

\newcommand{\DatasetLegendItem}[4]{%
  \SetDatasetMarker{#1}%
  \SetDatasetColor{#1}%

  \ifnum#1=5
    \def\DatasetMarkSize{2.2pt}%
    \def\DatasetLineWidth{1.5pt}%
  \else
    \def\DatasetMarkSize{1.65pt}%
    \def\DatasetLineWidth{0.5pt}%
  \fi

  \draw[line width=\DatasetLineWidth,draw=\DatasetColor,fill=\DatasetColor]
    plot[
      only marks,
      mark=\DatasetMark,
      mark size=\DatasetMarkSize,
    ]
    coordinates {(#2,#3)};%

  \node[anchor=west] at ({#2+.1},#3) {#4};%
}

\resizebox{\textwidth}{!}{%
\begin{tikzpicture}[x=1cm,y=1cm,font=\fontsize{7}{8}\selectfont]

\DrawLinearSummaryAxis{0}{\PerfMin}{\PerfMax}{\PerfTicks}
\DrawGapAxis

\node[anchor=north]
  at ({\PlotWidth/2},\AxisLabelY)
  {$\mathrm{AULC}$ deficit (\%, $\downarrow$)};
\node[anchor=north]
  at ({\PanelOffset+\PlotWidth/2},\AxisLabelY)
  {Schedule gap (\%, $\downarrow$)};


\PerfRow{0}{ALPS}{0.000000}{2.932500}{0.822815}{0.975741,0.205833,0.000000,0.000000,2.932500}
\PerfRow{1}{TCM}{0.257472}{2.520153}{1.242025}{0.257472,2.375000,0.671667,0.385833,2.520153}
\PerfRow{2}{BADGE}{0.420208}{3.590833}{1.734718}{1.162130,2.437917,0.420208,1.062500,3.590833}
\PerfRow{3}{TypiClust}{0.000000}{8.191667}{1.776833}{0.000000,0.000000,0.692500,8.191667,0.000000}
\PerfRow{4}{Random}{0.841458}{4.512500}{2.539454}{1.615463,2.376458,0.841458,4.512500,3.351389}
\PerfRow{5}{Margin}{1.429630}{4.884815}{3.094139}{1.429630,2.838333,3.157500,3.160417,4.884815}
\PerfRow{6}{UHerding}{1.610417}{6.625185}{4.560685}{6.232824,4.161458,4.173542,1.610417,6.625185}
\PerfRow{7}{CoreSet}{2.814792}{10.204537}{4.665458}{3.300463,2.814792,2.834583,4.172917,10.204537}
\PerfRow{8}{Uncertainty}{1.895833}{9.695741}{5.432118}{4.617037,6.484063,4.467917,1.895833,9.695741}
\PerfRow{9}{Entropy}{3.664583}{7.925833}{5.532583}{4.210000,6.605417,5.257083,3.664583,7.925833}
\PerfRow{10}{ProbCover}{1.237130}{23.527083}{9.828352}{1.481296,2.797083,20.099167,23.527083,1.237130}

\GapRow{0}{ALPS}{0.558000}{3.938667}{1.776933}{2.022667,0.558000,1.532000,0.833333,3.938667}
\GapRow{1}{TCM}{0.596000}{3.516314}{1.856926}{1.421648,2.553333,1.197333,0.596000,3.516314}
\GapRow{2}{BADGE}{0.520667}{3.878333}{2.299533}{1.345333,0.520667,2.693333,3.060000,3.878333}
\GapRow{3}{TypiClust}{0.788667}{3.405333}{2.208267}{3.405333,0.788667,1.992667,2.740000,2.114667}
\GapRow{4}{Random}{0.794667}{2.276333}{1.415133}{1.258000,0.794667,1.093333,1.653333,2.276333}
\GapRow{5}{Margin}{0.646667}{6.940000}{3.519933}{2.111333,0.646667,4.409333,6.940000,3.492333}
\GapRow{6}{UHerding}{2.548667}{5.855000}{4.034433}{4.505833,4.436000,2.548667,2.826667,5.855000}
\GapRow{7}{CoreSet}{0.974000}{3.180000}{2.279667}{2.858333,0.974000,3.052667,1.333333,3.180000}
\GapRow{8}{Uncertainty}{1.810000}{6.800000}{3.778333}{3.065000,1.810000,4.072000,6.800000,3.144667}
\GapRow{9}{Entropy}{1.868000}{6.633333}{4.261200}{2.492667,1.868000,6.144667,6.633333,4.167333}
\GapRow{10}{ProbCover}{0.728000}{25.493333}{10.252467}{1.021000,0.728000,22.104667,25.493333,1.915333}

\node[star,star points=5,star point ratio=2.25,inner sep=0pt,
  minimum size=8.5pt,draw=none,fill=orange]
  at (3.75,\LegendBottomY) {};
\node[anchor=west] at (3.9,\LegendBottomY) {ALPS mean};

\draw[method mean]
  plot[only marks,mark=diamond*,mark size=2.7pt]
  coordinates {(3.75+2.7,\LegendBottomY)};
\node[anchor=west] at (3.9+2.65,\LegendBottomY) {Method mean};

\DatasetLegendItem{3}{0.1}{\LegendTopY}{ISIC2019}
\DatasetLegendItem{4}{2.6}{\LegendTopY}{BRISC2025}
\DatasetLegendItem{1}{5.3}{\LegendTopY}{CIFAR-10}
\DatasetLegendItem{2}{8.1}{\LegendTopY}{CIFAR-100}
\DatasetLegendItem{5}{11.05}{\LegendTopY}{SVHN}

\end{tikzpicture}%
}

\endgroup

\caption{\textbf{Predictive performance ($\mathrm{AULC}$ deficit, left) and schedule consistency (right) across datasets.}
Lower is better in both panels. 
Colored markers show individual datasets, while diamonds and the star denote cross-dataset means.
Horizontal lines span the dataset minimum and maximum; shorter lines indicate less variation, and endpoint labels report the corresponding $\max-\min$ range.
As explained in \cref{app:training_details}, ProbCover is evaluated with a fixed radius $\delta=0.6$, without dataset dependent radius calibration, so it is only shown for completeness.
} 
\label{fig:aulc_deficit_gap_summary}
\end{figure}
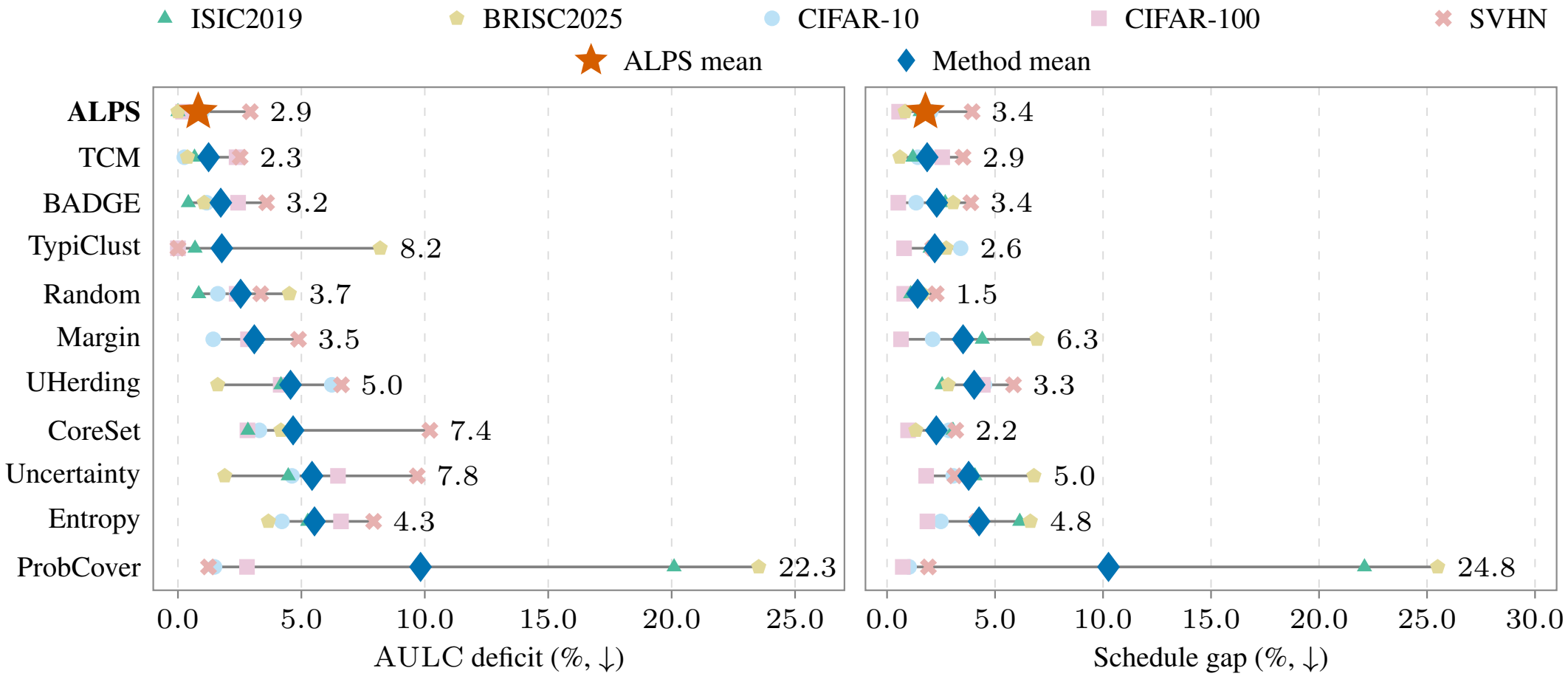



\subsection{How Sensitive Are Acquisition Methods to the Acquisition Schedule?}
\label{sec:exp_schedule_sensitivity}

As shown in \cref{fig:aulc_deficit_gap_summary}, predictive performance and schedule sensitivity vary across acquisition methods and datasets. 
The star and diamond markers denote the mean across datasets, while the horizontal line, summarized with the $\max-\min$ value, captures the cross-dataset variation. 

The right panel of \cref{fig:aulc_deficit_gap_summary} shows that Random sampling is the most schedule consistent method, with a mean schedule gap of $1.42\%$, while Entropy is the most schedule sensitive, with a mean schedule gap of $4.26\%$\footnote{ProbCover shows the largest schedule gap of $10.25\%$, mostly driven by the medical datasets.
Because its radius was not calibrated separately for each dataset, we report its results for completeness and exclude them from the main comparison.}. 
However, as discussed in \cref{sec:schedule_gap}, a small gap alone does not make a method desirable.
Therefore, schedule gap should be interpreted jointly with the $\mathrm{AULC}$ deficit when comparing methods.
Notably, Random sampling has both a lower mean $\mathrm{AULC}$ deficit and a smaller mean schedule gap than five other methods.

Among the three methods with the lowest mean $\mathrm{AULC}$ deficit, ALPS achieves the smallest deficit ($0.82\%$) while maintaining a small schedule gap ($1.78\%$).
TCM achieves a mean deficit of $1.24\%$ and a similar schedule gap of $1.86\%$.
Although TCM performs better than ALPS on both metrics for CIFAR-10 and SVHN, ALPS leads on both metrics across the two medical datasets shown in \cref{fig:teaser}(c).
These results support a favorable performance-consistency trade-off for state-conditioned allocation, particularly on the evaluated medical datasets, where AL methods are not usually benchmarked, rather than an advantage on every dataset.

To evaluate whether the performance-consistency trade-off of ALPS depends on validation labels used to estimate the predictive deficit (\cref{sec:alps_state}), we additionally evaluate \geo{}, which estimates the learner state using only the geometric deficit.
\geo{} achieves a mean $\mathrm{AULC}$ deficit of $1.31\%$ and a schedule gap of $1.84\%$, compared with $0.82\%$ and $1.78\%$ for full ALPS.
Although removing the predictive deficit increases the mean $\mathrm{AULC}$ deficit, \geo{} still achieves a lower deficit than all baselines except TCM.
These results indicate that \geo{} maintains a good performance-consistency trade-off without using validation labels to determine its acquisition allocation.
Detailed results and experiments on the sensitivity to the number of validation labels used for predictive deficit estimation are provided in \cref{app:alps_geo}.

The cross-dataset $\max-\min$ ranges in \cref{fig:aulc_deficit_gap_summary} further show that the behavior of an acquisition method can vary substantially across datasets.
Therefore, performance on one dataset does not necessarily indicate generalization to different data conditions.
Despite this variation, ALPS maintains a good combination of predictive performance and schedule sensitivity across the evaluated datasets.
This is consistent with state-conditioned allocation combining useful behavior from its individual branches (TypiClust, CoreSet, and Margin) rather than relying on a single mechanism across datasets and schedules. 
\cref{app:detailed_results} provides the per-dataset results and additional comparisons between natural and medical datasets. 
Additional analyses of seed variability and signed schedule differences clarify the interpretation of schedule gaps (\cref{app:seed_control}), while class-balanced macro-F1 and extended budget results further show that method rankings depend on the evaluation metric and budget range (\cref{app:additional_robustness}).

\subsection{How Does the ALPS Allocation Change Across Schedules and Datasets?}
\label{sec:exp_allocation}

\begin{figure}[t]
\centering
\begingroup

\colorlet{reprfill}{green!90}
\colorlet{covfill}{blue!90}
\colorlet{uncfill}{orange!90}

\def\PanelWidth{2.30}
\def\PanelHeight{1.40}
\def\ColumnGap{0.4}
\def\RowGap{0.58}

\def\BottomY{0.00}
\pgfmathsetmacro{\TopY}{\PanelHeight+\RowGap}

\def\XOne{0.00}
\pgfmathsetmacro{\XTwo}{\XOne+\PanelWidth+\ColumnGap}
\pgfmathsetmacro{\XThree}{\XTwo+\PanelWidth+\ColumnGap}
\pgfmathsetmacro{\XFour}{\XThree+\PanelWidth+\ColumnGap}
\pgfmathsetmacro{\XFive}{\XFour+\PanelWidth+\ColumnGap}

\def\TickLength{0.07}
\def\XTickLabelY{-0.16}
\def\XAxisLabelY{-0.48}
\def\LegendY{4.35}

\tikzset{
  alloc frame/.style={black!45,line width=.4pt},
  alloc axis/.style={black!45,line width=.4pt},
  alloc tick/.style={black!45,line width=.35pt},
  alloc grid/.style={black!14,dash pattern=on 2pt off 3pt,line width=.35pt},
  alloc label/.style={font=\fontsize{7}{8}\selectfont},
  alloc axis label/.style={font=\fontsize{8}{9}\selectfont},
  alloc x label/.style={font=\fontsize{8}{9}\selectfont},
  alloc title/.style={font=\fontsize{8}{9}\selectfont},
  alloc legend/.style={font=\fontsize{7}{8}\selectfont}
}

%
\def\CIFARTenCoarseStart{0.200000}
\def\CIFARTenCoarseEnd{1.000000}
\def\CIFARTenCoarseRep{(0.200000,0.671667) -- (0.400000,0.336667) -- (0.600000,0.214667) -- (0.800000,0.151333) -- (1.000000,0.111000)}
\def\CIFARTenCoarseCov{(0.200000,1.000000) -- (0.400000,0.669667) -- (0.600000,0.533000) -- (0.800000,0.445333) -- (1.000000,0.380667)}

\def\CIFARTenFineStart{0.020000}
\def\CIFARTenFineEnd{1.000000}
\def\CIFARTenFineRep{(0.020000,0.916667) -- (0.040000,0.786667) -- (0.060000,0.690000) -- (0.080000,0.630000) -- (0.100000,0.583333) -- (0.120000,0.540000) -- (0.140000,0.506667) -- (0.160000,0.466667) -- (0.180000,0.440000) -- (0.200000,0.423333) -- (0.220000,0.400000) -- (0.240000,0.373333) -- (0.260000,0.360000) -- (0.280000,0.336667) -- (0.300000,0.316667) -- (0.320000,0.300000) -- (0.340000,0.296667) -- (0.360000,0.283333) -- (0.380000,0.256667) -- (0.400000,0.256667) -- (0.420000,0.250000) -- (0.440000,0.240000) -- (0.460000,0.220000) -- (0.480000,0.223333) -- (0.500000,0.206667) -- (0.520000,0.210000) -- (0.540000,0.193333) -- (0.560000,0.193333) -- (0.580000,0.186667) -- (0.600000,0.176667) -- (0.620000,0.166667) -- (0.640000,0.176667) -- (0.660000,0.150000) -- (0.680000,0.150000) -- (0.700000,0.140000) -- (0.720000,0.136667) -- (0.740000,0.133333) -- (0.760000,0.133333) -- (0.780000,0.126667) -- (0.800000,0.113333) -- (0.820000,0.110000) -- (0.840000,0.120000) -- (0.860000,0.110000) -- (0.880000,0.100000) -- (0.900000,0.090000) -- (0.920000,0.090000) -- (0.940000,0.090000) -- (0.960000,0.093333) -- (0.980000,0.090000) -- (1.000000,0.090000)}
\def\CIFARTenFineCov{(0.020000,1.000000) -- (0.040000,0.966667) -- (0.060000,0.930000) -- (0.080000,0.893333) -- (0.100000,0.866666) -- (0.120000,0.840000) -- (0.140000,0.816667) -- (0.160000,0.786667) -- (0.180000,0.760000) -- (0.200000,0.750000) -- (0.220000,0.730000) -- (0.240000,0.703333) -- (0.260000,0.690000) -- (0.280000,0.666667) -- (0.300000,0.646667) -- (0.320000,0.630000) -- (0.340000,0.626667) -- (0.360000,0.613333) -- (0.380000,0.586667) -- (0.400000,0.586667) -- (0.420000,0.573333) -- (0.440000,0.563333) -- (0.460000,0.543333) -- (0.480000,0.540000) -- (0.500000,0.523334) -- (0.520000,0.530000) -- (0.540000,0.503333) -- (0.560000,0.506666) -- (0.580000,0.493334) -- (0.600000,0.480000) -- (0.620000,0.466667) -- (0.640000,0.483334) -- (0.660000,0.443333) -- (0.680000,0.443333) -- (0.700000,0.426667) -- (0.720000,0.423334) -- (0.740000,0.416666) -- (0.760000,0.420000) -- (0.780000,0.410000) -- (0.800000,0.386666) -- (0.820000,0.383333) -- (0.840000,0.393333) -- (0.860000,0.380000) -- (0.880000,0.363333) -- (0.900000,0.340000) -- (0.920000,0.343333) -- (0.940000,0.343333) -- (0.960000,0.346666) -- (0.980000,0.343333) -- (1.000000,0.346667)}

\def\CIFARHundredCoarseStart{0.050000}
\def\CIFARHundredCoarseEnd{1.000000}
\def\CIFARHundredCoarseRep{(0.050000,0.896000) -- (0.100000,0.805333) -- (0.150000,0.718333) -- (0.200000,0.654333) -- (0.250000,0.592667) -- (0.300000,0.530000) -- (0.350000,0.485333) -- (0.400000,0.440000) -- (0.450000,0.391667) -- (0.500000,0.351333) -- (0.550000,0.321333) -- (0.600000,0.288000) -- (0.650000,0.257000) -- (0.700000,0.227667) -- (0.750000,0.206333) -- (0.800000,0.185667) -- (0.850000,0.161333) -- (0.900000,0.144333) -- (0.950000,0.126000) -- (1.000000,0.110667)}
\def\CIFARHundredCoarseCov{(0.050000,1.000000) -- (0.100000,0.973333) -- (0.150000,0.939666) -- (0.200000,0.908333) -- (0.250000,0.872667) -- (0.300000,0.831667) -- (0.350000,0.799333) -- (0.400000,0.763333) -- (0.450000,0.722000) -- (0.500000,0.684333) -- (0.550000,0.654333) -- (0.600000,0.619333) -- (0.650000,0.584333) -- (0.700000,0.549334) -- (0.750000,0.522333) -- (0.800000,0.494667) -- (0.850000,0.460000) -- (0.900000,0.434333) -- (0.950000,0.405667) -- (1.000000,0.379667)}


\def\CIFARHundredFineStart{0.005000}
\def\CIFARHundredFineEnd{1.000000}
\def\CIFARHundredFineRep{(0.005000,1.000000) -- (0.010000,0.980000) -- (0.015000,0.953333) -- (0.020000,0.936667) -- (0.025000,0.920000) -- (0.030000,0.900000) -- (0.035000,0.886667) -- (0.040000,0.866667) -- (0.045000,0.850000) -- (0.050000,0.840000) -- (0.055000,0.826667) -- (0.060000,0.820000) -- (0.065000,0.810000) -- (0.070000,0.800000) -- (0.075000,0.790000) -- (0.080000,0.786667) -- (0.085000,0.770000) -- (0.090000,0.770000) -- (0.095000,0.756667) -- (0.100000,0.750000) -- (0.105000,0.740000) -- (0.110000,0.736667) -- (0.115000,0.720000) -- (0.120000,0.720000) -- (0.125000,0.710000) -- (0.130000,0.703333) -- (0.135000,0.703333) -- (0.140000,0.693333) -- (0.145000,0.680000) -- (0.150000,0.676667) -- (0.155000,0.673333) -- (0.160000,0.663333) -- (0.165000,0.660000) -- (0.170000,0.646667) -- (0.175000,0.643333) -- (0.180000,0.640000) -- (0.185000,0.630000) -- (0.190000,0.623333) -- (0.195000,0.620000) -- (0.200000,0.616667) -- (0.205000,0.603333) -- (0.210000,0.600000) -- (0.215000,0.596667) -- (0.220000,0.593333) -- (0.225000,0.586667) -- (0.230000,0.570000) -- (0.235000,0.576667) -- (0.240000,0.566667) -- (0.245000,0.556667) -- (0.250000,0.550000) -- (0.255000,0.540000) -- (0.260000,0.540000) -- (0.265000,0.540000) -- (0.270000,0.533333) -- (0.275000,0.530000) -- (0.280000,0.530000) -- (0.285000,0.523333) -- (0.290000,0.510000) -- (0.295000,0.513333) -- (0.300000,0.503333) -- (0.305000,0.500000) -- (0.310000,0.496667) -- (0.315000,0.493333) -- (0.320000,0.480000) -- (0.325000,0.480000) -- (0.330000,0.476667) -- (0.335000,0.473333) -- (0.340000,0.466667) -- (0.345000,0.463333) -- (0.350000,0.456667) -- (0.355000,0.450000) -- (0.360000,0.456667) -- (0.365000,0.443333) -- (0.370000,0.440000) -- (0.375000,0.436667) -- (0.380000,0.436667) -- (0.385000,0.430000) -- (0.390000,0.426667) -- (0.395000,0.420000) -- (0.400000,0.413333) -- (0.405000,0.410000) -- (0.410000,0.410000) -- (0.415000,0.400000) -- (0.420000,0.400000) -- (0.425000,0.393333) -- (0.430000,0.390000) -- (0.435000,0.393333) -- (0.440000,0.386667) -- (0.445000,0.380000) -- (0.450000,0.380000) -- (0.455000,0.380000) -- (0.460000,0.373333) -- (0.465000,0.366667) -- (0.470000,0.366667) -- (0.475000,0.363333) -- (0.480000,0.363333) -- (0.485000,0.353333) -- (0.490000,0.350000) -- (0.495000,0.343333) -- (0.500000,0.340000) -- (0.505000,0.333333) -- (0.510000,0.333333) -- (0.515000,0.333333) -- (0.520000,0.330000) -- (0.525000,0.320000) -- (0.530000,0.316667) -- (0.535000,0.313333) -- (0.540000,0.313333) -- (0.545000,0.313333) -- (0.550000,0.306667) -- (0.555000,0.306667) -- (0.560000,0.300000) -- (0.565000,0.296667) -- (0.570000,0.293333) -- (0.575000,0.293333) -- (0.580000,0.290000) -- (0.585000,0.283333) -- (0.590000,0.283333) -- (0.595000,0.276667) -- (0.600000,0.270000) -- (0.605000,0.270000) -- (0.610000,0.266667) -- (0.615000,0.263333) -- (0.620000,0.260000) -- (0.625000,0.263333) -- (0.630000,0.260000) -- (0.635000,0.250000) -- (0.640000,0.253333) -- (0.645000,0.246667) -- (0.650000,0.250000) -- (0.655000,0.240000) -- (0.660000,0.246667) -- (0.665000,0.243333) -- (0.670000,0.240000) -- (0.675000,0.233333) -- (0.680000,0.233333) -- (0.685000,0.233333) -- (0.690000,0.223333) -- (0.695000,0.220000) -- (0.700000,0.216667) -- (0.705000,0.216667) -- (0.710000,0.220000) -- (0.715000,0.216667) -- (0.720000,0.213333) -- (0.725000,0.210000) -- (0.730000,0.206667) -- (0.735000,0.206667) -- (0.740000,0.200000) -- (0.745000,0.200000) -- (0.750000,0.200000) -- (0.755000,0.193333) -- (0.760000,0.190000) -- (0.765000,0.186667) -- (0.770000,0.186667) -- (0.775000,0.190000) -- (0.780000,0.180000) -- (0.785000,0.180000) -- (0.790000,0.180000) -- (0.795000,0.180000) -- (0.800000,0.173333) -- (0.805000,0.170000) -- (0.810000,0.173333) -- (0.815000,0.170000) -- (0.820000,0.166667) -- (0.825000,0.163333) -- (0.830000,0.170000) -- (0.835000,0.163333) -- (0.840000,0.163333) -- (0.845000,0.153333) -- (0.850000,0.153333) -- (0.855000,0.150000) -- (0.860000,0.150000) -- (0.865000,0.150000) -- (0.870000,0.143333) -- (0.875000,0.150000) -- (0.880000,0.146667) -- (0.885000,0.143333) -- (0.890000,0.136667) -- (0.895000,0.136667) -- (0.900000,0.140000) -- (0.905000,0.136667) -- (0.910000,0.133333) -- (0.915000,0.130000) -- (0.920000,0.130000) -- (0.925000,0.126667) -- (0.930000,0.120000) -- (0.935000,0.123333) -- (0.940000,0.123333) -- (0.945000,0.123333) -- (0.950000,0.120000) -- (0.955000,0.120000) -- (0.960000,0.120000) -- (0.965000,0.113333) -- (0.970000,0.113333) -- (0.975000,0.116667) -- (0.980000,0.110000) -- (0.985000,0.113333) -- (0.990000,0.105000) -- (0.995000,0.105000) -- (1.000000,0.100000)}
\def\CIFARHundredFineCov{(0.005000,1.000000) -- (0.010000,1.000000) -- (0.015000,1.000000) -- (0.020000,1.000000) -- (0.025000,1.000000) -- (0.030000,1.000000) -- (0.035000,0.993333) -- (0.040000,0.990000) -- (0.045000,0.990000) -- (0.050000,0.980000) -- (0.055000,0.980000) -- (0.060000,0.980000) -- (0.065000,0.980000) -- (0.070000,0.970000) -- (0.075000,0.970000) -- (0.080000,0.970000) -- (0.085000,0.960000) -- (0.090000,0.960000) -- (0.095000,0.956667) -- (0.100000,0.953333) -- (0.105000,0.946667) -- (0.110000,0.950000) -- (0.115000,0.940000) -- (0.120000,0.940000) -- (0.125000,0.940000) -- (0.130000,0.933333) -- (0.135000,0.933333) -- (0.140000,0.926667) -- (0.145000,0.920000) -- (0.150000,0.920000) -- (0.155000,0.920000) -- (0.160000,0.913333) -- (0.165000,0.910000) -- (0.170000,0.906667) -- (0.175000,0.903333) -- (0.180000,0.900000) -- (0.185000,0.893333) -- (0.190000,0.890000) -- (0.195000,0.890000) -- (0.200000,0.886667) -- (0.205000,0.880000) -- (0.210000,0.876667) -- (0.215000,0.876667) -- (0.220000,0.873333) -- (0.225000,0.870000) -- (0.230000,0.860000) -- (0.235000,0.863333) -- (0.240000,0.856667) -- (0.245000,0.850000) -- (0.250000,0.850000) -- (0.255000,0.840000) -- (0.260000,0.840000) -- (0.265000,0.840000) -- (0.270000,0.833333) -- (0.275000,0.833333) -- (0.280000,0.830000) -- (0.285000,0.823333) -- (0.290000,0.820000) -- (0.295000,0.823333) -- (0.300000,0.813333) -- (0.305000,0.810000) -- (0.310000,0.806667) -- (0.315000,0.806667) -- (0.320000,0.796667) -- (0.325000,0.796667) -- (0.330000,0.793333) -- (0.335000,0.790000) -- (0.340000,0.786667) -- (0.345000,0.783333) -- (0.350000,0.776667) -- (0.355000,0.770000) -- (0.360000,0.776667) -- (0.365000,0.763333) -- (0.370000,0.763333) -- (0.375000,0.760000) -- (0.380000,0.756667) -- (0.385000,0.756667) -- (0.390000,0.753333) -- (0.395000,0.750000) -- (0.400000,0.743333) -- (0.405000,0.740000) -- (0.410000,0.740000) -- (0.415000,0.730000) -- (0.420000,0.730000) -- (0.425000,0.723333) -- (0.430000,0.720000) -- (0.435000,0.723333) -- (0.440000,0.716667) -- (0.445000,0.710000) -- (0.450000,0.710000) -- (0.455000,0.710000) -- (0.460000,0.703333) -- (0.465000,0.696667) -- (0.470000,0.696667) -- (0.475000,0.693333) -- (0.480000,0.693333) -- (0.485000,0.683333) -- (0.490000,0.680000) -- (0.495000,0.673333) -- (0.500000,0.670000) -- (0.505000,0.663333) -- (0.510000,0.663333) -- (0.515000,0.663333) -- (0.520000,0.660000) -- (0.525000,0.650000) -- (0.530000,0.646667) -- (0.535000,0.643333) -- (0.540000,0.643333) -- (0.545000,0.643333) -- (0.550000,0.636667) -- (0.555000,0.636667) -- (0.560000,0.630000) -- (0.565000,0.626667) -- (0.570000,0.623333) -- (0.575000,0.623333) -- (0.580000,0.620000) -- (0.585000,0.613333) -- (0.590000,0.613333) -- (0.595000,0.606667) -- (0.600000,0.600000) -- (0.605000,0.600000) -- (0.610000,0.596667) -- (0.615000,0.593333) -- (0.620000,0.590000) -- (0.625000,0.593333) -- (0.630000,0.590000) -- (0.635000,0.580000) -- (0.640000,0.583333) -- (0.645000,0.573333) -- (0.650000,0.573333) -- (0.655000,0.563333) -- (0.660000,0.570000) -- (0.665000,0.563333) -- (0.670000,0.563333) -- (0.675000,0.553333) -- (0.680000,0.553333) -- (0.685000,0.553333) -- (0.690000,0.543333) -- (0.695000,0.540000) -- (0.700000,0.536667) -- (0.705000,0.536667) -- (0.710000,0.540000) -- (0.715000,0.536667) -- (0.720000,0.533333) -- (0.725000,0.526667) -- (0.730000,0.523333) -- (0.735000,0.523333) -- (0.740000,0.516667) -- (0.745000,0.513333) -- (0.750000,0.510000) -- (0.755000,0.503333) -- (0.760000,0.500000) -- (0.765000,0.496667) -- (0.770000,0.496667) -- (0.775000,0.500000) -- (0.780000,0.490000) -- (0.785000,0.486667) -- (0.790000,0.486667) -- (0.795000,0.483333) -- (0.800000,0.473333) -- (0.805000,0.473333) -- (0.810000,0.476667) -- (0.815000,0.473333) -- (0.820000,0.466667) -- (0.825000,0.463333) -- (0.830000,0.470000) -- (0.835000,0.463333) -- (0.840000,0.463333) -- (0.845000,0.446667) -- (0.850000,0.453333) -- (0.855000,0.446667) -- (0.860000,0.440000) -- (0.865000,0.446667) -- (0.870000,0.433333) -- (0.875000,0.440000) -- (0.880000,0.436667) -- (0.885000,0.433333) -- (0.890000,0.423333) -- (0.895000,0.423333) -- (0.900000,0.426667) -- (0.905000,0.423333) -- (0.910000,0.416667) -- (0.915000,0.413333) -- (0.920000,0.413333) -- (0.925000,0.406667) -- (0.930000,0.400000) -- (0.935000,0.406667) -- (0.940000,0.403333) -- (0.945000,0.403333) -- (0.950000,0.400000) -- (0.955000,0.393333) -- (0.960000,0.393333) -- (0.965000,0.383333) -- (0.970000,0.380000) -- (0.975000,0.386667) -- (0.980000,0.376667) -- (0.985000,0.383333) -- (0.990000,0.365000) -- (0.995000,0.370000) -- (1.000000,0.365000)}

\def\SVHNCoarseStart{0.050000}
\def\SVHNCoarseEnd{1.000000}
\def\SVHNCoarseRep{(0.050000,0.896667) -- (0.100000,0.853333) -- (0.150000,0.766667) -- (0.200000,0.703333) -- (0.250000,0.630000) -- (0.300000,0.566667) -- (0.350000,0.526667) -- (0.400000,0.460000) -- (0.450000,0.406667) -- (0.500000,0.366667) -- (0.550000,0.320000) -- (0.600000,0.300000) -- (0.650000,0.246667) -- (0.700000,0.226667) -- (0.750000,0.196667) -- (0.800000,0.180000) -- (0.850000,0.140000) -- (0.900000,0.130000) -- (0.950000,0.123333) -- (1.000000,0.096667)}
\def\SVHNCoarseCov{(0.050000,1.000000) -- (0.100000,0.986666) -- (0.150000,0.960000) -- (0.200000,0.933333) -- (0.250000,0.896667) -- (0.300000,0.856667) -- (0.350000,0.830000) -- (0.400000,0.776667) -- (0.450000,0.733334) -- (0.500000,0.696667) -- (0.550000,0.650000) -- (0.600000,0.630000) -- (0.650000,0.570000) -- (0.700000,0.546667) -- (0.750000,0.503334) -- (0.800000,0.486667) -- (0.850000,0.430000) -- (0.900000,0.416667) -- (0.950000,0.400000) -- (1.000000,0.353334)}

\def\SVHNFineStart{0.010000}
\def\SVHNFineEnd{0.990000}
\def\SVHNFineRep{(0.010000,1.000000) -- (0.020000,0.950000) -- (0.030000,0.925000) -- (0.040000,0.925000) -- (0.050000,0.900000) -- (0.060000,0.900000) -- (0.070000,0.900000) -- (0.080000,0.875000) -- (0.090000,0.850000) -- (0.100000,0.825000) -- (0.110000,0.825000) -- (0.120000,0.800000) -- (0.130000,0.800000) -- (0.140000,0.775000) -- (0.150000,0.750000) -- (0.160000,0.775000) -- (0.170000,0.750000) -- (0.180000,0.750000) -- (0.190000,0.750000) -- (0.200000,0.700000) -- (0.210000,0.700000) -- (0.220000,0.675000) -- (0.230000,0.675000) -- (0.240000,0.650000) -- (0.250000,0.575000) -- (0.260000,0.625000) -- (0.270000,0.625000) -- (0.280000,0.550000) -- (0.290000,0.550000) -- (0.300000,0.550000) -- (0.310000,0.550000) -- (0.320000,0.550000) -- (0.330000,0.525000) -- (0.340000,0.550000) -- (0.350000,0.475000) -- (0.360000,0.475000) -- (0.370000,0.425000) -- (0.380000,0.425000) -- (0.390000,0.400000) -- (0.400000,0.425000) -- (0.410000,0.425000) -- (0.420000,0.400000) -- (0.430000,0.400000) -- (0.440000,0.400000) -- (0.450000,0.400000) -- (0.460000,0.350000) -- (0.470000,0.350000) -- (0.480000,0.350000) -- (0.490000,0.300000) -- (0.500000,0.300000) -- (0.510000,0.325000) -- (0.520000,0.300000) -- (0.530000,0.300000) -- (0.540000,0.275000) -- (0.550000,0.300000) -- (0.560000,0.250000) -- (0.570000,0.250000) -- (0.580000,0.275000) -- (0.590000,0.225000) -- (0.600000,0.250000) -- (0.610000,0.250000) -- (0.620000,0.250000) -- (0.630000,0.225000) -- (0.640000,0.250000) -- (0.650000,0.225000) -- (0.660000,0.225000) -- (0.670000,0.225000) -- (0.680000,0.250000) -- (0.690000,0.200000) -- (0.700000,0.200000) -- (0.710000,0.225000) -- (0.720000,0.200000) -- (0.730000,0.200000) -- (0.740000,0.175000) -- (0.750000,0.175000) -- (0.760000,0.175000) -- (0.770000,0.175000) -- (0.780000,0.150000) -- (0.790000,0.175000) -- (0.800000,0.150000) -- (0.810000,0.175000) -- (0.820000,0.150000) -- (0.830000,0.150000) -- (0.840000,0.150000) -- (0.850000,0.150000) -- (0.860000,0.125000) -- (0.870000,0.125000) -- (0.880000,0.125000) -- (0.890000,0.125000) -- (0.900000,0.125000) -- (0.910000,0.125000) -- (0.920000,0.150000) -- (0.930000,0.100000) -- (0.940000,0.100000) -- (0.950000,0.100000) -- (0.960000,0.100000) -- (0.970000,0.100000) -- (0.980000,0.100000) -- (0.990000,0.100000)}
\def\SVHNFineCov{(0.010000,1.000000) -- (0.020000,1.000000) -- (0.030000,1.000000) -- (0.040000,1.000000) -- (0.050000,1.000000) -- (0.060000,1.000000) -- (0.070000,1.000000) -- (0.080000,1.000000) -- (0.090000,1.000000) -- (0.100000,0.975000) -- (0.110000,0.975000) -- (0.120000,0.950000) -- (0.130000,0.950000) -- (0.140000,0.950000) -- (0.150000,0.950000) -- (0.160000,0.950000) -- (0.170000,0.950000) -- (0.180000,0.950000) -- (0.190000,0.950000) -- (0.200000,0.950000) -- (0.210000,0.950000) -- (0.220000,0.925000) -- (0.230000,0.925000) -- (0.240000,0.900000) -- (0.250000,0.875000) -- (0.260000,0.900000) -- (0.270000,0.900000) -- (0.280000,0.850000) -- (0.290000,0.850000) -- (0.300000,0.850000) -- (0.310000,0.850000) -- (0.320000,0.850000) -- (0.330000,0.825000) -- (0.340000,0.850000) -- (0.350000,0.800000) -- (0.360000,0.775000) -- (0.370000,0.750000) -- (0.380000,0.750000) -- (0.390000,0.750000) -- (0.400000,0.750000) -- (0.410000,0.750000) -- (0.420000,0.750000) -- (0.430000,0.750000) -- (0.440000,0.750000) -- (0.450000,0.725000) -- (0.460000,0.700000) -- (0.470000,0.675000) -- (0.480000,0.700000) -- (0.490000,0.650000) -- (0.500000,0.650000) -- (0.510000,0.650000) -- (0.520000,0.650000) -- (0.530000,0.650000) -- (0.540000,0.625000) -- (0.550000,0.625000) -- (0.560000,0.600000) -- (0.570000,0.600000) -- (0.580000,0.600000) -- (0.590000,0.525000) -- (0.600000,0.575000) -- (0.610000,0.575000) -- (0.620000,0.575000) -- (0.630000,0.575000) -- (0.640000,0.550000) -- (0.650000,0.525000) -- (0.660000,0.525000) -- (0.670000,0.550000) -- (0.680000,0.550000) -- (0.690000,0.500000) -- (0.700000,0.525000) -- (0.710000,0.525000) -- (0.720000,0.500000) -- (0.730000,0.500000) -- (0.740000,0.475000) -- (0.750000,0.500000) -- (0.760000,0.475000) -- (0.770000,0.475000) -- (0.780000,0.450000) -- (0.790000,0.475000) -- (0.800000,0.450000) -- (0.810000,0.475000) -- (0.820000,0.450000) -- (0.830000,0.450000) -- (0.840000,0.450000) -- (0.850000,0.450000) -- (0.860000,0.425000) -- (0.870000,0.425000) -- (0.880000,0.425000) -- (0.890000,0.425000) -- (0.900000,0.425000) -- (0.910000,0.400000) -- (0.920000,0.450000) -- (0.930000,0.375000) -- (0.940000,0.375000) -- (0.950000,0.350000) -- (0.960000,0.375000) -- (0.970000,0.375000) -- (0.980000,0.375000) -- (0.990000,0.350000)}

\def\ISICCoarseStart{0.100000}
\def\ISICCoarseEnd{1.000000}
\def\ISICCoarseRep{(0.100000,0.885000) -- (0.200000,0.593333) -- (0.300000,0.481667) -- (0.400000,0.386667) -- (0.500000,0.315000) -- (0.600000,0.263333) -- (0.700000,0.216667) -- (0.800000,0.178333) -- (0.900000,0.148333) -- (1.000000,0.111667)}
\def\ISICCoarseCov{(0.100000,1.000000) -- (0.200000,0.873333) -- (0.300000,0.795000) -- (0.400000,0.716667) -- (0.500000,0.648333) -- (0.600000,0.590000) -- (0.700000,0.536667) -- (0.800000,0.481666) -- (0.900000,0.440000) -- (1.000000,0.380000)}

\def\ISICFineStart{0.010000}
\def\ISICFineEnd{1.000000}
\def\ISICFineRep{(0.010000,1.000000) -- (0.020000,0.850000) -- (0.030000,0.825000) -- (0.040000,0.800000) -- (0.050000,0.775000) -- (0.060000,0.725000) -- (0.070000,0.725000) -- (0.080000,0.725000) -- (0.090000,0.675000) -- (0.100000,0.650000) -- (0.110000,0.675000) -- (0.120000,0.625000) -- (0.130000,0.575000) -- (0.140000,0.575000) -- (0.150000,0.550000) -- (0.160000,0.550000) -- (0.170000,0.550000) -- (0.180000,0.525000) -- (0.190000,0.500000) -- (0.200000,0.525000) -- (0.210000,0.500000) -- (0.220000,0.500000) -- (0.230000,0.475000) -- (0.240000,0.475000) -- (0.250000,0.475000) -- (0.260000,0.450000) -- (0.270000,0.425000) -- (0.280000,0.425000) -- (0.290000,0.400000) -- (0.300000,0.375000) -- (0.310000,0.375000) -- (0.320000,0.400000) -- (0.330000,0.375000) -- (0.340000,0.350000) -- (0.350000,0.375000) -- (0.360000,0.350000) -- (0.370000,0.350000) -- (0.380000,0.350000) -- (0.390000,0.350000) -- (0.400000,0.325000) -- (0.410000,0.325000) -- (0.420000,0.325000) -- (0.430000,0.325000) -- (0.440000,0.300000) -- (0.450000,0.300000) -- (0.460000,0.300000) -- (0.470000,0.275000) -- (0.480000,0.300000) -- (0.490000,0.275000) -- (0.500000,0.300000) -- (0.510000,0.275000) -- (0.520000,0.275000) -- (0.530000,0.275000) -- (0.540000,0.275000) -- (0.550000,0.250000) -- (0.560000,0.275000) -- (0.570000,0.250000) -- (0.580000,0.250000) -- (0.590000,0.250000) -- (0.600000,0.250000) -- (0.610000,0.225000) -- (0.620000,0.225000) -- (0.630000,0.225000) -- (0.640000,0.225000) -- (0.650000,0.250000) -- (0.660000,0.225000) -- (0.670000,0.200000) -- (0.680000,0.225000) -- (0.690000,0.200000) -- (0.700000,0.225000) -- (0.710000,0.175000) -- (0.720000,0.200000) -- (0.730000,0.200000) -- (0.740000,0.200000) -- (0.750000,0.175000) -- (0.760000,0.150000) -- (0.770000,0.175000) -- (0.780000,0.175000) -- (0.790000,0.175000) -- (0.800000,0.175000) -- (0.810000,0.175000) -- (0.820000,0.150000) -- (0.830000,0.150000) -- (0.840000,0.150000) -- (0.850000,0.150000) -- (0.860000,0.150000) -- (0.870000,0.150000) -- (0.880000,0.150000) -- (0.890000,0.150000) -- (0.900000,0.125000) -- (0.910000,0.125000) -- (0.920000,0.125000) -- (0.930000,0.150000) -- (0.940000,0.125000) -- (0.950000,0.125000) -- (0.960000,0.100000) -- (0.970000,0.125000) -- (0.980000,0.100000) -- (0.990000,0.100000) -- (1.000000,0.100000)}
\def\ISICFineCov{(0.010000,1.000000) -- (0.020000,1.000000) -- (0.030000,0.975000) -- (0.040000,0.975000) -- (0.050000,0.950000) -- (0.060000,0.950000) -- (0.070000,0.950000) -- (0.080000,0.950000) -- (0.090000,0.925000) -- (0.100000,0.900000) -- (0.110000,0.925000) -- (0.120000,0.900000) -- (0.130000,0.875000) -- (0.140000,0.875000) -- (0.150000,0.850000) -- (0.160000,0.850000) -- (0.170000,0.850000) -- (0.180000,0.825000) -- (0.190000,0.800000) -- (0.200000,0.825000) -- (0.210000,0.800000) -- (0.220000,0.800000) -- (0.230000,0.800000) -- (0.240000,0.800000) -- (0.250000,0.775000) -- (0.260000,0.775000) -- (0.270000,0.750000) -- (0.280000,0.750000) -- (0.290000,0.750000) -- (0.300000,0.725000) -- (0.310000,0.725000) -- (0.320000,0.700000) -- (0.330000,0.700000) -- (0.340000,0.700000) -- (0.350000,0.725000) -- (0.360000,0.700000) -- (0.370000,0.700000) -- (0.380000,0.700000) -- (0.390000,0.700000) -- (0.400000,0.675000) -- (0.410000,0.675000) -- (0.420000,0.675000) -- (0.430000,0.675000) -- (0.440000,0.650000) -- (0.450000,0.650000) -- (0.460000,0.650000) -- (0.470000,0.625000) -- (0.480000,0.650000) -- (0.490000,0.625000) -- (0.500000,0.650000) -- (0.510000,0.625000) -- (0.520000,0.600000) -- (0.530000,0.625000) -- (0.540000,0.600000) -- (0.550000,0.600000) -- (0.560000,0.625000) -- (0.570000,0.600000) -- (0.580000,0.575000) -- (0.590000,0.550000) -- (0.600000,0.550000) -- (0.610000,0.575000) -- (0.620000,0.575000) -- (0.630000,0.575000) -- (0.640000,0.575000) -- (0.650000,0.550000) -- (0.660000,0.550000) -- (0.670000,0.525000) -- (0.680000,0.525000) -- (0.690000,0.525000) -- (0.700000,0.525000) -- (0.710000,0.475000) -- (0.720000,0.500000) -- (0.730000,0.500000) -- (0.740000,0.500000) -- (0.750000,0.475000) -- (0.760000,0.450000) -- (0.770000,0.475000) -- (0.780000,0.475000) -- (0.790000,0.475000) -- (0.800000,0.475000) -- (0.810000,0.475000) -- (0.820000,0.450000) -- (0.830000,0.450000) -- (0.840000,0.450000) -- (0.850000,0.450000) -- (0.860000,0.450000) -- (0.870000,0.450000) -- (0.880000,0.450000) -- (0.890000,0.450000) -- (0.900000,0.425000) -- (0.910000,0.425000) -- (0.920000,0.425000) -- (0.930000,0.450000) -- (0.940000,0.425000) -- (0.950000,0.425000) -- (0.960000,0.400000) -- (0.970000,0.400000) -- (0.980000,0.350000) -- (0.990000,0.375000) -- (1.000000,0.375000)}

\def\BRISCCoarseStart{0.100000}
\def\BRISCCoarseEnd{1.000000}
\def\BRISCCoarseRep{(0.100000,0.786667) -- (0.200000,0.070000) -- (0.300000,0.023333) -- (0.400000,0.005000) -- (0.500000,0.000000) -- (0.600000,0.000000) -- (0.700000,0.000000) -- (0.800000,0.000000) -- (0.900000,0.000000) -- (1.000000,0.000000)}
\def\BRISCCoarseCov{(0.100000,1.000000) -- (0.200000,0.303333) -- (0.300000,0.183333) -- (0.400000,0.101667) -- (0.500000,0.070000) -- (0.600000,0.038333) -- (0.700000,0.030000) -- (0.800000,0.025000) -- (0.900000,0.016667) -- (1.000000,0.013333)}

\def\BRISCFineStart{0.010000}
\def\BRISCFineEnd{0.990000}
\def\BRISCFineRep{(0.010000,0.950000) -- (0.020000,0.550000) -- (0.030000,0.300000) -- (0.040000,0.250000) -- (0.050000,0.175000) -- (0.060000,0.250000) -- (0.070000,0.225000) -- (0.080000,0.100000) -- (0.090000,0.100000) -- (0.100000,0.100000) -- (0.110000,0.100000) -- (0.120000,0.100000) -- (0.130000,0.050000) -- (0.140000,0.050000) -- (0.150000,0.050000) -- (0.160000,0.050000) -- (0.170000,0.050000) -- (0.180000,0.050000) -- (0.190000,0.050000) -- (0.200000,0.025000) -- (0.210000,0.025000) -- (0.220000,0.000000) -- (0.230000,0.000000) -- (0.240000,0.000000) -- (0.250000,0.000000) -- (0.260000,0.000000) -- (0.270000,0.000000) -- (0.280000,0.000000) -- (0.290000,0.000000) -- (0.300000,0.000000) -- (0.310000,0.000000) -- (0.320000,0.000000) -- (0.330000,0.000000) -- (0.340000,0.000000) -- (0.350000,0.000000) -- (0.360000,0.000000) -- (0.370000,0.000000) -- (0.380000,0.000000) -- (0.390000,0.000000) -- (0.400000,0.000000) -- (0.410000,0.000000) -- (0.420000,0.000000) -- (0.430000,0.000000) -- (0.440000,0.000000) -- (0.450000,0.000000) -- (0.460000,0.000000) -- (0.470000,0.000000) -- (0.480000,0.000000) -- (0.490000,0.000000) -- (0.500000,0.000000) -- (0.510000,0.000000) -- (0.520000,0.000000) -- (0.530000,0.000000) -- (0.540000,0.000000) -- (0.550000,0.000000) -- (0.560000,0.000000) -- (0.570000,0.000000) -- (0.580000,0.000000) -- (0.590000,0.000000) -- (0.600000,0.000000) -- (0.610000,0.000000) -- (0.620000,0.000000) -- (0.630000,0.000000) -- (0.640000,0.000000) -- (0.650000,0.000000) -- (0.660000,0.000000) -- (0.670000,0.000000) -- (0.680000,0.000000) -- (0.690000,0.000000) -- (0.700000,0.000000) -- (0.710000,0.000000) -- (0.720000,0.000000) -- (0.730000,0.000000) -- (0.740000,0.000000) -- (0.750000,0.000000) -- (0.760000,0.000000) -- (0.770000,0.000000) -- (0.780000,0.000000) -- (0.790000,0.000000) -- (0.800000,0.000000) -- (0.810000,0.000000) -- (0.820000,0.000000) -- (0.830000,0.000000) -- (0.840000,0.000000) -- (0.850000,0.000000) -- (0.860000,0.000000) -- (0.870000,0.000000) -- (0.880000,0.000000) -- (0.890000,0.000000) -- (0.900000,0.000000) -- (0.910000,0.000000) -- (0.920000,0.000000) -- (0.930000,0.000000) -- (0.940000,0.000000) -- (0.950000,0.000000) -- (0.960000,0.000000) -- (0.970000,0.000000) -- (0.980000,0.000000) -- (0.990000,0.000000)}
\def\BRISCFineCov{(0.010000,1.000000) -- (0.020000,0.850000) -- (0.030000,0.625000) -- (0.040000,0.575000) -- (0.050000,0.475000) -- (0.060000,0.550000) -- (0.070000,0.525000) -- (0.080000,0.400000) -- (0.090000,0.350000) -- (0.100000,0.350000) -- (0.110000,0.350000) -- (0.120000,0.350000) -- (0.130000,0.300000) -- (0.140000,0.300000) -- (0.150000,0.250000) -- (0.160000,0.250000) -- (0.170000,0.225000) -- (0.180000,0.250000) -- (0.190000,0.225000) -- (0.200000,0.200000) -- (0.210000,0.175000) -- (0.220000,0.150000) -- (0.230000,0.150000) -- (0.240000,0.150000) -- (0.250000,0.150000) -- (0.260000,0.150000) -- (0.270000,0.150000) -- (0.280000,0.125000) -- (0.290000,0.125000) -- (0.300000,0.100000) -- (0.310000,0.125000) -- (0.320000,0.100000) -- (0.330000,0.125000) -- (0.340000,0.100000) -- (0.350000,0.050000) -- (0.360000,0.075000) -- (0.370000,0.075000) -- (0.380000,0.100000) -- (0.390000,0.050000) -- (0.400000,0.075000) -- (0.410000,0.050000) -- (0.420000,0.050000) -- (0.430000,0.050000) -- (0.440000,0.050000) -- (0.450000,0.050000) -- (0.460000,0.050000) -- (0.470000,0.050000) -- (0.480000,0.050000) -- (0.490000,0.050000) -- (0.500000,0.050000) -- (0.510000,0.050000) -- (0.520000,0.050000) -- (0.530000,0.050000) -- (0.540000,0.050000) -- (0.550000,0.050000) -- (0.560000,0.025000) -- (0.570000,0.050000) -- (0.580000,0.050000) -- (0.590000,0.050000) -- (0.600000,0.000000) -- (0.610000,0.050000) -- (0.620000,0.025000) -- (0.630000,0.025000) -- (0.640000,0.025000) -- (0.650000,0.025000) -- (0.660000,0.025000) -- (0.670000,0.025000) -- (0.680000,0.000000) -- (0.690000,0.025000) -- (0.700000,0.025000) -- (0.710000,0.025000) -- (0.720000,0.025000) -- (0.730000,0.000000) -- (0.740000,0.000000) -- (0.750000,0.000000) -- (0.760000,0.000000) -- (0.770000,0.025000) -- (0.780000,0.000000) -- (0.790000,0.000000) -- (0.800000,0.025000) -- (0.810000,0.000000) -- (0.820000,0.000000) -- (0.830000,0.000000) -- (0.840000,0.000000) -- (0.850000,0.025000) -- (0.860000,0.000000) -- (0.870000,0.000000) -- (0.880000,0.000000) -- (0.890000,0.025000) -- (0.900000,0.000000) -- (0.910000,0.000000) -- (0.920000,0.000000) -- (0.930000,0.000000) -- (0.940000,0.000000) -- (0.950000,0.000000) -- (0.960000,0.000000) -- (0.970000,0.000000) -- (0.980000,0.000000) -- (0.990000,0.000000)}

\newcommand{\DrawXGridLine}[1]{%
  \pgfmathsetmacro{\GridX}{\PanelWidth*#1}%
  \draw[alloc grid] (\GridX,0) -- (\GridX,\PanelHeight);%
}

\newcommand{\DrawYGridLine}[1]{%
  \pgfmathsetmacro{\GridY}{\PanelHeight*#1}%
  \draw[alloc grid] (0,\GridY) -- (\PanelWidth,\GridY);%
}

\newcommand{\DrawXTick}[3]{%
  \pgfmathsetmacro{\TickX}{\PanelWidth*#1}%
  \draw[alloc tick] (\TickX,0) -- (\TickX,-\TickLength);%
  \ifnum#3=1
    \node[alloc label,anchor=north,inner sep=0pt]
      at (\TickX,\XTickLabelY) {#2};%
  \fi
}

\newcommand{\DrawXTicks}[2]{%
  \ifcase#1\relax
  \or
    \DrawXGridLine{0.0}%
    \DrawXGridLine{0.2}%
    \DrawXGridLine{0.4}%
    \DrawXGridLine{0.6}%
    \DrawXGridLine{0.8}%
    \DrawXGridLine{1.0}%
    \DrawXTick{0.0}{0}{#2}%
    \DrawXTick{0.2}{1k}{#2}%
    \DrawXTick{0.4}{2k}{#2}%
    \DrawXTick{0.6}{3k}{#2}%
    \DrawXTick{0.8}{4k}{#2}%
    \DrawXTick{1.0}{5k}{#2}%
  \or
    \DrawXGridLine{0.0}%
    \DrawXGridLine{0.25}%
    \DrawXGridLine{0.5}%
    \DrawXGridLine{0.75}%
    \DrawXGridLine{1.0}%
    \DrawXTick{0.0}{0}{#2}%
    \DrawXTick{0.25}{5k}{#2}%
    \DrawXTick{0.5}{10k}{#2}%
    \DrawXTick{0.75}{15k}{#2}%
    \DrawXTick{1.0}{20k}{#2}%
  \or
    \DrawXGridLine{0.0}%
    \DrawXGridLine{0.25}%
    \DrawXGridLine{0.5}%
    \DrawXGridLine{0.75}%
    \DrawXGridLine{1.0}%
    \DrawXTick{0.0}{0}{#2}%
    \DrawXTick{0.25}{0.5k}{#2}%
    \DrawXTick{0.5}{1k}{#2}%
    \DrawXTick{0.75}{1.5k}{#2}%
    \DrawXTick{1.0}{2k}{#2}%
  \fi
}

\newcommand{\DrawYTicks}[1]{%
  \foreach \v/\lab in {
    0/0.0,
    0.25/0.25,
    0.5/0.5,
    0.75/0.75,
    1/1.0
  } {%
    \DrawYGridLine{\v}%
    \pgfmathsetmacro{\TickY}{\PanelHeight*\v}%
    \draw[alloc tick] (0,\TickY) -- (-\TickLength,\TickY);%
    \ifnum#1=1
      \node[alloc label,anchor=east,inner sep=0pt]
        at (-0.12,\TickY) {\lab};%
    \fi
  }%
}

\newcommand{\DrawAllocPanel}[6]{%
  \begin{scope}[shift={(#1,#2)}]
    \expandafter\let\expandafter\PanelRepPath\csname #6Rep\endcsname
    \expandafter\let\expandafter\PanelCovPath\csname #6Cov\endcsname
    \edef\PanelStart{\csname #6Start\endcsname}%
    \edef\PanelEnd{\csname #6End\endcsname}%

    \fill[white] (0,0) rectangle (\PanelWidth,\PanelHeight);
    \begin{scope}[x=\PanelWidth cm,y=\PanelHeight cm]
      \clip (0,0) rectangle (1,1);
      \path[fill=uncfill]
        (\PanelStart,0) -- (\PanelStart,1) --
        (\PanelEnd,1) -- (\PanelEnd,0) -- cycle;
      \path[fill=covfill]
        (\PanelStart,0) -- \PanelCovPath --
        (\PanelEnd,0) -- cycle;
      \path[fill=reprfill]
        (\PanelStart,0) -- \PanelRepPath --
        (\PanelEnd,0) -- cycle;
    \end{scope}

    \DrawYTicks{#4}
    \DrawXTicks{#3}{#5}
    \draw[alloc frame] (0,0) rectangle (\PanelWidth,\PanelHeight);

    \ifnum#5=1
      \node[alloc x label,anchor=north]
        at ({\PanelWidth/2},\XAxisLabelY)
        {Cumulative budget $B$};
    \fi
  \end{scope}%
}

\newcommand{\TopTitle}[4]{%
  \node[alloc title,align=center,anchor=south]
    at ({#1+\PanelWidth/2},{#2+\PanelHeight+0.07})
    {#3\\[1.5pt]$b^{\pi_2}=#4$};
}

\newcommand{\BottomTitle}[3]{%
  \node[alloc title,anchor=south]
    at ({#1+\PanelWidth/2},{#2+\PanelHeight+0.07})
    {$b^{\pi_1}=#3$};
}

\newcommand{\LegendPatch}[3]{%
  \fill[#1] (#2,\LegendY) rectangle ++(0.34,0.15);
  \node[alloc legend,anchor=west]
    at ({#2+0.44},{\LegendY+0.075}) {#3};
}

\resizebox{\textwidth}{!}{%
\begin{tikzpicture}[x=1cm,y=1cm]

\DrawAllocPanel{\XOne}{\TopY}{1}{1}{0}{CIFARTenCoarse}
\DrawAllocPanel{\XTwo}{\TopY}{2}{0}{0}{CIFARHundredCoarse}
\DrawAllocPanel{\XThree}{\TopY}{3}{0}{0}{SVHNCoarse}
\DrawAllocPanel{\XFour}{\TopY}{3}{0}{0}{ISICCoarse}
\DrawAllocPanel{\XFive}{\TopY}{3}{0}{0}{BRISCCoarse}

\TopTitle{\XOne}{\TopY-.1}{CIFAR-10}{1000}
\TopTitle{\XTwo}{\TopY-.1}{CIFAR-100}{1000}
\TopTitle{\XThree}{\TopY-.1}{SVHN}{100}
\TopTitle{\XFour}{\TopY-.1}{ISIC-2019}{200}
\TopTitle{\XFive}{\TopY-.1}{BRISC-2025}{200}

\DrawAllocPanel{\XOne}{\BottomY}{1}{1}{1}{CIFARTenFine}
\DrawAllocPanel{\XTwo}{\BottomY}{2}{0}{1}{CIFARHundredFine}
\DrawAllocPanel{\XThree}{\BottomY}{3}{0}{1}{SVHNFine}
\DrawAllocPanel{\XFour}{\BottomY}{3}{0}{1}{ISICFine}
\DrawAllocPanel{\XFive}{\BottomY}{3}{0}{1}{BRISCFine}

\BottomTitle{\XOne}{\BottomY-.1}{100}
\BottomTitle{\XTwo}{\BottomY-.1}{100}
\BottomTitle{\XThree}{\BottomY-.1}{20}
\BottomTitle{\XFour}{\BottomY-.1}{20}
\BottomTitle{\XFive}{\BottomY-.1}{20}

\node[alloc axis label,rotate=90]
  at (-0.82,{(\TopY+\PanelHeight)/2})
  {Branch allocation weights $w^t_k$};

\LegendPatch{reprfill}{1.8}{Representativeness}
\LegendPatch{covfill}{1.8+4.3}{Coverage}
\LegendPatch{uncfill}{1.8+7.7}{Uncertainty}

\end{tikzpicture}%
}

\caption{\textbf{State-dependent branch allocation across schedules and datasets.}
Each panel illustrates the fraction of each acquisition batch allocated by ALPS to the representativeness, coverage, and uncertainty branches (see \cref{sec:alps_allocation}) as the cumulative annotation budget increases.
Columns correspond to datasets, and rows to two example acquisition schedules per dataset.}
\label{fig:alps_alloc_grid}

\endgroup
\end{figure}
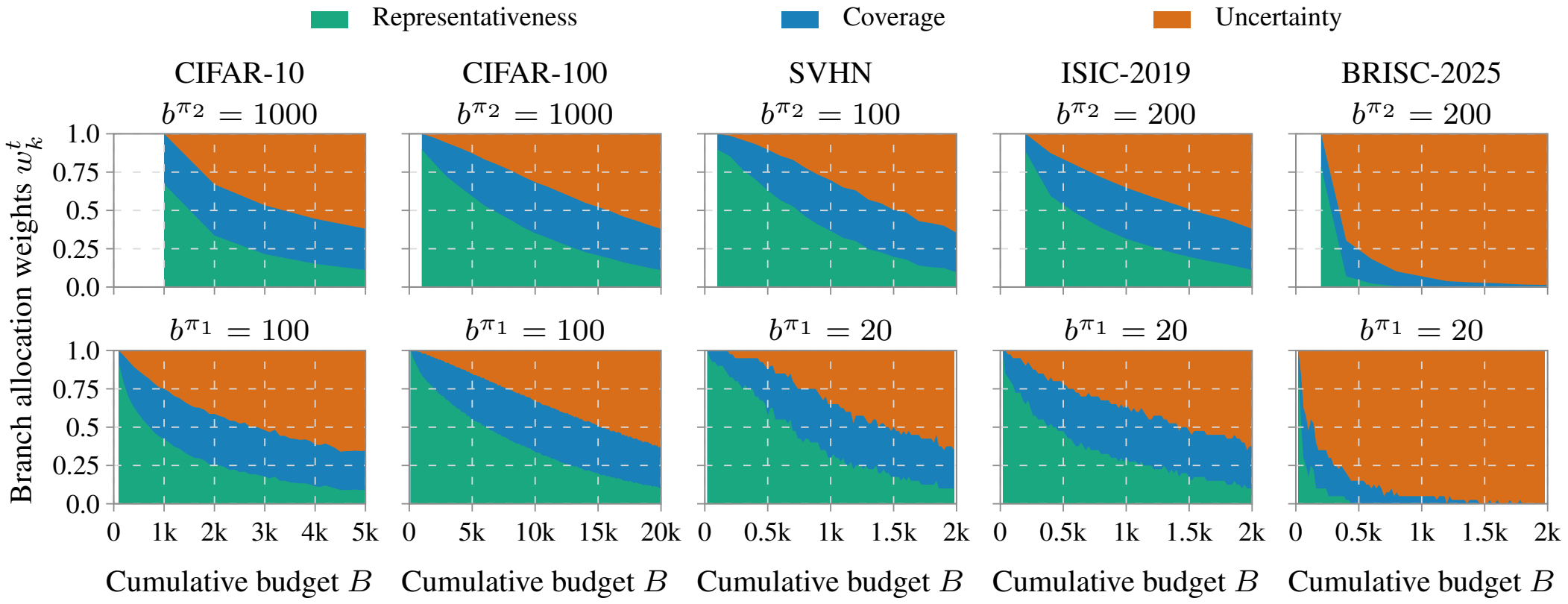

To illustrate how ALPS adapts its acquisition allocation throughout learning, \cref{fig:alps_alloc_grid} shows the branch weights $w^t_k$ (\cref{sec:alps_allocation}) for two example acquisition schedules per dataset.
These schedules are used to visualize allocation dynamics, while the quantitative schedule-gap comparisons use the evaluation schedules defined in \cref{tab:app_grids}.
Across datasets and schedules, ALPS shifts allocation from representativeness toward uncertainty, with coverage contributing throughout the trajectory.

Within each dataset, the two acquisition schedules follow a broadly similar allocation progression despite providing a different number of model updates. 
At the same time, the trajectories retain schedule-specific shifts when the estimated learner states differ.
Thus, ALPS preserves a common high-level progression without reducing the allocation to a fixed function of annotation budget.

Across datasets, the transition timing differs substantially. 
For instance, BRISC2025 shifts rapidly toward uncertainty, while CIFAR-100 retains representativeness and coverage for considerably longer.
These differences are consistent with datasets reaching comparable learner states at different rates due to their different characteristics such as the number of classes, image modality and appearance (\eg, grayscale or RGB), and image resolution.
Thus, similar allocation transitions do not necessarily occur at the same annotation budgets.
This behavior is exactly what state conditioning is intended to capture because ALPS does not impose fixed annotation-budget thresholds for mechanism transitions, but allows the allocation to evolve according to the estimated learner state.
This is consistent with the mechanism-driven analysis of \citet{machnio:2026:mechanism}, which showed that acquisition transitions depend on learning progress rather than universal budget thresholds.

\subsection{Which ALPS Components Contribute to its Predictive Performance?}

Having established how ALPS adapts its allocation across schedules and datasets, we also investigate which components contribute to its predictive performance.
\cref{tab:alps_ablation_aulc} reports the change in $\mathrm{AULC}_{\log}$ relative to full ALPS when modifying the learner state estimation, allocation estimation, or acquisition branches.

\textbf{Learner state estimation.}
Using only the geometric deficit $r^t$ or the predictive deficit $\rho^t$ has little effect on CIFAR-10/100 but consistently reduces predictive performance on the two medical datasets, supporting their complementary use.
Estimating the learner state using the cumulative budget also degrades performance on the medical datasets, while estimating it using only the round progress produces the largest drop in the table, \ie, $-7.49\%$ on BRISC2025.
These results support conditioning acquisition on the observed learner rather than on budget or round progress.

\begin{table}[t]
\centering
\caption{\textbf{Ablation of ALPS components.}
Each variant changes one component, keeping the remaining configuration, training protocol, and seeds fixed.
The first row reports ALPS $\mathrm{AULC}_{\log}$ ($\%$); other rows show variant $-$ ALPS ($\%$).
Variant definitions are provided in \cref{app:ablation_details}.}
\label{tab:alps_ablation_aulc}
\small
\begin{tabularx}{\textwidth}{lCCCC}
\toprule
Variant
& CIFAR-10
& CIFAR-100
& ISIC2019
& BRISC2025
\\
\midrule
\rowcolor{highlight} ALPS 
& $66.91_{\pm 0.15}$ 
& $33.41_{\pm 0.15}$
& $59.61_{\pm 0.57}$
& $92.92_{\pm 0.26}$ \\
\midrule
\multicolumn{5}{l}{\textit{Learner state estimation}} \\
State from $r^t$ only (\geo{})
& $-0.10_{\pm 0.98}$
& $+0.16_{\pm 1.64}$
& $-0.92_{\pm 1.12}$
& $-1.14_{\pm 0.63}$ \\
State from $\rho^t$ only
& $+0.26_{\pm 1.30}$
& $-0.14_{\pm 1.96}$
& $-0.86_{\pm 1.96}$
& $-1.66_{\pm 0.96}$ \\
State from cumulative budget
& $-0.03_{\pm 1.96}$
& $+0.01_{\pm 0.73}$
& $-1.63_{\pm 1.22}$
& $-0.82_{\pm 2.02}$ \\
State from round progress
& $-0.73_{\pm 1.32}$
& $-0.29_{\pm 0.53}$
& $-1.33_{\pm 0.91}$
& $-7.49_{\pm 1.24}$ \\
\midrule
\multicolumn{5}{l}{\textit{Allocation estimation}} \\
Fixed equal allocation
& $+0.23_{\pm 1.21}$
& $+0.47_{\pm 0.76}$
& $-1.70_{\pm 1.29}$
& $-1.03_{\pm 0.64}$ \\
Alternative allocation mapping
& $+0.14_{\pm 1.82}$
& $+0.12_{\pm 0.68}$
& $-1.98_{\pm 1.63}$
& $-0.29_{\pm 1.34}$ \\
Single state estimate
& $+0.13_{\pm 1.71}$
& $-0.11_{\pm 0.13}$
& $-1.96_{\pm 0.79}$
& $-1.70_{\pm 0.79}$\\
\midrule
\multicolumn{5}{l}{\textit{Acquisition branches}} \\
No representativeness
& $+0.14_{\pm 1.69}$
& $+0.59_{\pm 0.51}$
& $-3.36_{\pm 2.69}$
& $-2.09_{\pm 1.85}$ \\
No coverage
& $+0.32_{\pm 1.61}$
& $-0.32_{\pm 0.55}$
& $-1.71_{\pm 1.18}$
& $-2.46_{\pm 1.31}$ \\
No uncertainty
& $-0.04_{\pm 1.41}$
& $-0.10_{\pm 0.46}$
& $-1.69_{\pm 0.98}$
& $-1.13_{\pm 1.20}$ \\
\bottomrule
\end{tabularx}
\vspace{-1em}
\end{table}
\begin{table}[t]
    \centering
    \caption{\textbf{Acquisition time on CIFAR-100.} 
    Seconds per acquisition batch at early, transition, and late stages using an acquisition batch size of $b^{\pi}=1{,}000$, excluding classifier training.
    Values report mean $\pm$ standard deviation over three seeds.
    The highlighted row corresponds to full ALPS.}
\label{tab:alps_acquisition_time}
    \small
    \begin{tabularx}{\textwidth}{lCCC}
        \toprule
        Method
        &  Early ($B=900$)
        & Transition ($B=13{,}500$)
        & Late ($B=22{,}000$) \\
        \midrule
        TypiClust
        & $108.6_{\pm8.6}$
        & $109.0_{\pm1.4}$
        & $106.8_{\pm 1.9}$ \\
        CoreSet
        & $25.8_{\pm3.0}$
        & $23.9_{\pm0.2}$
        & $25.5_{\pm1.8}$ \\
        Margin
        & $20.8_{\pm0.8}$
        & $19.3_{\pm0.1}$
        & $14.9_{\pm0.2}$ \\
        \midrule
        \rowcolor{highlight} ALPS
        & $130.6_{\pm7.7}$
        & $107.4_{\pm 0.4}$
        & $79.9_{\pm 0.7}$ \\
        ALPS-val
        & $143.2_{\pm9.0}$
        & $123.0_{\pm 0.5}$
        & $88.6_{\pm 0.7}$ \\
        ALPS w/o TypiClust
        & $45.2_{\pm2.2}$
        & $50.9_{\pm11.7}$
        & $39.4_{\pm0.5}$ \\
        ALPS w/o CoreSet
        & $122.6_{\pm8.0}$
        & $98.5_{\pm 0.3}$
        & $39.4_{\pm0.5}$ \\
        ALPS w/o Margin
        & $112.6_{\pm 5.0}$
        & $98.8_{\pm 0.7}$
        & $77.4_{\pm1.4}$ \\
        \bottomrule
    \end{tabularx}
\end{table}

\textbf{Allocation estimation.}
A fixed equal allocation slightly improves predictive performance on CIFAR-10/100 but reduces $\mathrm{AULC}_{\log}$ by $1.70\%$ and $1.03\%$ on ISIC2019 and BRISC2025, respectively, showing that a fixed branch mixture is not uniformly preferable.
Similarly, replacing the proposed mapping (Eq.~\ref{eq:allocation_scores}) or the five midpoint estimates (Eq.~\ref{eq:midpoints}) reduces performance on the medical datasets, supporting both our allocation mapping and within-batch integration.

\textbf{Acquisition branches.}
Branch usefulness is strongly dataset dependent.
Removing representativeness or coverage slightly improves performance on some CIFAR settings but substantially reduces it on the medical datasets, while removing uncertainty lowers the mean $\mathrm{AULC}_{\log}$ on all four datasets.
Because no single branch is uniformly preferable across datasets, ALPS retains complementary mechanisms and adapts their relative allocation as the learner evolves.

Taken together, these ablations support the state-conditioned design of ALPS, as neither fixed allocation progressions nor individual acquisition mechanisms are consistently preferable across datasets.
Complementary three-schedule experiments show that replacing within-batch integration with a single state estimate can also increase schedule sensitivity, especially on BRISC2025 ($3.80\%$ vs. $0.83\%$ for ALPS; \cref{app:three_schedules}).

\subsection{The Cost of Adaptive Allocation}
\label{sec:exp_compute}

ALPS uses three acquisition branches and therefore adds computational overhead.
\cref{tab:alps_acquisition_time} reports acquisition time excluding classifier training.
At the early stage, ALPS requires $129.4$ seconds per acquisition, compared with $94.7$ seconds for TypiClust.
Disabling the representativeness branch reduces this to $42.5$ seconds, showing that TypiClust accounts for most of the acquisition overhead.
As ALPS shifts allocation away from representativeness, its acquisition time decreases to $89.0$ seconds at the late stage, compared with $100.9$ seconds for TypiClust alone.
Thus, adaptive allocation adds computation, but its cost decreases as the learner state shifts allocation toward cheaper branches.

\section{Conclusion}
\label{sec:conclusion}

Active learning is typically evaluated as if annotation budget fully characterized learning progress, yet the same budget can yield different accuracies under different acquisition schedules.
We formalize this dependence through schedule consistency and the schedule gap, and show across five natural and medical image classification datasets that schedule sensitivity varies substantially and does not necessarily align with predictive performance.
Additionally, we introduce ALPS, a state-conditioned scheduler that allocates each batch across representativeness, coverage, and uncertainty using the estimated learner state.
ALPS combines strong predictive performance with low schedule sensitivity, with its largest gains on the medical imaging datasets, while its allocation adapts across datasets and schedules rather than following fixed budget-dependent transitions.
Ablations further show that budget- or round-based progress estimates can substantially degrade performance, supporting learner-state conditioning.
Our experimental results reinforce that annotation budget is an incomplete description of learning progress, motivating acquisition strategies that respond to the current learner state.

\subsection*{AI Use Statement}

We used generative AI tools to assist with implementation and code debugging, related-work searches, language editing and rephrasing of manuscript text, and converting existing PNG plots into TikZ figures.
Generative AI was not used to originate the research question or proposed method, nor to generate experimental results.
It was also used to help organize results produced by our experiments into the tables and figures presented in the paper and appendix.
All AI-assisted code, figures, and text were reviewed and verified by the authors.
We take responsibility for the complete content of this work.

\subsection*{Ethics Statement}
This work uses publicly available datasets and does not involve human subjects or the collection of new personal data.

\subsection*{Reproducibility Statement}
We build on an open-source active learning repository and implement ALPS within the same experimental framework.
The main paper specifies the method, evaluation protocol, and reported metrics, while the appendix provides implementation details, theoretical results, validation protocol, experimental settings, and additional results.
All experiments use fixed data splits and random seeds as described in the paper.
The source code will be released upon acceptance.

\subsection*{Acknowledgements}
This project has received funding from the Pioneer Centre for AI, DNRF, grant number P1. 
Dustin Carrión-Ojeda has been funded by the Deutsche Forschungsgemeinschaft (DFG, German Research Foundation) under Germany's Excellence Strategy -- EXC-3057.
Simone Schaub-Meyer has been partially funded by the DFG under project number 529680848.

\bibliography{short,iclr2027_conference}
\bibliographystyle{iclr2027_conference}

\clearpage
\appendix
\crefalias{section}{appendix}
\crefalias{subsection}{appendix}

\section{ALPS Implementation Details}
\label{app:alps_implementation}

We provide implementation details for the learner-state estimator, within-batch state approximation, and acquisition batch construction introduced in \cref{sec:ALPS}.

\subsection{Feature Discrepancy and Normalization}
\label{app:alps_state_details}

Let $f$ denote a frozen, $\ell_2$-normalized self-supervised feature extractor and let $\mathcal{R} \subset \mathcal{V}$ be the fixed reference subset used in \cref{eq:geometric_deficit}, containing at most $10{,}000$ examples. 
For any nonempty set of examples $\mathcal{S}$, we compute feature discrepancy as in~\citep{machnio:2026:mechanism}, \ie,
\begin{equation}
    \operatorname{FD}(\mathcal{S})
    =
    \frac{1}{|\mathcal{R}|}
    \sum_{x\in\mathcal{R}}
    \min_{z\in\mathcal{S}}
    \left(1-f(x)^\top f(z)\right).
    \label{eq:app_feature_discrepancy}
\end{equation}
Thus, $\operatorname{FD}(\mathcal{S})$ is the mean cosine distance from each reference example to its nearest example in $\mathcal{S}$. 
This computation does not require any labels; therefore, $\mathcal{R}$ and $\mathcal{S}$ can be unlabeled.

For a dataset with $C$ classes, we estimate the normalization constant $\operatorname{FD}(\mathcal{C})$ once per run by averaging the feature discrepancy of five seeded random subsets $\mathcal{C}=\left\{\mathcal{S}_1,\ldots,\mathcal{S}_5\right\}$ with examples drawn from the training set, \ie, $\mathcal{S}_i \cap \mathcal{R} = \emptyset$:
\begin{equation}
    \operatorname{FD}(\mathcal{C})
    =
    \frac{1}{5}
    \sum_{\mathcal{S}_i\in\mathcal{C}}
    \operatorname{FD}(\mathcal{S}_i),
    \qquad
    |\mathcal{S}_i|=C.
    \label{eq:app_fd_normalization}
\end{equation} 
This normalization constant is fixed throughout the acquisition trajectory, and we assume $\mathrm{FD}(\mathcal{C}){>}0$.

\textbf{Monotonicity of feature discrepancy.}
For a fixed reference set and feature extractor, feature discrepancy cannot increase when the comparison set expands,
\begin{equation}
    \mathcal{S}\subseteq\mathcal{S}'
    \quad\Longrightarrow\quad
    \operatorname{FD}(\mathcal{S}')
    \leq
    \operatorname{FD}(\mathcal{S}).
    \label{eq:app_fd_monotonicity}
\end{equation}
Adding candidates to the nearest-neighbor minimization cannot increase the minimum distance for any reference example. 
The geometric deficit $r^t$ (Eq.~\ref{eq:geometric_deficit}) inherits this property for a fixed $\mathrm{FD}(\mathcal{C})$. 
However, this property applies only to the geometric component; thus, the joint learner state $s^t$ (Eq.~\ref{eq:learner_state}) may still vary non-monotonically because the predictive deficit $\rho^t$ (Eq.~\ref{eq:predictive_deficit}) can change after retraining the classifier.

\textbf{Self-supervised features.}
For all datasets, we use a ResNet-18 feature extractor $f$ pretrained using SimCLR.
The extractor remains frozen throughout acquisition, and its features are $\ell_2$-normalized before computing feature discrepancy.
The same frozen representation is used by TypiClust and by CoreSet at cold start.

\subsection{Within-Batch State Approximation}
\label{app:alps_midpoint_details}

At round $t$, let $\mathcal{\tilde{U}}^t=\left\{o^t_1,\ldots,o^t_{|\mathcal{U}^t|}\right\}$ be the seeded random ordering of the unlabeled pool described in \cref{sec:alps_allocation}. 
For midpoint $l$, with temporary prefix size $u^t_l$ (Eq.~\ref{eq:midpoints}), we define the temporarily augmented labeled set
$
    \mathcal{L'}^t_l
    =
    \mathcal{L}^t
    \cup
    \{o^t_1,\ldots,o^t_{u^t_l}\}.
$
The same ordering is used at all five midpoints, so the prefixes are nested. We assume $u^t_l>0$ for the acquisition schedules considered in this work; therefore, every augmented labeled set $\mathcal{L'}^t_l$ is nonempty, including when $\mathcal{L}^t=\emptyset$.
The temporarily added examples remain unlabeled because labels are neither required nor accessed by \cref{eq:app_feature_discrepancy}.

Using the round-level predictive deficit $\rho^t$, which remains fixed within the batch approximation, the midpoint learner-state estimate is
\begin{equation}
    \hat{s}^t_l(\mathcal{L'}^t_l,h^t)
    =
    \sqrt{
        r^t\left(\mathcal{L'}^t_l\right)
        \rho^t \left(h^t\right)
    }.
    \label{eq:app_proxy_state}
\end{equation}
At cold start, when no trained classifier is available, we instead use $\hat{s}^t_l=r^t(\mathcal{L'}^t_l)$, consistently with the geometric-only learner-state estimate described in \cref{sec:alps_allocation}.
These estimates are converted to midpoint allocations using \cref{eq:allocation_scores,eq:allocation_simplex,eq:allocation_sharpening}, and averaged according to \cref{eq:integrated_allocation}.
The midpoint approximation estimates how geometric coverage changes as the batch grows, but it does not predict the examples selected by the acquisition branches or the classifier response after retraining.

\subsection{Integer Allocation and Batch Construction}
\label{app:alps_batch_details}

Let $\mathbf{w}^t$ denote the integrated round-level allocation from \cref{eq:integrated_allocation}.
The branch budget is defined as
\begin{equation}
    z_k^t=b^\pi w_k^t,
    \qquad k\in\{1,2,3\}.
    \label{eq:app_fractional_budget}
\end{equation}
Largest-remainder rounding first assigns $\lfloor z_k^t\rfloor$ examples to each branch.
The remaining positions are assigned in decreasing order of the fractional remainders $z_k^t-\lfloor z_k^t\rfloor$, producing integer budgets
\begin{equation}
    b_k^t\in\mathbb{Z}_{\geq 0},
    \qquad
    \sum_{k=1}^3 b_k^t=b^\pi.
    \label{eq:app_integer_budget}
\end{equation}
Only branches with $b_k^t>0$ are executed.

The representativeness, coverage, and uncertainty branches use TypiClust~\citep{hacohen:2022:active}, CoreSet~\citep{sener:2018:active}, and Margin sampling~\citep{scheffer:2001:active}, respectively. 
\mbox{TypiClust} uses the feature extractor $f$ with self-supervised pretrained weights, which remain frozen throughout acquisition.
CoreSet uses the penultimate-layer classifier features when a trained classifier is available and the frozen representation from $f$ at cold start.
Margin uses the current classifier predictions.

\textbf{Cold-start allocation.}
When no trained classifier is available, the uncertainty branch is disabled as described in \cref{sec:alps_allocation}. 
Let $\bar{\mathbf{w}}^1$ denote the integrated allocation before disabling uncertainty.
At the first acquisition round with $B^\pi_0=0$, the final allocation is obtained by redistributing the uncertainty weight proportionally across representativeness and coverage:
\begin{equation}
    \begin{aligned}
    w_{1}^{1}
    &=
    \frac{\bar{w}_{1}^1}
    {\bar{w}_{1}^1+\bar{w}_{2}^1},
    \\
    w_{2}^{1}
    &=
    \frac{\bar{w}_{2}^1}
    {\bar{w}_{1}^1+\bar{w}_{2}^1},
    \\
    w_{3}^{1}&=0,
    \end{aligned}
    \label{eq:app_cold_start_allocation}
\end{equation}
where the branch indices $1$, $2$, and $3$ correspond to representativeness, coverage and uncertainty, respectively.

\textbf{Candidate combination.}
Each executed branch returns candidates according to its allocated integer budget $b^t_k$.
ALPS merges the candidate sets in the fixed order of representativeness, coverage, and uncertainty, removes duplicate examples, and truncates the merged set to the requested batch size if necessary.
If fewer than $b^\pi$ distinct examples remain, the missing positions are filled using frozen-feature typicality, followed by seeded uniform sampling from the remaining unlabeled set if needed. 
The resulting acquisition batch contains $b^\pi$ distinct examples whenever the unlabeled set contains at least $b^\pi$ candidates.

\section{Theoretical Properties of ALPS}
\label{app:alps_theory}

We establish continuity of the state-dependent allocation mapping and bound the approximation error of midpoint integration along an ideal allocation trajectory. 
The results only concern allocation, not the schedule gap in \cref{def:schedule_gap}.

\subsection{Lipschitz Continuity of the Allocation Mapping}

\begin{proposition}[Lipschitz allocation]
\label{prop:alps_allocation_lipschitz}
For $0 \le \tau<1/3$ and $\beta\geq 1$, the midpoint allocation weights $\tilde{\mathbf{w}}^t_l: [0,1]\rightarrow\mathbb{R}^3$ defined in
\cref{eq:allocation_scores,eq:allocation_simplex,eq:allocation_sharpening} are Lipschitz continuous. 
In particular,
there exists a finite constant $L_w$ such that
\begin{equation}
    \left\|
        \tilde{\mathbf{w}}^t_l(s)
        -
        \tilde{\mathbf{w}}^t_l(s')
    \right\|
    \leq L_w|s-s'|,
    \qquad
    \forall s,s'\in[0,1].
    \label{eq:app_allocation_lipschitz}
\end{equation}
\end{proposition}

\begin{proof}
The sum of the unnormalized scores is
\begin{equation}
    D(s)
    =
    s^2+s(1-s)+(1-s)^2
    =
    1-s+s^2
    \geq\frac{3}{4}.
\end{equation}
Each normalized weight $w^t_{l,k}(s)=a^t_{l,k}(s)/D(s)$ is therefore continuously differentiable on $[0,1]$ and hence Lipschitz continuous.

For $\beta\geq 1$, the function
\begin{equation}
    q(x)=\max(x-\tau,0)^\beta
\end{equation}
is Lipschitz continuous on $[0,1]$.
Because the normalized weights sum to one, $\max_k w^t_{l,k}(s)\geq 1/3$, giving
\begin{equation}
    \sum_{k=1}^3q(w^t_{l,k}(s))
    \geq
    (1/3-\tau)^\beta
    >0.
\end{equation}
Thus, the denominator of the sharpened allocation is bounded away from zero.
Each component of $\tilde{\mathbf{w}}^t_l(s)$ is a ratio of Lipschitz functions with a bounded-away-from-zero denominator and is therefore Lipschitz continuous.
\end{proof}

In particular, if $s=\hat{s}^t_l$ and $s'=\hat{s'}^t_l$ are two estimates of the same learner state, \cref{eq:app_allocation_lipschitz} bounds
the resulting allocation difference by $L_w|\hat{s}^t_l-\hat{s'}^t_l|$. This statement does not bound state-estimation error itself.

\subsection{Midpoint Approximation of an Ideal Trajectory}

Let $g:[B,B+b^\pi]\rightarrow\mathbb{R}^3$ be an ideal allocation trajectory.
We define its interval-average allocation and $n$-point midpoint approximation as
\begin{align}
    \mathbf{w}^{*}(B,b^\pi)
    &=
    \frac{1}{b^\pi}
    \int_B^{B+b^\pi}g(u)\,du,
    \label{eq:app_ideal_average}
    \\
    \widehat{\mathbf{w}}_n(B,b^\pi)
    &=
    \frac{1}{n}
    \sum_{j=0}^{n-1}
    g\left(
        B+\frac{b^\pi(j+1/2)}{n}
    \right).
    \label{eq:app_ideal_midpoint}
\end{align}

\begin{proposition}[Midpoint approximation]
\label{prop:alps_midpoint_bound}
If $g$ is $L$-Lipschitz continuous with respect to the chosen norm, then
\begin{equation}
    \left\|
        \widehat{\mathbf{w}}_n(B,b^\pi)
        -
        \mathbf{w}^{*}(B,b^\pi)
    \right\|
    \leq
    \frac{Lb^\pi}{4n}.
    \label{eq:app_midpoint_bound}
\end{equation}
By comparison, the beginning-of-round approximation satisfies
\begin{equation}
    \left\|
        g(B)-\mathbf{w}^{*}(B,b^\pi)
    \right\|
    \leq
    \frac{Lb^\pi}{2}.
    \label{eq:app_start_bound}
\end{equation}
\end{proposition}

\begin{proof}
Partition $[B,B+b^\pi]$ into $n$ subintervals of width $h=b^\pi/n$, with midpoints $c_j$. By the triangle inequality and the Lipschitz condition,
\begin{align}
    &\left\|
        \widehat{\mathbf{w}}_n(B,b^\pi)
        -
        \mathbf{w}^{*}(B,b^\pi)
    \right\|
    \nonumber\\
    &\quad\leq
    \frac{1}{b^\pi}
    \sum_{j=0}^{n-1}
    \int_{c_j-h/2}^{c_j+h/2}
    \|g(c_j)-g(u)\|\,du
    \nonumber\\
    &\quad\leq
    \frac{L}{b^\pi}
    \sum_{j=0}^{n-1}
    \int_{-h/2}^{h/2}|v|\,dv
    \nonumber\\
    &\quad=
    \frac{Lnh^2}{4b^\pi}
    =
    \frac{Lb^\pi}{4n}.
\end{align}
For the beginning-of-round estimate,
\begin{align}
    \left\|
        g(B)-\mathbf{w}^{*}(B,b^\pi)
    \right\|
    &\leq
    \frac{1}{b^\pi}
    \int_B^{B+b^\pi}
    \|g(B)-g(u)\|\,du
    \nonumber\\
    &\leq
    \frac{L}{b^\pi}
    \int_0^{b^\pi} v\,dv
    =
    \frac{Lb^\pi}{2}.
\end{align}
\end{proof}

For the five-point rule used by ALPS, the ideal midpoint bound is $Lb^\pi/20$, compared with $Lb^\pi/2$ for beginning-of-round allocation. 
These are worst-case upper bounds, not a guarantee that midpoint integration has lower error for every trajectory.

\subsection{Different Partitions of a Common Trajectory}

Consider two schedules that partition the same interval $[B,B+H]$ and follow a common ideal allocation trajectory
$g$. 
Let partition $P$ contain intervals of lengths $b_1,\ldots,b_R$, where $\sum_{i=1}^{R}b_i=H$.

For each interval $i$, let $\widehat{\mathbf{w}}_{n,i}$ be its $n$-point midpoint approximation.
The budget-weighted aggregate is
\begin{equation}
    \widehat{\mathbf{G}}_{P}
    =
    \frac{1}{H}
    \sum_{i=1}^{R}
    b_i\widehat{\mathbf{w}}_{n,i}.
    \label{eq:app_partition_aggregate}
\end{equation}

\begin{corollary}[Common-trajectory partitions]
\label{cor:alps_partition_bound}
If $g$ is $L$-Lipschitz continuous,
then
\begin{equation}
    \left\|
        \widehat{\mathbf{G}}_{P}
        -
        \frac{1}{H}
        \int_B^{B+H}g(u)\,du
    \right\|
    \leq
    \frac{L}{4nH}
    \sum_{i=1}^{R}b_i^2.
    \label{eq:app_partition_error}
\end{equation}
For another partition $Q$ of the same
interval, with interval lengths
$c_1,\ldots,c_S$,
\begin{equation}
    \left\|
        \widehat{\mathbf{G}}_{P}
        -
        \widehat{\mathbf{G}}_{Q}
    \right\|
    \leq
    \frac{L}{4nH}
    \left(
        \sum_{i=1}^{R}b_i^2
        +
        \sum_{j=1}^{S}c_j^2
    \right).
    \label{eq:app_partition_difference}
\end{equation}
\end{corollary}

\begin{proof}
Applying
\cref{prop:alps_midpoint_bound}
to interval $i$ gives an approximation
error of at most $Lb_i/(4n)$.
Weighting this error by $b_i/H$
and summing yields
\begin{equation}
    \frac{1}{H}
    \sum_{i=1}^{R}
    b_i\frac{Lb_i}{4n}
    =
    \frac{L}{4nH}
    \sum_{i=1}^{R}b_i^2.
\end{equation}
Both partitions approximate the same exact interval average. 
The bound on their difference follows by the triangle inequality.
\end{proof}

\textbf{Scope of the analysis.}
The midpoint approximation assumes exact evaluations along an ideal Lipschitz allocation trajectory, while the partition comparison additionally assumes that different schedules follow the same trajectory. 
In ALPS, intermediate states are approximated using random unlabeled prefixes and the predictive deficit is held fixed within a batch. 
Moreover, different acquisition schedules may induce different learning trajectories.
Therefore, the bounds motivate the integration rule but do not establish a bound on actual cross-schedule allocation differences or guarantee a smaller  schedule gap.



\section{Experimental Protocol and Metrics}
\label{app:experimental_details}

\subsection{Training and Implementation Details}
\label{app:training_details}

\textbf{Classifier training.}
All classifiers are trained with stochastic gradient descent (SGD) using Nesterov momentum $0.9$, weight decay $3\times10^{-4}$, a cosine learning-rate schedule with an initial learning rate of $0.025$, and a batch size of $64$.
After each acquisition round, classifiers are reinitialized and trained from scratch on the updated labeled set, using the same protocol.
All acquisition methods use the same classifier training and evaluation protocol within each dataset.
We use standard image augmentations for all methods, including random cropping and horizontal flipping.

\textbf{ProbCover configuration.}
We evaluate ProbCover~\citep{yehuda:2022:active} using a fixed Euclidean neighborhood radius of $\delta=0.6$ across datasets, without applying any dataset dependent radius selection heuristic.
However, since ProbCover is known to be sensitive to this parameter~\citep{bae:2024:generalized}, we keep its results for completeness but exclude them from the main conclusions.

\textbf{TCM configuration.}
We reimplement TCM~\citep{doucet:2024:bridging} using the authors' recommended heuristic, selecting examples with TypiClust while the labeled set contains fewer than $20C$ examples, where $C$ is the number of classes, and switching to Margin afterwards.
The transition criterion is checked at the beginning of each acquisition round, so each batch is selected entirely by one method.
Consequently, the effective transition occurs at the next batch boundary, which can differ across acquisition schedules.
For example, TCM switches after $160$ and $200$ labels on ISIC2019, and after $80$ and $200$ labels on BRISC2025, for batch sizes of $20$ and $200$, respectively.
We apply the same rule across datasets and schedules without tuning the transition point and use the common classifier training protocol used by all other methods.

\textbf{Implementation and hardware.}
All methods are implemented in PyTorch.
The main experiments were run on NVIDIA A100, TITAN RTX, and Quadro RTX 6000 GPUs.
The acquisition-time measurements in \cref{tab:alps_acquisition_time} were obtained on a single NVIDIA A100 GPU, using the same hardware and software configuration for all compared methods.

\subsection{Validation Set and Information Access}
\label{app:alps_validation}

Before starting the acquisition process on a dataset, we hold out $10\%$ of the original training examples using a seeded, non-stratified split.
Methods and schedules under a matched seed share exactly the same validation split.
Validation examples are excluded from classifier parameter fitting and the unlabeled acquisition set. 
All methods use the validation set under the common training protocol for checkpoint selection. Consequently, validation supervision already influences the trained classifier used by prediction-based acquisition methods through model selection. ALPS additionally reuses the validation classification error to estimate the predictive deficit \(\rho^t\) in Eq.~\ref{eq:predictive_deficit} and thereby modulate its branch allocation. Thus, ALPS does not access any additional labeled examples relative to the baselines, but makes additional use of the shared validation supervision as an acquisition signal, although the same validation set is available to all methods.
Moreover, validation labels are not counted toward the reported acquisition budget.
The test set is used only for evaluation and is disjoint from the training and validation sets.

To evaluate the influence of this additional validation supervision, we consider two settings.
First, \geo{} estimates the learner state using only the geometric deficit $r^t$, without using validation labels for guiding acquisition.
Second, we evaluate ALPS using smaller subsets of validation labels to estimate the predictive deficit $\rho^t$.
In both settings, the complete validation set remains available for checkpoint selection, following the common training protocol used by all evaluated methods.
Results are provided in \cref{app:alps_geo}.


\subsection{Acquisition Schedules and Evaluation Ranges}
\label{app:exp_grids}

The results in \cref{fig:teaser}(c) and \cref{fig:aulc_deficit_gap_summary} use two acquisition schedules per dataset.
Both the $\mathrm{AULC}$ deficit and schedule gap are evaluated over cumulative budgets shared by the two schedules.
For schedules with smaller acquisition batches, intermediate observations that are not shared by the paired schedule are excluded.
The top part of \cref{tab:app_grids} reports the batch sizes and evaluated budget ranges used for these comparisons.

The ablations in \cref{tab:alps_ablation_aulc} use a single acquisition schedule per dataset because they report only $\mathrm{AULC}_{\log}$ and do not require cross-schedule comparisons.
The extended budget experiments in \cref{tab:app_long_budget} also use the same single schedules, but evaluate linear $\mathrm{AULC}$ over longer budget ranges.
The bottom part of \cref{tab:app_grids} reports the corresponding schedules and evaluation ranges.

\begin{table}[t]
\centering
\caption{\textbf{Acquisition schedules and evaluation ranges.}
The top part reports the paired schedules used in \cref{fig:teaser}(c) and \cref{fig:aulc_deficit_gap_summary}, while the bottom part reports the single schedules used for the ablations in \cref{tab:alps_ablation_aulc,tab:app_long_budget}.}
\label{tab:app_grids}
\small
\begin{tabularx}{\textwidth}{@{}l@{\hspace{4.5em}}XXl@{}}
\toprule
Dataset & Fine schedule ($b^{\pi_1}$) & Coarse schedule ($b^{\pi_2}$) & Evaluated range (step)\\
\midrule
CIFAR-10 & $10$ & $100$ & $100$--$1{,}000$ ($100$)\\
CIFAR-100 & $100$ & $1{,}000$ & $1{,}000$--$5{,}000$ ($1{,}000$)\\
SVHN & 20 & $100$ & $100$--$1{,}000$ ($100$)\\
ISIC2019 & $20$ & $200$ & $200$--$1{,}000$ ($200$)\\
BRISC2025 & $20$ & $200$ & $200$--$1{,}000$ ($200$)\\
\midrule
CIFAR-10 & $1{,}000$ & -- & $1{,}000$--$10{,}000$ ($1{,}000$)\\
CIFAR-100 & $1{,}000$ & -- & $1{,}000$--$20{,}000$ ($1{,}000$)\\
ISIC2019 & $200$ & -- & $200$--$4{,}400$ ($200$)\\
BRISC2025 & $200$ & -- & $200$--$4{,}400$ ($200$)\\
\bottomrule
\end{tabularx}
\end{table}

\subsection{Predictive Performance and Schedule Gap}
\label{app:exp_metrics}

Because accuracy at a single annotation budget captures only one point along the learning trajectory, we measure predictive performance using the normalized area under the learning curve.
For dataset $d$, method $\mathsf{M}$, and acquisition schedule $\pi$, let $0<B_1<\cdots<B_J$ denote the evaluated budgets.
The linear-budget $\mathrm{AULC}$ is defined as:
\begin{equation}
\mathrm{AULC}(d, \mathsf{M}, \pi)
= \frac{1}{B_J - B_1}
\sum_{j=1}^{J-1}
\frac{\mathrm{Acc}(\mathsf{M}, \pi, B_j) + \mathrm{Acc}(\mathsf{M}, \pi, B_{j+1})}{2}
\left(B_{j+1} - B_j\right).
\label{eq:aulc}
\end{equation}
The complementary $\mathrm{AULC}_{\log}$ uses the same observations but on a logarithmic budget axis: \begin{equation}
\label{eq:aulc_log}
\mathrm{AULC}_{\log}(d,\mathsf{M},\pi)
=
\frac{1}{\log(B_{J}/B_1)}
\sum_{j=1}^{J-1}
\frac{
\operatorname{Acc}(\mathsf{M},\pi,B_j)
+
\operatorname{Acc}(\mathsf{M},\pi,B_{j+1})
}{2}
\log\!\left(\frac{B_{j+1}}{B_j}\right).
\end{equation}

Linear $\mathrm{AULC}$ gives equal weight to equal absolute budget intervals, while $\mathrm{AULC}_{\log}$ gives equal weight to equal multiplicative increases in annotation budget.
We use linear $\mathrm{AULC}$ as the primary predictive performance metric.
However, for the component ablations in \cref{tab:alps_ablation_aulc}, we additionally use $\mathrm{AULC}_{\log}$ to place greater relative emphasis on the label-scarce regime, where differences in acquisition behavior are particularly relevant.

Each experiment uses three random seeds. For the main comparisons,  $\Pi=\{\pi_1,\pi_2\}$; for the ablations, $\Pi=\{\pi_1\}$.
We first average the predictive performance metric across schedules and then across seeds.
\begin{equation}
\label{eq:mean_aulc}
\overline{\mathrm{AULC}}(d,\mathsf{M})
=
\frac{1}{3}
\sum_{i=1}^3
\frac{1}{|\Pi|}
\sum_{\pi\in\Pi}
\mathrm{AULC}^i(d,\mathsf{M},\pi),
\end{equation}
where $\mathrm{AULC}^i(d,\mathsf{M},\pi)$ corresponds to the $\mathrm{AULC}$ for seed $i$, dataset $d$, method $\mathsf{M}$, and acquisition schedule $\pi$.
The same computation is used for $\overline{\mathrm{AULC}}_{\log}(d,\mathsf{M})$.
For readability, we omit the explicit arguments and write $\mathrm{AULC}$ and $\mathrm{AULC}_{\log}$ for $\overline{\mathrm{AULC}}(d,\mathsf{M})$ and $\overline{\mathrm{AULC}}_{\log}(d,\mathsf{M})$.

Let $\mathcal{H}$ be the set of evaluated methods. 
Then, the predictive performance deficit is defined as:
\begin{equation}
\label{eq:aulc_deficit}
\mathrm{AULC} \textrm{ deficit}(\mathsf{M})
=
\max_{\mathsf{M}'\in\mathcal{H}}
\mathrm{AULC}(\mathsf{M}')
-
\mathrm{AULC}(\mathsf{M}).
\end{equation}
The same computation is used for $\mathrm{AULC}_{\log}$ deficit. 

For the schedule gap in \cref{def:schedule_gap}, we follow an equivalent averaging procedure, \ie, we average across budgets and seeds:
\begin{equation}
\label{eq:empirical_accuracy}
\overline{\Delta}_\pi(\pi_1,\pi_2)=
\frac{1}{3}
\sum_{i=1}^{3}
\Delta^i_\pi(\pi_1,\pi_2),
\end{equation}
where $\Delta^i_\pi(\pi_1,\pi_2)$ corresponds to the schedule gap of seed $i$. For readability, we omit the explicit arguments and write $\overline{\Delta}_\pi$ for $\overline{\Delta}_\pi(\pi_1,\pi_2)$.

For the class-balanced evaluation on ISIC2019 in \cref{app:additional_robustness}, we compute $\mathrm{AULC}$ and the schedule gap using the same definitions, replacing test accuracy with macro-F1 at the original shared budgets.

\paragraph{Seed variability.}
Since the schedule gap measures absolute accuracy differences, it may also reflect stochastic variation between runs.
To quantify this variation, we compute the mean absolute accuracy difference between seeds under the same acquisition schedule.
Let $\mathcal{P}_{\pi}$ denote the set of unordered pairs of available seeds for schedule $\pi\in\{\pi_1,\pi_2\}$, and let $\widetilde{\mathcal{B}}_{12}$ denote the budgets shared by the two schedules.
We define
\begin{equation}
\Delta_{\mathrm{seed}}^{\pi}
=
\frac{1}{|\mathcal{P}_{\pi}|\,|\widetilde{\mathcal{B}}_{12}|}
\sum_{(i,j)\in\mathcal{P}_{\pi}}
\sum_{B\in\widetilde{\mathcal{B}}_{12}}
\left|
\mathrm{Acc}_{i}(\mathsf{M},\pi,B)
-
\mathrm{Acc}_{j}(\mathsf{M},\pi,B)
\right|,
\label{eq:seed_gap_per_schedule}
\end{equation}
where $\mathrm{Acc}_{i}(\mathsf{M},\pi,B)$ denotes the test accuracy for seed $i$.
Then, we average equally across the two schedules:
\begin{equation}
\Delta_{\mathrm{seed}}
=
\frac{
\Delta_{\mathrm{seed}}^{\pi_1}
+
\Delta_{\mathrm{seed}}^{\pi_2}
}{2}.
\label{eq:seed_gap}
\end{equation}
Unlike $\Delta_{\pi}$, which compares different schedules, $\Delta_{\mathrm{seed}}$ measures within-schedule variability at the same shared budgets.
It provides a reference for interpreting schedule gaps but does not isolate the effect of changing the acquisition schedule.

\paragraph{Mean-curve schedule gap.}
To examine differences that persist after averaging over seeds, we define the seed-averaged accuracy as
\[
\overline{\mathrm{Acc}}(M,\pi,B)
=\frac{1}{3}
\sum_{i=1}^3\mathrm{Acc}_i(M,\pi,B).
\]
We measure the gap between seed-averaged learning curves as
\begin{equation}
\Delta_{\pi}^{\mathrm{curve}}(\pi_1,\pi_2)
=
\frac{1}{|\widetilde{\mathcal{B}}_{12}|}
\sum_{B\in\widetilde{\mathcal{B}}_{12}}
\left|
\overline{\mathrm{Acc}}(M,\pi_1,B)
-
\overline{\mathrm{Acc}}(M,\pi_2,B)
\right|.
\label{eq:mean_curve_gap}
\end{equation}
Unlike $\Delta_\pi$, which takes absolute differences within each matched seed before averaging, $\Delta_{\pi}^{\mathrm{curve}}$ first averages accuracies across seeds and then takes the absolute difference.
By convexity, $0\leq\Delta_{\pi}^{\mathrm{curve}}\leq\overline{\Delta}_\pi$ when evaluated on the same paired seeds and budgets.
Note that this metric describes differences between estimated mean learning curves, but does not eliminate sampling variability or establish a causal schedule effect.

\section{Detailed Results and Additional Experiments} \label{app:detailed_results}

\subsection{Dataset-Level Results}

\cref{tab:app_results_CIFAR10,tab:app_results_CIFAR100,tab:app_results_SVHN,tab:app_results_ISIC2019,tab:app_results_BRISC2025}
report the $\mathrm{AULC}$ for each acquisition schedule, the schedule averaged
$\mathrm{AULC}$ and $\mathrm{AULC}_{\log}$ over the ranges in
\cref{tab:app_grids}, and the schedule gap $\Delta_\pi$.

\begin{figure}[t]
\centering
\begingroup
\resizebox{\textwidth}{!}{%
\begin{tikzpicture}[x=1cm,y=1cm,font=\fontsize{8}{9}\selectfont]
\draw[orange,line width=1pt] (1.6,1.05)--(2.05,1.05);
\node[anchor=west] at (2.1,1.05) {ALPS};
\draw[blue,line width=1pt] (4.2,1.05)--(4.65,1.05);
\node[anchor=west] at (4.7,1.05) {Best baseline};
\draw[black,line width=.7pt] (7.8,1.05)--(8.25,1.05);
\node[anchor=west] at (8.3,1.05) {Fine schedule};
\draw[black,dashed,line width=.7pt] (10.5,1.05)--(10.95,1.05);
\node[anchor=west] at (11,1.05) {Coarse schedule};
\begin{scope}[shift={(0,0)}]
\node[anchor=south,font=\fontsize{9}{10}\selectfont\bfseries] at (2.05,0.4) {CIFAR-10};
\node[anchor=south] at (2.05,-.02) {$b^\pi=10,100$; TypiClust baseline};
\draw[black!12] (0,-2.6500)--(4.1,-2.6500);
\node[anchor=east,inner sep=2pt] at (0,-2.6500) {20};
\draw[black!12] (0,-1.9875)--(4.1,-1.9875);
\node[anchor=east,inner sep=2pt] at (0,-1.9875) {30};
\draw[black!12] (0,-1.3250)--(4.1,-1.3250);
\node[anchor=east,inner sep=2pt] at (0,-1.3250) {40};
\draw[black!12] (0,-0.6625)--(4.1,-0.6625);
\node[anchor=east,inner sep=2pt] at (0,-0.6625) {50};
\draw[black!12] (0,0.0000)--(4.1,0.0000);
\node[anchor=east,inner sep=2pt] at (0,0.0000) {60};
\draw[black!12] (0.0000,-2.65)--(0.0000,0);
\node[anchor=north,inner sep=3pt] at (0.0000,-2.65) {100};
\draw[black!12] (1.3667,-2.65)--(1.3667,0);
\node[anchor=north,inner sep=3pt] at (1.3667,-2.65) {400};
\draw[black!12] (2.7333,-2.65)--(2.7333,0);
\node[anchor=north,inner sep=3pt] at (2.7333,-2.65) {700};
\draw[black!12] (4.1000,-2.65)--(4.1000,0);
\node[anchor=north,inner sep=3pt] at (4.1000,-2.65) {1000};
\draw[black!65] (0,0) rectangle (4.1,-2.65);
\draw[orange,line width=.75pt] plot[mark=*,mark size=1.3pt] coordinates {(0.000000,-2.104983) (0.455556,-1.832475) (0.911111,-1.644767) (1.366667,-1.515800) (1.822222,-1.393017) (2.277778,-1.160037) (2.733333,-1.069275) (3.188889,-1.010312) (3.644444,-0.803612) (4.100000,-0.743325)};
\draw[orange,line width=.75pt,dashed] plot[mark=triangle*,mark size=1.3pt] coordinates {(0.000000,-2.070975) (0.455556,-1.642779) (0.911111,-1.388379) (1.366667,-1.227833) (1.822222,-1.160037) (2.277778,-1.007221) (2.733333,-0.870083) (3.188889,-0.816200) (3.644444,-0.609500) (4.100000,-0.646600)};
\draw[blue,line width=.75pt] plot[mark=*,mark size=1.3pt] coordinates {(0.000000,-2.110283) (0.455556,-1.740608) (0.911111,-1.577412) (1.366667,-1.468763) (1.822222,-1.315504) (2.277778,-1.236887) (2.733333,-1.094450) (3.188889,-0.920654) (3.644444,-0.789700) (4.100000,-0.674204)};
\draw[blue,line width=.75pt,dashed] plot[mark=triangle*,mark size=1.3pt] coordinates {(0.000000,-2.047346) (0.455556,-1.604354) (0.911111,-1.381754) (1.366667,-1.232471) (1.822222,-1.083850) (2.277778,-0.907625) (2.733333,-0.789258) (3.188889,-0.678400) (3.644444,-0.521608) (4.100000,-0.435042)};
\node[anchor=north] at (2.05,-3.05) {Cumulative labels $B$};
\node[rotate=90] at (-1.0,-1.325) {Test accuracy (\%)};
\end{scope}
\begin{scope}[shift={(4.8,0)}]
\node[anchor=south,font=\fontsize{9}{10}\selectfont\bfseries] at (2.05,0.4) {CIFAR-100};
\node[anchor=south] at (2.05,-.02) {$b^\pi=100,1000$; TypiClust baseline};
\draw[black!12] (0,-2.6500)--(4.1,-2.6500);
\node[anchor=east,inner sep=2pt] at (0,-2.6500) {10};
\draw[black!12] (0,-1.9875)--(4.1,-1.9875);
\node[anchor=east,inner sep=2pt] at (0,-1.9875) {17.5};
\draw[black!12] (0,-1.3250)--(4.1,-1.3250);
\node[anchor=east,inner sep=2pt] at (0,-1.3250) {25};
\draw[black!12] (0,-0.6625)--(4.1,-0.6625);
\node[anchor=east,inner sep=2pt] at (0,-0.6625) {32.5};
\draw[black!12] (0,0.0000)--(4.1,0.0000);
\node[anchor=east,inner sep=2pt] at (0,0.0000) {40};
\draw[black!12] (0.0000,-2.65)--(0.0000,0);
\node[anchor=north,inner sep=3pt] at (0.0000,-2.65) {1000};
\draw[black!12] (1.0250,-2.65)--(1.0250,0);
\node[anchor=north,inner sep=3pt] at (1.0250,-2.65) {2000};
\draw[black!12] (2.0500,-2.65)--(2.0500,0);
\node[anchor=north,inner sep=3pt] at (2.0500,-2.65) {3000};
\draw[black!12] (3.0750,-2.65)--(3.0750,0);
\node[anchor=north,inner sep=3pt] at (3.0750,-2.65) {4000};
\draw[black!12] (4.1000,-2.65)--(4.1000,0);
\node[anchor=north,inner sep=3pt] at (4.1000,-2.65) {5000};
\draw[black!65] (0,0) rectangle (4.1,-2.65);
\draw[orange,line width=.75pt] plot[mark=*,mark size=1.3pt] coordinates {(0.000000,-2.114994) (1.025000,-1.609433) (2.050000,-1.214289) (3.075000,-0.838283) (4.100000,-0.593306)};
\draw[orange,line width=.75pt,dashed] plot[mark=triangle*,mark size=1.3pt] coordinates {(0.000000,-2.044328) (1.025000,-1.529050) (2.050000,-1.189556) (3.075000,-0.915133) (4.100000,-0.595072)};
\draw[blue,line width=.75pt,dashed] plot[mark=triangle*,mark size=1.3pt] coordinates {(0.000000,-2.041089) (1.025000,-1.526989) (2.050000,-1.178661) (3.075000,-0.858011) (4.100000,-0.658672)};
\node[anchor=north] at (2.05,-3.05) {Cumulative labels $B$};
\end{scope}
\begin{scope}[shift={(9.6,0)}]
\node[anchor=south,font=\fontsize{9}{10}\selectfont\bfseries] at (2.05,0.4) {SVHN};
\node[anchor=south] at (2.05,-.02) {$b^\pi=20,100$; TypiClust baseline};
\draw[black!12] (0,-2.6500)--(4.1,-2.6500);
\node[anchor=east,inner sep=2pt] at (0,-2.6500) {10};
\draw[black!12] (0,-1.9875)--(4.1,-1.9875);
\node[anchor=east,inner sep=2pt] at (0,-1.9875) {22.5};
\draw[black!12] (0,-1.3250)--(4.1,-1.3250);
\node[anchor=east,inner sep=2pt] at (0,-1.3250) {35};
\draw[black!12] (0,-0.6625)--(4.1,-0.6625);
\node[anchor=east,inner sep=2pt] at (0,-0.6625) {47.5};
\draw[black!12] (0,0.0000)--(4.1,0.0000);
\node[anchor=east,inner sep=2pt] at (0,0.0000) {60};
\draw[black!12] (0.0000,-2.65)--(0.0000,0);
\node[anchor=north,inner sep=3pt] at (0.0000,-2.65) {100};
\draw[black!12] (1.3667,-2.65)--(1.3667,0);
\node[anchor=north,inner sep=3pt] at (1.3667,-2.65) {400};
\draw[black!12] (2.7333,-2.65)--(2.7333,0);
\node[anchor=north,inner sep=3pt] at (2.7333,-2.65) {700};
\draw[black!12] (4.1000,-2.65)--(4.1000,0);
\node[anchor=north,inner sep=3pt] at (4.1000,-2.65) {1000};
\draw[black!65] (0,0) rectangle (4.1,-2.65);
\draw[orange,line width=.75pt] plot[mark=*,mark size=1.3pt] coordinates {(0.000000,-2.290898) (0.455556,-2.058392) (0.911111,-1.975732) (1.366667,-1.716351) (1.822222,-1.338546) (2.277778,-1.068171) (2.733333,-0.872991) (3.188889,-0.676657) (3.644444,-0.482562) (4.100000,-0.339163)};
\draw[orange,line width=.75pt,dashed] plot[mark=triangle*,mark size=1.3pt] coordinates {(0.000000,-2.246175) (0.455556,-2.000571) (0.911111,-1.840409) (1.366667,-1.632809) (1.822222,-1.233015) (2.277778,-1.112012) (2.733333,-0.848084) (3.188889,-0.696134) (3.644444,-0.479305) (4.100000,-0.364002)};
\draw[blue,line width=.75pt] plot[mark=*,mark size=1.3pt] coordinates {(0.000000,-2.265573) (0.455556,-2.022480) (0.911111,-1.831857) (1.366667,-1.470043) (1.822222,-1.210167) (2.277778,-1.000817) (2.733333,-0.594307) (3.188889,-0.425060) (3.644444,-0.198397) (4.100000,-0.247333)};
\draw[blue,line width=.75pt,dashed] plot[mark=triangle*,mark size=1.3pt] coordinates {(0.000000,-2.314687) (0.455556,-1.881147) (0.911111,-1.749707) (1.366667,-1.519333) (1.822222,-1.086853) (2.277778,-0.837930) (2.733333,-0.568513) (3.188889,-0.383720) (3.644444,-0.170483) (4.100000,-0.083387)};
\node[anchor=north] at (2.05,-3.05) {Cumulative labels $B$};
\end{scope}
\begin{scope}[shift={(2.4,-4.35)}]
\node[anchor=south,font=\fontsize{9}{10}\selectfont\bfseries] at (2.05,0.4) {ISIC-2019};
\node[anchor=south] at (2.05,-.02) {$b^\pi=20,200$; TCM baseline};
\draw[black!12] (0,-2.6500)--(4.1,-2.6500);
\node[anchor=east,inner sep=2pt] at (0,-2.6500) {40};
\draw[black!12] (0,-1.9875)--(4.1,-1.9875);
\node[anchor=east,inner sep=2pt] at (0,-1.9875) {47.5};
\draw[black!12] (0,-1.3250)--(4.1,-1.3250);
\node[anchor=east,inner sep=2pt] at (0,-1.3250) {55};
\draw[black!12] (0,-0.6625)--(4.1,-0.6625);
\node[anchor=east,inner sep=2pt] at (0,-0.6625) {62.5};
\draw[black!12] (0,0.0000)--(4.1,0.0000);
\node[anchor=east,inner sep=2pt] at (0,0.0000) {70};
\draw[black!12] (0.0000,-2.65)--(0.0000,0);
\node[anchor=north,inner sep=3pt] at (0.0000,-2.65) {200};
\draw[black!12] (1.0250,-2.65)--(1.0250,0);
\node[anchor=north,inner sep=3pt] at (1.0250,-2.65) {400};
\draw[black!12] (2.0500,-2.65)--(2.0500,0);
\node[anchor=north,inner sep=3pt] at (2.0500,-2.65) {600};
\draw[black!12] (3.0750,-2.65)--(3.0750,0);
\node[anchor=north,inner sep=3pt] at (3.0750,-2.65) {800};
\draw[black!12] (4.1000,-2.65)--(4.1000,0);
\node[anchor=north,inner sep=3pt] at (4.1000,-2.65) {1000};
\draw[black!65] (0,0) rectangle (4.1,-2.65);
\draw[orange,line width=.75pt] plot[mark=*,mark size=1.3pt] coordinates {(0.000000,-2.104398) (1.025000,-1.621585) (2.050000,-1.314773) (3.075000,-1.114988) (4.100000,-0.905690)};
\draw[orange,line width=.75pt,dashed] plot[mark=triangle*,mark size=1.3pt] coordinates {(0.000000,-2.052073) (1.025000,-1.609693) (2.050000,-1.343314) (3.075000,-1.219637) (4.100000,-0.991312)};
\draw[blue,line width=.75pt]
plot[mark=*,mark size=1.3pt]
coordinates {
    (0.000000,-1.985478)
    (1.025000,-1.562125)
    (2.050000,-1.288611)
    (3.075000,-1.179205)
    (4.100000,-0.889041)
};
\draw[blue,line width=.75pt,dashed]
plot[mark=triangle*,mark size=1.3pt]
coordinates {
    (0.000000,-2.147209)
    (1.025000,-1.683423)
    (2.050000,-1.350449)
    (3.075000,-1.219637)
    (4.100000,-1.012718)
};
\node[anchor=north] at (2.05,-3.05) {Cumulative labels $B$};
\node[rotate=90] at (-1.0,-1.325) {Test accuracy (\%)};
\end{scope}
\begin{scope}[shift={(7.2,-4.35)}]
\node[anchor=south,font=\fontsize{9}{10}\selectfont\bfseries] at (2.05,0.4) {BRISC-2025};
\node[anchor=south] at (2.05,-.02) {$b^\pi=20,200$; BADGE baseline};
\draw[black!12] (0,-2.6500)--(4.1,-2.6500);
\node[anchor=east,inner sep=2pt] at (0,-2.6500) {70};
\draw[black!12] (0,-1.9875)--(4.1,-1.9875);
\node[anchor=east,inner sep=2pt] at (0,-1.9875) {77.5};
\draw[black!12] (0,-1.3250)--(4.1,-1.3250);
\node[anchor=east,inner sep=2pt] at (0,-1.3250) {85};
\draw[black!12] (0,-0.6625)--(4.1,-0.6625);
\node[anchor=east,inner sep=2pt] at (0,-0.6625) {92.5};
\draw[black!12] (0,0.0000)--(4.1,0.0000);
\node[anchor=east,inner sep=2pt] at (0,0.0000) {100};
\draw[black!12] (0.0000,-2.65)--(0.0000,0);
\node[anchor=north,inner sep=3pt] at (0.0000,-2.65) {200};
\draw[black!12] (1.0250,-2.65)--(1.0250,0);
\node[anchor=north,inner sep=3pt] at (1.0250,-2.65) {400};
\draw[black!12] (2.0500,-2.65)--(2.0500,0);
\node[anchor=north,inner sep=3pt] at (2.0500,-2.65) {600};
\draw[black!12] (3.0750,-2.65)--(3.0750,0);
\node[anchor=north,inner sep=3pt] at (3.0750,-2.65) {800};
\draw[black!12] (4.1000,-2.65)--(4.1000,0);
\node[anchor=north,inner sep=3pt] at (4.1000,-2.65) {1000};
\draw[black!65] (0,0) rectangle (4.1,-2.65);
\draw[orange,line width=.75pt] plot[mark=*,mark size=1.3pt] coordinates {(0.000000,-1.834389) (1.025000,-1.307333) (2.050000,-0.883333) (3.075000,-0.671333) (4.100000,-0.435778)};
\draw[orange,line width=.75pt,dashed] plot[mark=triangle*,mark size=1.3pt] coordinates {(0.000000,-1.734278) (1.025000,-1.319111) (2.050000,-1.042333) (3.075000,-0.650722) (4.100000,-0.538833)};
\draw[blue,line width=.75pt] plot[mark=*,mark size=1.3pt] coordinates {(0.000000,-1.545833) (1.025000,-1.142444) (2.050000,-0.862722) (3.075000,-0.553556) (4.100000,-0.353333)};
\draw[blue,line width=.75pt,dashed] plot[mark=triangle*,mark size=1.3pt] coordinates {(0.000000,-2.193611) (1.025000,-1.419222) (2.050000,-0.912778) (3.075000,-0.541778) (4.100000,-0.394556)};
\node[anchor=north] at (2.05,-3.05) {Cumulative labels $B$};
\end{scope}
\end{tikzpicture}}
\endgroup
\caption{\textbf{Learning curves underlying the comparison in \cref{fig:aulc_deficit_gap_summary}.} 
ALPS and the strongest baseline on each dataset, selected by $\mathrm{AULC}$.
Points show mean test accuracy over three seeds at the evaluated budgets; solid
and dashed lines correspond to the fine and coarse acquisition schedules,
respectively. 
Panels use different accuracy ranges for readability.}
\label{fig:learning_curves}
\end{figure}
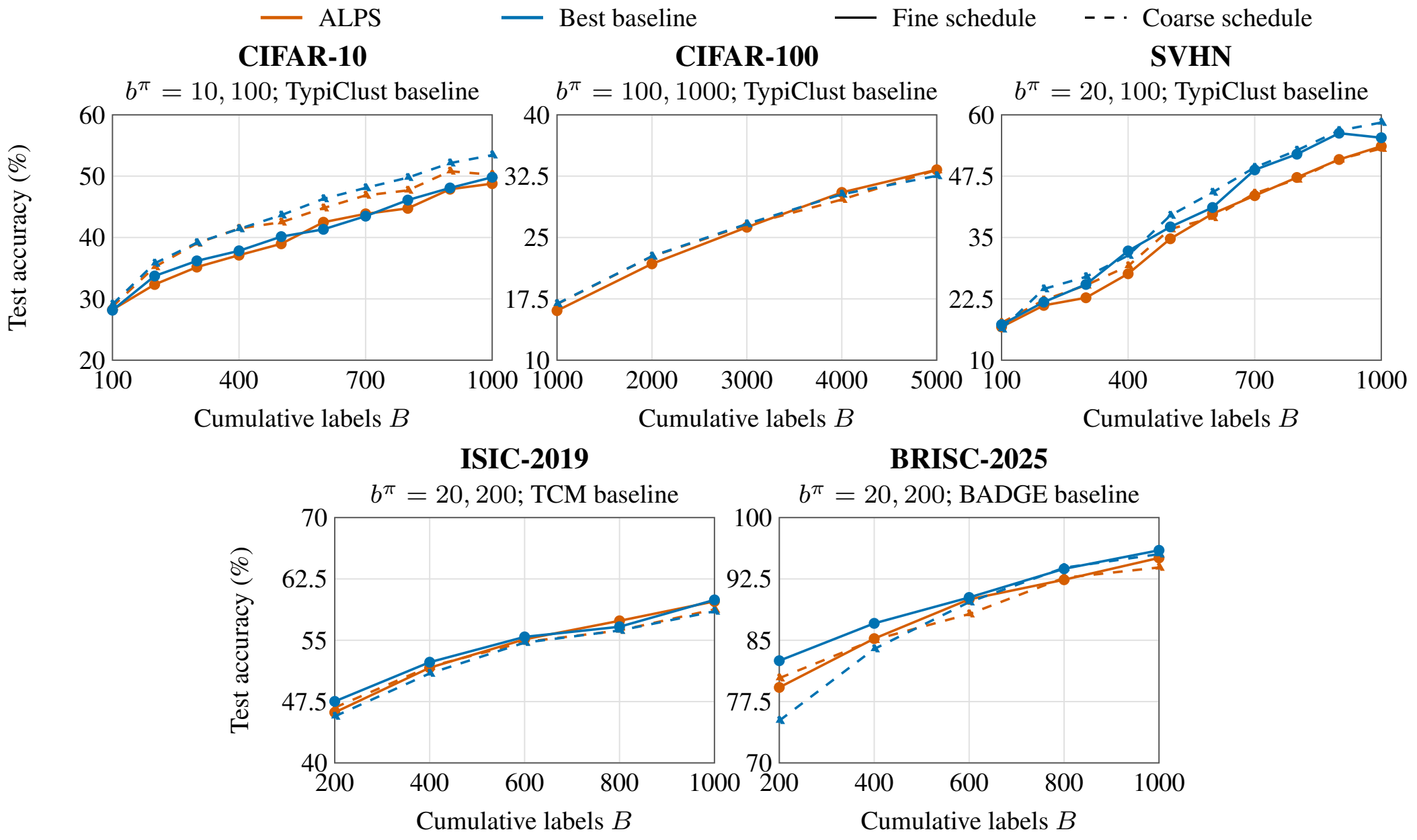

To complement these aggregate metrics, \cref{fig:learning_curves} shows the
underlying learning curves for ALPS and the strongest baseline on each dataset,
selected by schedule averaged $\mathrm{AULC}$.
The curves illustrate how schedule dependent differences emerge along the
acquisition trajectory, while the schedule gap summarizes these differences
across shared cumulative budgets.

\begin{table}[t]
\centering\small
\caption{\textbf{CIFAR-10 results.} Values report mean $\pm$ standard deviation over three seeds. The values for $b^{\pi_1}$, $b^{\pi_2}$, and the ranges used for $\mathrm{AULC}$, $\mathrm{AULC}_{\log}$, and $\Delta_\pi$ are available in \cref{tab:app_grids}.}
\label{tab:app_results_CIFAR10}
\begin{tabularx}{\textwidth}{l C C C C C}
\toprule Method & $\mathrm{AULC}$ for $b^{\pi_1}$ & $\mathrm{AULC}$ for $b^{\pi_2}$ & $\mathrm{AULC}$ & $\mathrm{AULC}_{\log}$ & $\Delta_\pi$ \\
\midrule
\rowcolor{highlight} ALPS & $40.53_{\pm 1.33}$ & $42.34_{\pm 0.29}$ & $41.43_{\pm 0.52}$ & $37.90_{\pm 0.40}$ & $2.02_{\pm 1.10}$ \\
Random & $40.52_{\pm 0.44}$ & $41.07_{\pm 0.16}$ & $40.79_{\pm 0.29}$ & $36.73_{\pm 0.30}$ & $1.26_{\pm 0.20}$ \\
TypiClust & $40.65_{\pm 0.81}$ & $44.17_{\pm 0.35}$ & $42.41_{\pm 0.34}$ & $38.64_{\pm 0.60}$ & $3.41_{\pm 1.09}$ \\
CoreSet & $38.28_{\pm 0.95}$ & $39.94_{\pm 1.99}$ & $39.11_{\pm 0.71}$ & $35.09_{\pm 0.98}$ & $2.86_{\pm 0.61}$ \\
ProbCover & $40.73_{\pm 0.59}$ & $41.13_{\pm 0.65}$ & $40.93_{\pm 0.60}$ & $37.02_{\pm 0.43}$ & $1.02_{\pm 0.34}$ \\
Margin & $41.26_{\pm 0.42}$ & $40.70_{\pm 1.34}$ & $40.98_{\pm 0.88}$ & $36.58_{\pm 1.45}$ & $2.11_{\pm 0.51}$ \\
Entropy & $38.67_{\pm 0.58}$ & $37.73_{\pm 0.83}$ & $38.20_{\pm 0.47}$ & $33.53_{\pm 0.35}$ & $2.49_{\pm 0.31}$ \\
Uncertainty & $38.58_{\pm 2.18}$ & $37.01_{\pm 0.40}$ & $37.79_{\pm 1.08}$ & $32.86_{\pm 1.10}$ & $3.06_{\pm 1.21}$ \\
BADGE & $41.47_{\pm 0.40}$ & $41.02_{\pm 0.13}$ & $41.25_{\pm 0.21}$ & $37.27_{\pm 0.23}$ & $1.35_{\pm 0.32}$ \\
UHerding & $34.43_{\pm 3.19}$ & $37.92_{\pm 1.30}$ & $36.18_{\pm 0.99}$ & $32.30_{\pm 0.10}$ & $4.51_{\pm 3.16}$ \\
TCM & $41.33_{\pm 1.01}$ & $42.14_{\pm 0.39}$ & $41.74_{\pm 0.68}$ & $38.06_{\pm 0.79}$ & $1.20_{\pm 0.45}$ \\
\bottomrule\end{tabularx}\end{table}

\begin{table}[t]
\centering\small
\caption{\textbf{CIFAR-100 results.} Values report mean $\pm$ standard deviation over three seeds. The values for $b^{\pi_1}$, $b^{\pi_2}$, and the ranges used for $\mathrm{AULC}$, $\mathrm{AULC}_{\log}$, and $\Delta_\pi$ are available in \cref{tab:app_grids}.}
\label{tab:app_results_CIFAR100}
\begin{tabularx}{\textwidth}{l C C C C C}
\toprule Method & $\mathrm{AULC}$ for $b^{\pi_1}$ & $\mathrm{AULC}$ for $b^{\pi_2}$ & $\mathrm{AULC}$ & $\mathrm{AULC}_{\log}$ & $\Delta_\pi$ \\
\midrule
\rowcolor{highlight} ALPS & $26.26_{\pm 0.42}$ & $26.00_{\pm 0.25}$ & $26.13_{\pm 0.24}$ & $24.12_{\pm 0.20}$ & $0.56_{\pm 0.00}$ \\
Random  & $24.03_{\pm 0.29}$ & $23.88_{\pm 0.73}$ & $23.96_{\pm 0.28}$ & $21.69_{\pm 0.23}$ & $0.79_{\pm 0.41}$ \\
TypiClust & $26.57_{\pm 0.25}$ & $26.09_{\pm 0.46}$ & $26.33_{\pm 0.34}$ & $24.31_{\pm 0.28}$ & $0.79_{\pm 0.29}$ \\
CoreSet  & $23.52_{\pm 0.78}$ & $23.52_{\pm 0.18}$ & $23.52_{\pm 0.42}$ & $21.21_{\pm 0.34}$ & $0.97_{\pm 0.13}$ \\
ProbCover  & $23.53_{\pm 0.44}$ & $23.55_{\pm 0.40}$ & $23.54_{\pm 0.40}$ & $21.27_{\pm 0.43}$ & $0.73_{\pm 0.16}$ \\
Margin & $23.48_{\pm 0.56}$ & $23.51_{\pm 0.63}$ & $23.49_{\pm 0.59}$ & $21.15_{\pm 0.59}$ & $0.65_{\pm 0.27}$ \\
Entropy & $19.38_{\pm 0.62}$ & $20.07_{\pm 0.44}$ & $19.73_{\pm 0.09}$ & $17.28_{\pm 0.19}$ & $1.87_{\pm 0.43}$ \\
Uncertainty  & $19.88_{\pm 0.40}$ & $19.81_{\pm 0.77}$ & $19.85_{\pm 0.18}$ & $17.39_{\pm 0.02}$ & $1.81_{\pm 0.08}$ \\
BADGE & $23.99_{\pm 0.31}$ & $23.80_{\pm 0.18}$ & $23.90_{\pm 0.19}$ & $21.59_{\pm 0.21}$ & $0.52_{\pm 0.14}$ \\
UHerding  & $20.04_{\pm 0.67}$ & $24.30_{\pm 0.56}$ & $22.17_{\pm 0.56}$ & $20.08_{\pm 0.52}$ & $4.44_{\pm 0.46}$ \\
TCM & $25.86_{\pm 0.65}$ & $26.03_{\pm 0.54}$ & $25.95_{\pm 0.51}$ & $23.99_{\pm 0.42}$ & $0.60_{\pm 0.01}$ \\
\bottomrule\end{tabularx}\end{table}

\begin{table}[t]
\centering\small
\caption{\textbf{SVHN results.} Values report mean $\pm$ standard deviation over three seeds. The values for $b^{\pi_1}$, $b^{\pi_2}$, and the ranges used for $\mathrm{AULC}$, $\mathrm{AULC}_{\log}$, and $\Delta_\pi$ are available in \cref{tab:app_grids}.}
\label{tab:app_results_SVHN}
\begin{tabularx}{\textwidth}{l C C C C C}
\toprule Method & $\mathrm{AULC}$ for $b^{\pi_1}$ & $\mathrm{AULC}$ for $b^{\pi_2}$ & $\mathrm{AULC}$ & $\mathrm{AULC}_{\log}$ & $\Delta_\pi$ \\
\midrule
\rowcolor{highlight} ALPS  & $34.98_{\pm 1.69}$ & $38.47_{\pm 0.39}$ & $36.73_{\pm 0.98}$ & $29.90_{\pm 0.48}$ & $3.94_{\pm 1.47}$ \\
Random  & $36.04_{\pm 1.24}$ & $36.57_{\pm 2.16}$ & $36.31_{\pm 1.68}$ & $29.16_{\pm 1.17}$ & $2.28_{\pm 0.47}$ \\
TypiClust  & $39.02_{\pm 0.77}$ & $40.30_{\pm 1.20}$ & $39.66_{\pm 0.95}$ & $31.98_{\pm 0.96}$ & $2.11_{\pm 0.11}$ \\
CoreSet  & $28.04_{\pm 0.86}$ & $30.87_{\pm 2.47}$ & $29.45_{\pm 1.66}$ & $23.58_{\pm 1.44}$ & $3.18_{\pm 1.51}$ \\
ProbCover & $37.99_{\pm 1.48}$ & $38.85_{\pm 1.44}$ & $38.42_{\pm 1.42}$ & $30.82_{\pm 1.51}$ & $1.92_{\pm 0.07}$ \\
Margin  & $35.19_{\pm 2.17}$ & $34.36_{\pm 1.45}$ & $34.77_{\pm 0.66}$ & $27.69_{\pm 0.82}$ & $3.49_{\pm 0.39}$ \\
Entropy  & $31.66_{\pm 1.77}$ & $31.81_{\pm 1.75}$ & $31.73_{\pm 0.01}$ & $26.00_{\pm 0.17}$ & $4.17_{\pm 0.88}$ \\
Uncertainty  & $30.53_{\pm 2.92}$ & $29.39_{\pm 1.19}$ & $29.96_{\pm 1.89}$ & $24.12_{\pm 1.94}$ & $3.14_{\pm 0.38}$ \\
BADGE  & $34.07_{\pm 2.82}$ & $38.06_{\pm 1.98}$ & $36.07_{\pm 2.33}$ & $28.72_{\pm 1.78}$ & $3.88_{\pm 1.30}$ \\
UHerding  & $30.20_{\pm 1.37}$ & $35.86_{\pm 0.31}$ & $33.03_{\pm 0.84}$ & $26.74_{\pm 0.70}$ & $5.86_{\pm 1.54}$ \\
TCM & $35.56_{\pm 1.27}$ & $38.72_{\pm 1.63}$ & $37.14_{\pm 1.35}$ & $30.47_{\pm 1.18}$ & $3.52_{\pm 0.90}$ \\
\bottomrule\end{tabularx}\end{table}

\begin{table}[t]
\centering\small
\caption{\textbf{ISIC2019 results.} Values report mean $\pm$ standard deviation over three seeds. The values for $b^{\pi_1}$, $b^{\pi_2}$, and the ranges used for $\mathrm{AULC}$, $\mathrm{AULC}_{\log}$, and $\Delta_\pi$ are available in \cref{tab:app_grids}.}
\label{tab:app_results_ISIC2019}
\begin{tabularx}{\textwidth}{l C C C C C}
\toprule Method & $\mathrm{AULC}$ for $b^{\pi_1}$ & $\mathrm{AULC}$ for $b^{\pi_2}$ & $\mathrm{AULC}$ & $\mathrm{AULC}_{\log}$ & $\Delta_\pi$ \\
\midrule
\rowcolor{highlight} ALPS  & $54.00_{\pm 0.86}$ & $54.53_{\pm 1.15}$ & $54.27_{\pm 0.52}$ & $52.75_{\pm 0.71}$ & $1.53_{\pm 0.64}$ \\
Random  & $53.11_{\pm 0.84}$ & $53.74_{\pm 0.38}$ & $53.43_{\pm 0.50}$ & $51.82_{\pm 0.74}$ & $1.09_{\pm 0.57}$ \\
TypiClust & $53.91_{\pm 1.12}$ & $53.23_{\pm 0.70}$ & $53.57_{\pm 0.43}$ & $52.12_{\pm 0.43}$ & $1.99_{\pm 0.38}$ \\
CoreSet & $50.10_{\pm 1.75}$ & $52.76_{\pm 1.66}$ & $51.43_{\pm 1.57}$ & $49.83_{\pm 1.65}$ & $3.05_{\pm 0.87}$ \\
ProbCover  & $23.21_{\pm 2.22}$ & $45.13_{\pm 1.67}$ & $34.17_{\pm 1.66}$ & $33.49_{\pm 1.84}$ & $22.10_{\pm 1.88}$ \\
Margin  & $52.95_{\pm 0.34}$ & $49.27_{\pm 1.23}$ & $51.11_{\pm 0.67}$ & $48.45_{\pm 0.57}$ & $4.41_{\pm 0.51}$ \\
Entropy  & $51.89_{\pm 0.51}$ & $46.13_{\pm 0.66}$ & $49.01_{\pm 0.33}$ & $46.74_{\pm 0.15}$ & $6.14_{\pm 0.25}$ \\
Uncertainty  & $50.06_{\pm 1.47}$ & $49.54_{\pm 0.57}$ & $49.80_{\pm 0.55}$ & $47.27_{\pm 0.29}$ & $4.07_{\pm 1.86}$ \\
BADGE & $52.80_{\pm 0.60}$ & $54.89_{\pm 1.88}$ & $53.85_{\pm 0.83}$ & $52.25_{\pm 0.70}$ & $2.69_{\pm 0.81}$ \\
UHerding  & $50.08_{\pm 2.95}$ & $50.10_{\pm 2.79}$ & $50.09_{\pm 2.80}$ & $47.66_{\pm 2.99}$ & $2.55_{\pm 0.83}$ \\
TCM & $54.53_{\pm 0.27}$ & $53.49_{\pm 0.81}$ & $54.01_{\pm 0.47}$ & $52.57_{\pm 0.66}$ & $1.42_{\pm 0.45}$ \\
\bottomrule\end{tabularx}\end{table}

\begin{table}[t]
\centering\small
\caption{\textbf{BRISC2025 results.} Values report mean $\pm$ standard deviation over three seeds. The values for $b^{\pi_1}$, $b^{\pi_2}$, and the ranges used for $\mathrm{AULC}$, $\mathrm{AULC}_{\log}$, and $\Delta_\pi$ are available in \cref{tab:app_grids}.}
\label{tab:app_results_BRISC2025}
\begin{tabularx}{\textwidth}{l C C C C C}
\toprule Method & $\mathrm{AULC}$ for $b^{\pi_1}$ & $\mathrm{AULC}$ for $b^{\pi_2}$ & $\mathrm{AULC}$ & $\mathrm{AULC}_{\log}$ & $\Delta_\pi$ \\
\midrule
\rowcolor{highlight} ALPS  & $90.47_{\pm 0.30}$ & $89.93_{\pm 0.29}$ & $90.20_{\pm 0.29}$ & $88.16_{\pm 0.41}$ & $0.83_{\pm 0.43}$ \\
Random  & $85.69_{\pm 1.09}$ & $85.69_{\pm 0.56}$ & $85.69_{\pm 0.32}$ & $83.82_{\pm 0.43}$ & $1.65_{\pm 0.35}$ \\
TypiClust  & $83.07_{\pm 0.97}$ & $80.95_{\pm 0.67}$ & $82.01_{\pm 0.35}$ & $80.71_{\pm 0.34}$ & $2.74_{\pm 1.39}$ \\
CoreSet  & $85.47_{\pm 1.52}$ & $86.58_{\pm 1.04}$ & $86.03_{\pm 1.27}$ & $84.04_{\pm 1.11}$ & $1.33_{\pm 0.31}$ \\
ProbCover  & $53.68_{\pm 0.56}$ & $79.67_{\pm 1.83}$ & $66.67_{\pm 0.74}$ & $66.28_{\pm 0.74}$ & $25.49_{\pm 2.46}$ \\
Margin & $89.29_{\pm 1.99}$ & $84.79_{\pm 3.42}$ & $87.04_{\pm 2.64}$ & $83.80_{\pm 2.84}$ & $6.94_{\pm 2.01}$ \\
Entropy & $89.01_{\pm 0.36}$ & $84.06_{\pm 0.71}$ & $86.54_{\pm 0.23}$ & $83.21_{\pm 0.04}$ & $6.63_{\pm 0.89}$ \\
Uncertainty  & $90.96_{\pm 0.22}$ & $85.65_{\pm 1.25}$ & $88.30_{\pm 0.69}$ & $85.36_{\pm 0.65}$ & $6.80_{\pm 1.13}$ \\
BADGE  & $90.07_{\pm 0.83}$ & $88.20_{\pm 1.21}$ & $89.14_{\pm 0.34}$ & $87.05_{\pm 0.46}$ & $3.06_{\pm 1.07}$ \\
UHerding  & $89.72_{\pm 0.78}$ & $87.46_{\pm 0.48}$ & $88.59_{\pm 0.46}$ & $86.13_{\pm 0.64}$ & $2.83_{\pm 0.70}$ \\
TCM & $88.82_{\pm 1.54}$ & $86.83_{\pm 0.60}$ & $87.83_{\pm 0.81}$ & $85.42_{\pm 0.84}$ & $2.55_{\pm 1.56}$ \\
\bottomrule\end{tabularx}\end{table}

\subsection{Natural and Medical Image Comparisons}
\label{subsec:datasets_comparison}

\cref{tab:app_groups} extends the comparison in \cref{fig:aulc_deficit_gap_summary} by reporting results averaged over all datasets as well as separately over the natural image and medical image groups. 

Across all five datasets, ALPS achieves the smallest $\mathrm{AULC}$ deficit ($0.82\%$), while Random has the smallest schedule gap ($1.42\%$).
On the two medical imaging datasets, ALPS leads on both evaluation axes ($0.00\%$ $\mathrm{AULC}$ deficit and $1.18\%$ schedule gap).
On natural images, TypiClust achieves the smallest predictive deficit, while TCM offers a favorable combination of predictive performance ($1.19\%$ deficit) and schedule consistency ($1.77\%$ gap).

The dataset grouping further reveals that schedule sensitivity depends on both the acquisition method and the dataset. 
For instance, Margin shows considerably larger schedule gaps on medical than natural images ($5.67\%$ vs. $2.08\%$), while UHerding shows the opposite behavior ($2.69\%$ vs. $4.93\%$).
In contrast, ALPS maintains low schedule sensitivity across both groups while preserving competitive predictive performance.

ProbCover is omitted from \cref{fig:teaser}(c) to avoid compressing the visualization of the other methods, but its results remain available in \cref{tab:app_groups}. 
Overall, these grouped results support the favorable performance-consistency trade-off of ALPS across datasets, rather than dominance on every dataset or metric.

\begin{table}[t]
\centering\small
\caption{\textbf{Predictive performance and schedule gap across different dataset groupings.} ``All datasets'' corresponds to CIFAR-10, CIFAR-100, SVHN, ISIC2019, and BRISC2025; ``Natural image datasets'' corresponds to CIFAR-10, CIFAR-100, and SVHN; ``Medical imaging datasets'' corresponds to  ISIC2019 and BRISC2025.}
\label{tab:app_groups}
\begin{tabularx}{\textwidth}{lCcCcCc}
\toprule
& \multicolumn{2}{c}{All datasets} & \multicolumn{2}{c}{Natural image datasets} & \multicolumn{2}{c}{Medical imaging datasets}\\
\cmidrule(lr){2-3}\cmidrule(lr){4-5}\cmidrule(lr){6-7}
Method & $\mathrm{AULC}$ deficit & $\Delta_\pi$ & $\mathrm{AULC}$ deficit & $\Delta_\pi$ & $\mathrm{AULC}$ deficit & $\Delta_\pi$\\
\midrule
\rowcolor{highlight} ALPS & 1.31 & 1.84 & 1.55 & 2.11 & 0.96 & 1.42 \\
ALPS-val & 0.82 & 1.78 & 1.37 & 2.17 & 0.00 & 1.18 \\
Random & 2.54 & 1.42 & 2.45 & 1.44 & 2.68 & 1.37 \\
TypiClust & 1.78 & 2.21 & 0.00 & 2.10 & 4.44 & 2.37 \\
CoreSet & 4.67 & 2.28 & 5.44 & 2.34 & 3.50 & 2.19 \\
ProbCover & 9.83 & 10.25 & 1.84 & 1.22 & 21.81 & 23.80 \\
Margin & 3.09 & 3.52 & 3.05 & 2.08 & 3.16 & 5.67 \\
Entropy & 5.53 & 4.26 & 6.25 & 2.84 & 4.46 & 6.39 \\
Uncertainty & 5.43 & 3.78 & 6.93 & 2.67 & 3.18 & 5.44 \\
BADGE & 1.73 & 2.30 & 2.40 & 1.92 & 0.74 & 2.88 \\
UHerding & 4.56 & 4.03 & 5.67 & 4.93 & 2.89 & 2.69 \\
TCM & 1.24 & 1.86 & 1.19 & 1.77 & 1.32 & 1.99 \\
\bottomrule\end{tabularx}\end{table}

\subsection{Additional Evaluation on ImageNet-200}

To evaluate ALPS in a larger-scale setting, we conduct an additional experiment
on ImageNet-200~\citep{russakovsky:2015:imagenet}.
We exclude these results from \cref{fig:aulc_deficit_gap_summary} because the classifier setup differs from the main experiments, \ie, instead of a ResNet-18 trained from scratch, we use a frozen ResNet-50 pretrained with MoCov3~\citep{chen:2021:empirical} and train a linear classifier on its features.

ProbCover achieves the smallest schedule gap of $0.54\%$, but its predictive performance is substantially lower than that of the other evaluated methods.
ALPS achieves a mean $\mathrm{AULC}$ of $66.14\%$ and a schedule gap of $0.77\%$, compared with $67.11\%$ and $1.25\%$ for TypiClust.
Thus, ALPS maintains the a favorable performance-consistency trade-off, suggesting that its benefits are not limited to the smaller datasets in the main evaluation.

\begin{table}[t]
\centering\small
\caption{\textbf{ImageNet-200 results.} Values report mean $\pm$ standard deviation over three seeds. This experiment uses $b^{\pi_1}=50$, $b^{\pi_2}=200$, across the range $200$--$2{,}000 (200)$.}
\label{tab:app_results_ImageNet200}
\begin{tabularx}{\textwidth}{l C C C C C}
\toprule Method & $\mathrm{AULC}$ for $b^{\pi_1}$ & $\mathrm{AULC}$ for $b^{\pi_2}$ & $\mathrm{AULC}$ & $\mathrm{AULC}_{\log}$ & $\Delta_\pi$ \\
\midrule
\rowcolor{highlight} ALPS & $66.28_{\pm 0.18}$ & $65.99_{\pm 0.02}$ & $66.14_{\pm 0.08}$ & $62.31_{\pm 0.02}$ & $0.77_{\pm 0.00}$ \\
Random & $59.92_{\pm 0.89}$ & $58.91_{\pm 1.26}$ & $59.42_{\pm 1.07}$ & $52.91_{\pm 1.27}$ & $1.34_{\pm 0.25}$ \\
TypiClust & $67.60_{\pm 0.13}$ & $66.61_{\pm 0.40}$ & $67.11_{\pm 0.14}$ & $63.48_{\pm 0.12}$ & $1.25_{\pm 0.43}$ \\
CoreSet  & $57.72_{\pm 0.83}$ & $56.97_{\pm 2.16}$ & $57.34_{\pm 1.49}$ & $50.99_{\pm 1.45}$ & $1.42_{\pm 0.30}$ \\
ProbCover  & $11.25_{\pm 0.35}$ & $10.95_{\pm 1.08}$ & $11.10_{\pm 0.71}$ & $11.08_{\pm 0.70}$ & $0.54_{\pm 0.40}$ \\
Margin & $61.45_{\pm 0.66}$ & $60.20_{\pm 0.68}$ & $60.82_{\pm 0.01}$ & $54.64_{\pm 0.06}$ & $1.43_{\pm 0.88}$ \\
Entropy  & $55.07_{\pm 0.84}$ & $45.55_{\pm 0.61}$ & $50.31_{\pm 0.12}$ & $42.26_{\pm 0.25}$ & $9.10_{\pm 1.41}$ \\
Uncertainty  & $55.11_{\pm 0.86}$ & $50.42_{\pm 2.34}$ & $52.77_{\pm 0.74}$ & $45.38_{\pm 0.70}$ & $4.54_{\pm 3.25}$ \\
BADGE  & $51.18_{\pm 3.49}$ & $59.94_{\pm 1.27}$ & $55.56_{\pm 2.38}$ & $50.10_{\pm 2.46}$ & $8.45_{\pm 2.00}$ \\
\bottomrule\end{tabularx}\end{table}

\subsection{ALPS Ablation Variants} \label{app:ablation_details}

\cref{tab:alps_ablation_aulc} compares full ALPS with the following ablation variants.

\textbf{State from $r^t$ only (\geo{}).}
The learner state is estimated using only the geometric deficit, replacing $s^t=\sqrt{r^t\rho^t}$ with $s^t=r^t$. 
The remaining allocation procedure is unchanged.

\textbf{State from $\rho^t$ only.}
The learner state is estimated using only the predictive deficit, replacing $s^t=\sqrt{r^t\rho^t}$ with $s^t=\rho^t$.
The remaining allocation procedure is unchanged.

\textbf{State from cumulative budget.}
The estimated learner state is replaced by a fixed budget-dependent estimate indexed by labels per class, $B/C$.
This estimate is obtained from the median Random-sampling learner-state trajectory across the design settings and constrained to be non-increasing.
The resulting lookup table is fixed before evaluation and is queried at the five within-batch midpoints, so the allocation depends on the cumulative budget but not on the current learner.

\textbf{State from round progress.}
The learner state is replaced by $\hat{s}^t=1-t/T$, where $t$ is the number of completed acquisition rounds and $T$ is the total number of rounds of the acquisition schedule.
The same value is used at all five midpoints, making the allocation depend only on round progress rather than on budget or the observed learner.

\textbf{Fixed equal allocation.}
The state-conditioned allocation is replaced by equal weights for representativeness, coverage, and uncertainty, $\mathbf{w}^t=(1/3,1/3,1/3)$, while the remaining acquisition pipeline is unchanged.

\textbf{Alternative allocation mapping.}
The allocation mapping defined in \cref{eq:allocation_scores} is replaced by 
$
\mathbf{a}^t_l
    =
    \left(
        ({\hat{s}^t_l})^2,\;
        2\hat{s}^t_l(1-\hat{s}^t_l),\;
        (1-\hat{s}^t_l)^2
    \right),
$
which expands the range of the learner state values for which coverage receives the largest score.
The remaining acquisition pipeline is unchanged.

\textbf{Single state estimate.}
The five midpoint estimates are replaced by the learner state estimated at the beginning of the round, and this single state is used to compute the entire batch allocation.
All subsequent normalization, sharpening, rounding, and batch construction steps remain unchanged.

\textbf{No representativeness.}
The representativeness branch is disabled throughout acquisition, while the remaining ALPS components are unchanged.

\textbf{No coverage.}
The coverage branch is disabled throughout acquisition, while the remaining ALPS components are unchanged.

\textbf{No uncertainty.}
The uncertainty branch is disabled throughout acquisition, while the remaining ALPS components are unchanged.

\subsection{Impact of the Supervision from Validation Labels}
\label{app:alps_geo}

As described in \cref{app:alps_validation}, all methods use validation labels for checkpoint selection, while ALPS additionally uses them to estimate the predictive deficit $\rho^t$, which guides acquisition through the estimated learner state.
To evaluate this additional use of validation labels, we consider \geo{}, which estimates the learner state using only the geometric deficit $r^t$ (\ie, $s^t=r^t$), while retaining the acquisition branches and training protocol of ALPS.
Validation images remain available as an unlabeled geometric reference set, and validation labels are still used for checkpoint selection, consistent with the other methods.

\cref{tab:app_alps_geo} shows that the contribution of the predictive deficit varies across datasets.
Removing $\rho^t$ changes $\mathrm{AULC}$ by at most $0.47$ points on four datasets, but reduces it by $1.73$ points on BRISC2025.
This indicates that geometric information alone can guide competitive acquisition in several settings, while predictive feedback provides additional benefits in others.
Moreover, the effect on schedule consistency does not always follow predictive performance.
For instance, removing $\rho^t$ slightly improves $\mathrm{AULC}$ but increases the schedule gap on CIFAR-10, while the opposite occurs on SVHN.
Thus, the similar mean schedule gaps of ALPS and \geo{} reflect different performance-consistency trade-offs across datasets.

\begin{table}[t]
\centering\small
\caption{\textbf{Comparison between ALPS and \geo{} across all datasets.} Both methods use validation labels for checkpoint selection, while \geo{} does not use them to guide acquisition. Values report mean $\pm$ standard deviation over three seeds. The values for $b^{\pi_1}$, $b^{\pi_2}$, and the ranges used for $\mathrm{AULC}$, $\mathrm{AULC}_{\log}$, and $\Delta_\pi$ are available in \cref{tab:app_grids}}
\label{tab:app_alps_geo}
\setlength{\tabcolsep}{3pt}
\begin{tabularx}{\textwidth}{llCCCCC}
\toprule
Dataset & Method & $\mathrm{AULC}$ for $b^{\pi_1}$ & $\mathrm{AULC}$ for $b^{\pi_2}$ & $\mathrm{AULC}$ & $\mathrm{AULC}_{\log}$ & $\Delta_{\pi}$ \\
\midrule
\rowcolor{highlight} \cellcolor{white}\multirow{2}{*}{CIFAR-10} & ALPS & $40.53_{\pm 1.33}$ & $42.34_{\pm 0.29}$ & $41.43_{\pm 0.52}$ & $37.90_{\pm 0.40}$ & $2.02_{\pm 1.10}$ \\
 & \geo{} & $40.12_{\pm 0.45}$ & $43.09_{\pm 0.98}$ & $41.61_{\pm 0.30}$ & $37.94_{\pm 0.28}$ & $2.77_{\pm 1.31}$ \\
\midrule
\rowcolor{highlight} \cellcolor{white}\multirow{2}{*}{CIFAR-100} & ALPS & $26.26_{\pm 0.42}$ & $26.00_{\pm 0.25}$ & $26.13_{\pm 0.24}$ & $24.12_{\pm 0.20}$ & $0.56_{\pm 0.00}$ \\
 & \geo{} & $25.80_{\pm 0.32}$ & $25.98_{\pm 0.41}$ & $25.89_{\pm 0.33}$ & $23.90_{\pm 0.28}$ & $0.70_{\pm 0.21}$ \\
\midrule
\rowcolor{highlight} \cellcolor{white}\multirow{2}{*}{SVHN} & ALPS & $34.98_{\pm 1.69}$ & $38.47_{\pm 0.39}$ & $36.73_{\pm 0.98}$ & $29.90_{\pm 0.48}$ & $3.94_{\pm 1.47}$ \\
 & \geo{} & $35.88_{\pm 2.46}$ & $36.63_{\pm 1.47}$ & $36.26_{\pm 1.19}$ & $29.55_{\pm 1.33}$ & $2.86_{\pm 0.36}$ \\
\midrule
\rowcolor{highlight} \cellcolor{white}\multirow{2}{*}{ISIC2019} & ALPS & $54.00_{\pm 0.86}$ & $54.53_{\pm 1.15}$ & $54.27_{\pm 0.52}$ & $52.75_{\pm 0.71}$ & $1.53_{\pm 0.64}$ \\
 & \geo{} & $54.27_{\pm 0.45}$ & $53.88_{\pm 0.90}$ & $54.08_{\pm 0.63}$ & $52.61_{\pm 0.72}$ & $1.58_{\pm 0.27}$ \\
\midrule
\rowcolor{highlight} \cellcolor{white}\multirow{2}{*}{BRISC2025} & ALPS & $90.47_{\pm 0.30}$ & $89.93_{\pm 0.29}$ & $90.20_{\pm 0.29}$ & $88.16_{\pm 0.41}$ & $0.83_{\pm 0.43}$ \\
 & \geo{} & $88.69_{\pm 1.08}$ & $88.26_{\pm 0.55}$ & $88.47_{\pm 0.77}$ & $86.66_{\pm 0.76}$ & $1.27_{\pm 0.61}$ \\
\bottomrule
\end{tabularx}
\end{table}

We further evaluate how the amount of validation supervision used to estimate $\rho^t$ affects the results.
\cref{tab:app_valfrac} considers BRISC2025 and CIFAR-100, which exhibit different allocation trajectories (\cref{fig:alps_alloc_grid}) and different responses to removing the predictive deficit (\cref{tab:app_alps_geo}).

\begin{table}[t]
\centering\small
\caption{\textbf{Sensitivity to validation labels used for estimating $\rho^t$.} All configurations use the full validation set for checkpoint selection. The $0\%$ setting is \geo{}, while $100\%$ corresponds to full ALPS. AULC and $\Delta_\pi$ report mean $\pm$ standard deviation over three seeds; label counts are fixed.}
\label{tab:app_valfrac}
\setlength{\tabcolsep}{3pt}
\begin{tabularx}{\textwidth}{llCCCCC}
\toprule
Dataset & Metric & $0\%$ & $10\%$ & $25\%$ & $50\%$ & $100\%$ \\
\midrule
\multirow{3}{*}{BRISC2025} & Labels for $\rho^t$ & 0 & 50 & 125 & 250 & \cellcolor{highlight} 500 \\
 & $\mathrm{AULC}$ & $88.47_{\pm 0.77}$ & $90.37_{\pm 0.42}$ & $90.57_{\pm 0.56}$ & $90.41_{\pm 0.41}$ & \cellcolor{highlight} $90.20_{\pm 0.29}$ \\
 & $\Delta_{\pi}$ & $1.27_{\pm 0.61}$ & $1.03_{\pm 0.48}$ & $1.70_{\pm 0.59}$ & $1.19_{\pm 0.65}$ & \cellcolor{highlight} $0.83_{\pm 0.43}$ \\
\midrule
\multirow{3}{*}{CIFAR-100} & Labels for $\rho^t$ & 0 & 500 & 1,250 & 2,500 & \cellcolor{highlight} 5,000 \\
 & $\mathrm{AULC}$ & $25.89_{\pm 0.33}$ & $26.07_{\pm 0.16}$ & $26.32_{\pm 0.29}$ & $26.13_{\pm 0.41}$ & \cellcolor{highlight} $26.13_{\pm 0.24}$ \\
 & $\Delta_{\pi}$ & $0.70_{\pm 0.21}$ & $0.82_{\pm 0.18}$ & $0.54_{\pm 0.23}$ & $0.85_{\pm 0.31}$ & \cellcolor{highlight} $0.56_{\pm 0.00}$ \\
\bottomrule
\end{tabularx}
\end{table}

Using only $10\%$ of the validation labels to estimate $\rho^t$ yields $\mathrm{AULC}$ close to full ALPS on both datasets, suggesting that the full validation set is not necessary to obtain most of the observed predictive benefit in these settings.
However, the schedule gaps remain larger than those of full ALPS, and neither metric improves monotonically as more validation labels are used.
These results suggest that the amount of predictive feedback sufficient for strong predictive performance does not necessarily provide the same schedule consistency.

\subsection{Schedule Consistency of ALPS Components}\label{app:three_schedules}

The comparison in \cref{fig:aulc_deficit_gap_summary} uses two acquisition schedules per dataset.
To investigate whether the observed results extend to other schedule pairs, \cref{tab:app_three_schedule} introduces an intermediate batch size on BRISC2025 ($b=20,100,200$) and CIFAR-100 ($b=100,500,1000$).

\begin{table}[t]
\centering\small
\caption{\textbf{Predictive performance and schedule gaps across three acquisition schedules.} F, I, and C denote fine, intermediate, and coarse schedules. On each dataset, all AULC values and pairwise schedule gaps use the same evaluation grid: 200--1,000 (step 200) for BRISC2025 and 1,000--5,000 (step 1,000) for CIFAR-100. All metrics report mean $\pm$ standard deviation over three seeds. The last row of each dataset is the original baseline with the highest mean AULC.}
\label{tab:app_three_schedule}
\setlength{\tabcolsep}{2.5pt}
\begin{tabularx}{\textwidth}{lCCCCCC}
\toprule
& \multicolumn{3}{c}{$\mathrm{AULC}$} & \multicolumn{3}{c}{$\Delta_{\pi}$} \\
\cmidrule(lr){2-4}\cmidrule(lr){5-7}
Method & Fine & Intermediate & Coarse & F/I & I/C & F/C \\
\midrule
\multicolumn{7}{l}{\emph{BRISC2025 ($b^{\pi_F}{=}20$, $b^{\pi_I}{=}100$, $b^{\pi_C}{=}200$)}} \\
\rowcolor{highlight} ALPS & $90.47_{\pm 0.30}$ & $90.88_{\pm 0.74}$ & $89.93_{\pm 0.29}$ & $1.05_{\pm 0.19}$ & $1.06_{\pm 0.27}$ & $0.83_{\pm 0.43}$ \\
\geo{} & $88.69_{\pm 1.08}$ & $88.50_{\pm 0.87}$ & $88.26_{\pm 0.55}$ & $0.96_{\pm 0.20}$ & $0.76_{\pm 0.04}$ & $1.27_{\pm 0.61}$ \\
State from cumulative budget & $89.15_{\pm 0.48}$ & $88.77_{\pm 0.53}$ & $88.23_{\pm 0.67}$ & $0.95_{\pm 0.31}$ & $0.75_{\pm 0.12}$ & $1.17_{\pm 0.10}$ \\
Fixed equal allocation & $89.02_{\pm 0.35}$ & $88.96_{\pm 0.43}$ & $88.23_{\pm 0.73}$ & $1.39_{\pm 0.43}$ & $1.06_{\pm 0.35}$ & $1.47_{\pm 0.55}$ \\
Single state estimate & $91.70_{\pm 0.62}$ & $89.44_{\pm 0.23}$ & $88.08_{\pm 0.26}$ & $2.37_{\pm 0.85}$ & $1.87_{\pm 0.24}$ & $3.80_{\pm 0.40}$ \\
BADGE & $90.07_{\pm 0.83}$ & $88.45_{\pm 1.26}$ & $88.20_{\pm 1.21}$ & $2.59_{\pm 1.07}$ & $1.59_{\pm 0.35}$ & $3.06_{\pm 1.07}$ \\
\midrule
\multicolumn{7}{l}{\emph{CIFAR-100 ($b^{\pi_F}{=}100$, $b^{\pi_I}{=}500$, $b^{\pi_C}{=}1,000$)}} \\
\rowcolor{highlight} ALPS & $26.26_{\pm 0.42}$ & $26.12_{\pm 0.54}$ & $26.00_{\pm 0.25}$ & $0.41_{\pm 0.12}$ & $0.45_{\pm 0.22}$ & $0.56_{\pm 0.00}$ \\
\geo{} & $25.80_{\pm 0.32}$ & $25.83_{\pm 0.66}$ & $25.98_{\pm 0.41}$ & $0.74_{\pm 0.16}$ & $0.81_{\pm 0.19}$ & $0.70_{\pm 0.21}$ \\
State from cumulative budget & $26.21_{\pm 0.70}$ & $26.17_{\pm 0.42}$ & $25.90_{\pm 0.39}$ & $0.65_{\pm 0.13}$ & $0.69_{\pm 0.04}$ & $0.52_{\pm 0.19}$ \\
Fixed equal allocation & $25.55_{\pm 0.46}$ & $25.72_{\pm 0.23}$ & $26.47_{\pm 0.34}$ & $0.62_{\pm 0.12}$ & $0.91_{\pm 0.17}$ & $1.21_{\pm 0.35}$ \\
Single state estimate & $25.97_{\pm 0.53}$ & $26.07_{\pm 0.26}$ & $25.87_{\pm 0.30}$ & $0.58_{\pm 0.12}$ & $0.59_{\pm 0.04}$ & $0.69_{\pm 0.13}$ \\
TypiClust & $26.57_{\pm 0.25}$ & $26.23_{\pm 0.55}$ & $26.09_{\pm 0.46}$ & $0.59_{\pm 0.05}$ & $0.64_{\pm 0.47}$ & $0.79_{\pm 0.29}$ \\
\bottomrule
\end{tabularx}
\end{table}

Across all six schedule pairs evaluated on \cref{tab:app_three_schedule}, ALPS achieves a smaller schedule gap than the baseline with the highest $\mathrm{AULC}$.
On BRISC2025, even the largest difference in batch sizes (fine/coarse) does not produce the largest schedule gap, indicating that schedule sensitivity is not simply determined by the difference in acquisition frequency.
Moreover, ALPS achieves higher $\mathrm{AULC}$ than BADGE under all three BRISC2025 schedules, while TypiClust achieves slightly higher $\mathrm{AULC}$ on CIFAR-100 but with larger schedule gaps.
These results further support evaluating predictive performance and schedule consistency jointly.

The single state variant exhibits larger gaps than ALPS on all six schedule pairs.
On BRISC2025, it achieves higher $\mathrm{AULC}$ under the fine schedule ($91.70$ vs. $90.47$), but lower under the coarse schedule ($88.08$ vs. $89.93$).
This results in a fine/coarse gap of $3.80\%$, compared with $0.83\%$ for ALPS.
Thus, its advantage under frequent model updates does not transfer to the coarse schedule, suggesting that within-batch integration (\cref{app:alps_midpoint_details}) reduces sensitivity to the acquisition schedule.

Fixed equal allocation also produces larger schedule gaps on five of the six pairs, showing that keeping the allocation proportions constant does not guarantee schedule consistency.
In contrast, the budget-conditioned variant sometimes achieves smaller schedule gaps than ALPS, but its predictive performance is consistently lower on BRISC2025.
These findings suggest that learner-state conditioning and within-batch integration contribute to a favorable performance-consistency trade-off, rather than independently guaranteeing the smallest schedule gap.

\subsection{Seed Variability and Signed Schedule Differences} \label{app:seed_control}

\paragraph{Seed variability and mean-curve differences.}
A positive schedule gap can reflect both schedule dependent changes and stochastic differences between matched runs.
To examine these effects, \cref{tab:app_seed_control} compares the original $\Delta_\pi$ with within-schedule seed variability $\Delta_{\mathrm{seed}}$ and the gap between seed-averaged learning curves $\Delta_\pi^{\mathrm{curve}}$, defined in \cref{eq:seed_gap,eq:mean_curve_gap}.

\begin{table}[t]
\centering\small
\caption{\textbf{Schedule gap, seed variability, and mean-curve disagreement.} Each entry reports $\Delta_\pi/\Delta_{\mathrm{seed}}/\Delta_\pi^{\mathrm{curve}}$ in percentage points, using the same shared annotation budgets and seeds. The first is the run-level schedule gap, the second measures within-schedule seed variation, and the third compares seed-averaged learning curves. The seed control is descriptive and is not subtracted from the schedule gap.}
\label{tab:app_seed_control}
\setlength{\tabcolsep}{1.5pt}
\begin{tabularx}{\textwidth}{lCCCCC}
\toprule
Method & CIFAR-10 & CIFAR-100 & SVHN & ISIC2019 & BRISC2025 \\
\midrule
\rowcolor{highlight} ALPS & $2.02/1.40/1.69$ & $0.56/0.60/0.26$ & $3.94/2.56/3.36$ & $1.53/1.55/0.78$ & $0.83/0.89/0.49$ \\
\geo{} & $2.77/1.14/2.77$ & $0.70/0.59/0.58$ & $2.86/3.08/1.03$ & $1.58/1.61/0.64$ & $1.27/1.41/0.89$ \\
Random & $1.26/1.04/0.90$ & $0.79/0.85/0.33$ & $2.28/2.96/1.19$ & $1.09/1.34/0.85$ & $1.65/1.41/0.72$ \\
TypiClust & $3.41/1.41/3.39$ & $0.79/0.68/0.70$ & $2.11/2.45/1.64$ & $1.99/1.78/0.78$ & $2.74/1.71/2.25$ \\
CoreSet & $2.86/2.41/1.64$ & $0.97/0.81/0.64$ & $3.18/2.65/2.88$ & $3.05/2.64/2.45$ & $1.33/1.81/0.99$ \\
ProbCover & $1.02/1.13/0.58$ & $0.73/0.62/0.52$ & $1.92/2.60/1.41$ & $22.10/2.66/22.10$ & $25.49/2.31/25.49$ \\
Margin & $2.11/2.04/1.74$ & $0.65/0.91/0.31$ & $3.49/3.16/1.68$ & $4.41/2.62/3.99$ & $6.94/3.73/6.46$ \\
Entropy & $2.49/1.53/1.88$ & $1.87/1.03/1.70$ & $4.17/3.72/1.59$ & $6.14/2.44/6.11$ & $6.63/1.53/6.54$ \\
Uncertainty & $3.06/2.10/2.49$ & $1.81/1.34/1.44$ & $3.14/4.08/2.17$ & $4.07/3.54/3.24$ & $6.80/1.85/6.63$ \\
BADGE & $1.35/1.23/0.74$ & $0.52/0.64/0.22$ & $3.88/3.63/3.72$ & $2.69/2.23/2.09$ & $3.06/1.70/2.33$ \\
UHerding & $4.51/3.30/3.60$ & $4.44/0.98/4.44$ & $5.86/3.45/5.60$ & $2.55/3.68/1.29$ & $2.83/1.34/2.67$ \\
TCM & $1.20/1.32/0.90$ & $0.60/0.82/0.36$ & $3.52/2.45/3.21$ & $1.42/1.28/1.15$ & $2.55/1.79/2.23$ \\
\bottomrule
\end{tabularx}
\end{table}

As shown in \cref{tab:app_seed_control}, on the medical datasets, ALPS has schedule gaps comparable in magnitude to its seed variability ($0.83/0.89$ on BRISC2025 and $1.53/1.55$ on ISIC2019).
Its mean-curve gaps are smaller still ($0.49$ and $0.78$), indicating that part of its run-level disagreement changes direction across seeds.
In contrast, Entropy retains large mean-curve gaps on both datasets ($6.54$ and $6.11$), as does Margin ($6.46$ and $3.99$).
These differences persist after averaging over seeds, consistent with prediction-based acquisition being affected by how frequently the classifier is updated.
However, the behavior is not universal because ALPS retains a mean-curve gap of $3.36$ on SVHN, while TypiClust reaches $3.39$ on CIFAR-10.
Thus, schedule dependence also arises for feature-based selection, and low schedule sensitivity on one dataset does not imply the same behavior elsewhere.

It is important to clarify that the seed control is not a noise floor, \ie, it cannot be directly subtracted from the schedule gap. 
It compares different seeds under a fixed schedule, while $\Delta_\pi$ compares matched seeds under different schedules.
Neither their difference nor their ratio isolates a causal schedule effect, and the mean-curve gap remains subject to uncertainty from the finite number of seeds.

\paragraph{Sensitivity to the earliest budget.}
As an additional diagnostic, we notice that on BRISC2025, the large schedule gap of Entropy (\cref{tab:app_seed_control}) is concentrated at the first shared budget. Excluding that budget reduces $\Delta_\pi$ from $6.63$ to $1.89$ points, while ALPS changes from $0.83$ to $0.60$, suggesting that early acquisition decisions can contribute strongly to the schedule dependence.
These analyses show why $\Delta_\pi$ is useful as a run-level measure, while the seed control, mean-curve gap, and signed differences clarify how its values should be interpreted.

\paragraph{Direction of schedule differences.}
Since $\Delta_\pi$ discards the direction of accuracy differences, we additionally average $\mathrm{Acc}_i(M,\pi_1,B)-\mathrm{Acc}_i(M,\pi_2,B)$ over the same shared budgets and seeds.

\begin{table}[t]
\centering\small
\caption{\textbf{Signed schedule differences at shared annotation budgets.} Positive values indicate higher mean test accuracy under the fine schedule; negative values favor the coarse schedule. Entries report mean $\pm$ standard deviation of per-seed signed differences, in percentage points. The same shared budgets as $\Delta_\pi$ are used.}
\label{tab:app_signed_gap}
\setlength{\tabcolsep}{2pt}
\begin{tabularx}{\textwidth}{lCCCCC}
\toprule
Method & CIFAR-10 & CIFAR-100 & SVHN & ISIC2019 & BRISC2025 \\
\midrule
\rowcolor{highlight} ALPS & $-1.69_{\pm 1.61}$ & $+0.21_{\pm 0.54}$ & $-3.31_{\pm 1.57}$ & $-0.32_{\pm 1.65}$ & $+0.45_{\pm 0.26}$ \\
\geo{} & $-2.77_{\pm 1.31}$ & $-0.22_{\pm 0.31}$ & $-0.69_{\pm 3.04}$ & $+0.35_{\pm 0.97}$ & $+0.35_{\pm 0.70}$ \\
Random & $-0.56_{\pm 0.27}$ & $+0.15_{\pm 0.85}$ & $-0.45_{\pm 1.17}$ & $-0.74_{\pm 0.89}$ & $+0.16_{\pm 1.58}$ \\
TypiClust & $-3.39_{\pm 1.10}$ & $+0.50_{\pm 0.42}$ & $-1.26_{\pm 0.56}$ & $+0.54_{\pm 1.42}$ & $+2.25_{\pm 1.81}$ \\
CoreSet & $-1.64_{\pm 2.61}$ & $-0.13_{\pm 0.69}$ & $-2.68_{\pm 1.53}$ & $-2.45_{\pm 1.75}$ & $-0.99_{\pm 0.59}$ \\
ProbCover & $-0.34_{\pm 0.27}$ & $-0.12_{\pm 0.24}$ & $-0.71_{\pm 0.70}$ & $-22.10_{\pm 1.88}$ & $-25.49_{\pm 2.46}$ \\
Margin & $+0.69_{\pm 1.38}$ & $-0.01_{\pm 0.13}$ & $+0.68_{\pm 3.20}$ & $+3.77_{\pm 0.87}$ & $+6.46_{\pm 2.37}$ \\
Entropy & $+1.26_{\pm 1.03}$ & $-0.35_{\pm 0.96}$ & $0.00_{\pm 3.55}$ & $+6.11_{\pm 0.29}$ & $+6.54_{\pm 0.83}$ \\
Uncertainty & $+1.63_{\pm 2.33}$ & $+0.22_{\pm 1.04}$ & $+1.19_{\pm 2.53}$ & $+1.28_{\pm 1.37}$ & $+6.63_{\pm 1.03}$ \\
BADGE & $+0.38_{\pm 0.43}$ & $+0.18_{\pm 0.21}$ & $-3.72_{\pm 1.46}$ & $-1.92_{\pm 2.09}$ & $+2.27_{\pm 1.89}$ \\
UHerding & $-3.60_{\pm 4.32}$ & $-4.44_{\pm 0.46}$ & $-5.60_{\pm 1.19}$ & $+0.04_{\pm 1.67}$ & $+2.67_{\pm 0.97}$ \\
TCM & $-0.80_{\pm 0.72}$ & $-0.16_{\pm 0.62}$ & $-2.80_{\pm 1.12}$ & $+1.15_{\pm 0.61}$ & $+2.23_{\pm 1.69}$ \\
\bottomrule
\end{tabularx}
\end{table}

\cref{tab:app_signed_gap} shows that Entropy strongly favors fine schedules on BRISC2025 and ISIC2019.
In those datasets, its signed differences ($+6.54$ and $+6.11$) are nearly as large as its absolute schedule gaps ($6.63$ and $6.14$), indicating a persistent direction rather than differences that cancel across budgets.
This is consistent with uncertainty-based selection benefiting from more frequent updates of classifier predictions.
The practical consequence is visible on BRISC2025 (\cref{subsec:datasets_comparison}), where Uncertainty slightly exceeds ALPS in fine-schedule $\mathrm{AULC}$ ($90.96$ vs. $90.47$) but falls behind under the coarse schedule ($85.65$ vs. $89.93$).
In contrast, TypiClust favors coarse batches on CIFAR-10 ($-3.39$), suggesting that the size of feature-based acquisition batches also affects the coverage achieved over successive rounds.
ALPS has much smaller signed differences on the medical datasets ($+0.45$ and $-0.32$), although it favors the coarse schedule on SVHN ($-3.31$).
Thus, neither the size nor the direction of schedule dependence is universal, reinforcing the need to evaluate predictive performance and consistency jointly.

\subsection{Additional Performance and Robustness Analyses} \label{app:additional_robustness}

\paragraph{Extended annotation budgets.}
As discussed in \cref{sec:exp_schedule_sensitivity}, schedule sensitivity should be evaluated jointly with predictive performance.
However, our main experiments focus on relatively low annotation budgets (\cref{tab:app_grids} top), where acquisition methods may benefit differently from the available supervision.
To investigate whether their relative performance persists as more labels become available, we evaluate separate single schedule experiments over extended budget ranges, as defined at the bottom of \cref{tab:app_grids}.

\begin{table}[t]
\centering\small
\caption{\textbf{Predictive performance at extended annotation budgets.} $\mathrm{AULC}$ (mean $\pm$ standard deviation over three seeds) under separate single schedule experiments (\cref{tab:app_grids} bottom).}
\label{tab:app_long_budget}
\setlength{\tabcolsep}{3pt}
\begin{tabularx}{\textwidth}{lCCCC}
\toprule
Method & CIFAR-10 & CIFAR-100 & ISIC2019 & BRISC2025 \\
\midrule
\rowcolor{highlight} ALPS & $72.45_{\pm 0.04}$ & $42.44_{\pm 0.16}$ & $65.97_{\pm 0.46}$ & $96.93_{\pm 0.14}$ \\
\geo{} & $72.39_{\pm 0.41}$ & $42.57_{\pm 0.11}$ & $65.40_{\pm 0.23}$ & $96.48_{\pm 0.19}$ \\
Random & $71.56_{\pm 0.32}$ & $41.87_{\pm 0.12}$ & $64.49_{\pm 0.47}$ & $94.52_{\pm 0.26}$ \\
TypiClust & $70.53_{\pm 0.54}$ & $41.47_{\pm 0.41}$ & $64.41_{\pm 0.37}$ & $91.42_{\pm 0.19}$ \\
CoreSet & $71.79_{\pm 0.82}$ & $42.25_{\pm 0.32}$ & $63.63_{\pm 0.49}$ & $95.80_{\pm 0.23}$ \\
Margin & $72.04_{\pm 0.99}$ & $42.79_{\pm 0.29}$ & $65.65_{\pm 0.80}$ & $95.90_{\pm 0.75}$ \\
Entropy & $70.95_{\pm 0.33}$ & $40.58_{\pm 0.19}$ & $64.59_{\pm 0.54}$ & $95.72_{\pm 0.23}$ \\
Uncertainty & $70.45_{\pm 0.82}$ & $40.92_{\pm 0.54}$ & $65.87_{\pm 0.50}$ & $96.07_{\pm 0.32}$ \\
BADGE & $73.02_{\pm 0.58}$ & $42.78_{\pm 0.26}$ & $66.82_{\pm 0.72}$ & $96.53_{\pm 0.14}$ \\
UHerding & $73.15_{\pm 0.42}$ & $42.49_{\pm 0.17}$ & $65.95_{\pm 0.46}$ & $96.14_{\pm 0.27}$ \\
TCM & $73.18_{\pm 0.31}$ & $43.26_{\pm 0.11}$ & $66.31_{\pm 0.59}$ & $96.29_{\pm 0.29}$ \\
\bottomrule
\end{tabularx}
\end{table}

\cref{tab:app_long_budget} shows that ALPS outperforms TypiClust on all four datasets using extended budgets, including CIFAR-10 and CIFAR-100, where TypiClust achieves higher $\mathrm{AULC}$ in the main experiments (\cref{tab:app_results_CIFAR10,tab:app_results_CIFAR100}).
This change is consistent with the motivation for state-conditioned allocation, since representative sampling may be particularly useful when labels are scarce, while other acquisition mechanisms become more beneficial as learning progresses.
Rather than relying on a single acquisition strategy, ALPS adapts its allocation to the estimated learner state, which may help maintain its performance across different learning regimes.

Nevertheless, ALPS does not achieve the highest $\mathrm{AULC}$ on every dataset when using extended annotation budgets.
TCM achieves the highest predictive performance on CIFAR-10 and CIFAR-100, BADGE leads on ISIC2019, and ALPS leads on BRISC2025.
These results reinforce that the relative effectiveness of acquisition methods can change across evaluation regimes, supporting the use of explicitly defined budget ranges when comparing methods.
Since these experiments use single schedule protocols, they do not establish schedule consistency at larger budgets.

\paragraph{Class-balanced evaluation.}
Accuracy can hide poor performance on less frequent classes, particularly on imbalanced datasets such as ISIC2019.
To investigate whether our findings extend to a class-balanced metric, we evaluate macro-F1, which weights all classes equally, using the original shared annotation budgets.

\begin{table}[t]
\centering\small
\caption{\textbf{ISIC2019 macro-F1 results.} Values report mean $\pm$ standard deviation over three seeds. 
The values for $b^{\pi_1}$, $b^{\pi_2}$, and the ranges used for $\mathrm{AULC}^\mathrm{F1}$, and $\Delta_\pi^\mathrm{F1}$ are available in \cref{tab:app_grids}.}
\label{tab:app_macro_f1}
\setlength{\tabcolsep}{3pt}
\begin{tabularx}{\textwidth}{lCCCC}
\toprule
Method & $\mathrm{AULC}_{b^{\pi_1}}^{\mathrm{F1}}$ & $\mathrm{AULC}_{b^{\pi_2}}^{\mathrm{F1}}$ & $\mathrm{AULC}^{\mathrm{F1}}$ & $\Delta_{\pi}^{\mathrm{F1}}$ \\
\midrule
\rowcolor{highlight} ALPS & $32.30_{\pm 0.89}$ & $31.13_{\pm 0.71}$ & $31.71_{\pm 0.10}$ & $1.85_{\pm 0.60}$ \\
\geo{} & $31.83_{\pm 0.76}$ & $30.39_{\pm 1.42}$ & $31.11_{\pm 0.96}$ & $2.32_{\pm 1.04}$ \\
Random & $30.87_{\pm 0.68}$ & $31.61_{\pm 0.56}$ & $31.24_{\pm 0.42}$ & $2.04_{\pm 1.23}$ \\
TypiClust & $32.79_{\pm 0.34}$ & $30.63_{\pm 1.91}$ & $31.71_{\pm 1.09}$ & $2.51_{\pm 1.46}$ \\
CoreSet & $29.02_{\pm 1.86}$ & $31.64_{\pm 1.14}$ & $30.33_{\pm 1.16}$ & $3.18_{\pm 2.07}$ \\
Margin & $31.93_{\pm 0.75}$ & $30.56_{\pm 0.70}$ & $31.25_{\pm 0.50}$ & $2.58_{\pm 1.59}$ \\
Entropy & $32.26_{\pm 2.61}$ & $28.98_{\pm 0.94}$ & $30.62_{\pm 1.70}$ & $4.65_{\pm 0.96}$ \\
Uncertainty & $32.59_{\pm 1.27}$ & $30.57_{\pm 1.42}$ & $31.58_{\pm 1.09}$ & $4.07_{\pm 1.63}$ \\
BADGE & $28.97_{\pm 0.96}$ & $34.68_{\pm 1.25}$ & $31.83_{\pm 1.08}$ & $5.68_{\pm 0.54}$ \\
UHerding & $32.75_{\pm 2.49}$ & $32.09_{\pm 1.93}$ & $32.42_{\pm 2.20}$ & $1.68_{\pm 0.76}$ \\
TCM & $33.60_{\pm1.10}$ & $32.18_{\pm1.67}$ & $32.89_{\pm1.28}$ & $1.63_{\pm1.22}$ \\

\bottomrule
\end{tabularx}
\end{table}

\cref{tab:app_macro_f1} shows that method rankings change when considering class-balanced performance.
TCM achieves the highest mean macro-F1 $\mathrm{AULC}$ ($32.89$) and the smallest schedule gap ($1.63$), while ALPS remains competitive on both metrics ($31.71$ and $1.85$, respectively).
More importantly, the preferred method depends on the acquisition schedule.
TCM achieves the highest macro-F1 $\mathrm{AULC}$ under the fine schedule, whereas BADGE leads under the coarse schedule, despite having a substantially larger schedule gap ($5.68$ vs. $1.63$ for TCM).
This illustrates how evaluating only one schedule can lead to different conclusions about the relative effectiveness of acquisition methods.
Thus, the joint performance-consistency perspective remains informative beyond accuracy, even when the method rankings change.

\paragraph{Sensitivity to controller parameters.}
To understand whether ALPS depends on precise controller tuning, we vary the allocation threshold $\tau$, sharpening exponent $\beta$, and number of within-batch midpoint estimates around their default values.
We also measure the total-variation (TV) distance between the branch allocation of each variant and the default allocation (\ie, ALPS allocation), defined as 
\begin{equation}
 \mathrm{TV}=\frac12\sum_{k=1}^{3}|w^{\mathrm{variant}}_k-w^{\mathrm{default}}_k|,
    \label{eq:TV}
\end{equation} 
and averaged over matched acquisition rounds and seeds.
These experiments use a single schedule per dataset and therefore evaluate predictive performance rather than schedule consistency.

\begin{table}[t]
\centering\small
\caption{\textbf{Sensitivity to controller parameters.} Single coarse schedule $\mathrm{AULC}$ and allocation total variation (TV) relative to the default, reported as mean $\pm$ standard deviation over three seeds. TV averages the per-round distance between the branch allocation of each variant and the default allocation for the same seed; smaller values indicate more similar allocations.}
\label{tab:app_controller_sensitivity}
\setlength{\tabcolsep}{3pt}
\begin{tabularx}{\textwidth}{lCCCC}
\toprule
& \multicolumn{2}{c}{CIFAR-100} & \multicolumn{2}{c}{BRISC2025} \\
\cmidrule(lr){2-3}\cmidrule(lr){4-5}
Setting & $\mathrm{AULC}$ & TV & $\mathrm{AULC}$ & TV \\
\midrule
\rowcolor{highlight} Default ($\tau=0.03$, $\beta=1.4$, 5 midpoints) & $26.00_{\pm 0.25}$ & $0.000_{\pm 0.000}$ & $89.93_{\pm 0.29}$ & $0.000_{\pm 0.000}$ \\
$\tau=0.00$ & $26.14_{\pm 0.49}$ & $0.024_{\pm 0.003}$ & $89.87_{\pm 0.38}$ & $0.037_{\pm 0.008}$ \\
$\tau=0.06$ & $26.26_{\pm 0.32}$ & $0.028_{\pm 0.005}$ & $89.59_{\pm 0.23}$ & $0.025_{\pm 0.011}$ \\
$\beta=1.0$ & $25.92_{\pm 0.31}$ & $0.081_{\pm 0.003}$ & $89.96_{\pm 0.52}$ & $0.086_{\pm 0.008}$ \\
$\beta=2.0$ & $26.24_{\pm 0.47}$ & $0.090_{\pm 0.001}$ & $89.17_{\pm 0.48}$ & $0.071_{\pm 0.012}$ \\
3 midpoints & $26.04_{\pm 0.39}$ & $0.005_{\pm 0.001}$ & $89.44_{\pm 0.40}$ & $0.018_{\pm 0.007}$ \\
9 midpoints & $25.95_{\pm 0.30}$ & $0.005_{\pm 0.001}$ & $89.54_{\pm 0.47}$ & $0.019_{\pm 0.004}$ \\
\bottomrule
\end{tabularx}
\end{table}

As shown in \cref{tab:app_controller_sensitivity}, changing $\tau$ or $\beta$ modifies the branch allocations, but no configuration consistently improves $\mathrm{AULC}$ across both datasets.
This suggests that ALPS does not require precise tuning of these parameters to maintain competitive predictive performance in the evaluated settings.
Moreover, using three or nine midpoints produces allocations close to the five-midpoint default, with no consistent improvement in $\mathrm{AULC}$.
Together with the single-state ablation in \cref{app:three_schedules}, these findings suggest that integrating multiple state estimates is more important than the exact number of midpoints used.
However, these experiments do not establish that the default parameters are optimal or that their schedule consistency is preserved under parameter changes.

\section{Limitations}
\label{app:limitations}

ALPS depends on both the learner-state estimate and the acquisition branches used by the scheduler.
The scalar learner state combines geometric and predictive deficits, so a low value can result from either deficit being small even when the other remains large.
The allocation mapping is also a design choice, and our experiments do not establish that the resulting weights are optimal or that representativeness, coverage, and uncertainty correspond to distinct causal learning phases.
Similarly, the performance of ALPS depends on the quality of its underlying acquisition methods; replacing TypiClust, CoreSet, or Margin with weaker branches may reduce the benefit of adaptive allocation.
Our current formulation also assumes that these mechanisms can be represented by separate branches, whereas hybrid acquisition methods may require a different allocation scheme.
Full ALPS additionally uses validation labels to guide acquisition, although all methods use these labels for checkpoint selection and our \geo{} variant still achieves a good performance-consistency trade-off.

The main comparison considers two acquisition schedules per dataset, one classifier architecture, and three random seeds.
Additional experiments study a third schedule on two datasets and macro-F1 on ISIC2019, while the extended budget experiments use single schedules.
These results broaden the evaluation but do not establish invariance to arbitrary acquisition schedules, variable batch sizes, noisy labels, or distribution shifts.
The two medical datasets are classification benchmarks and therefore do not establish clinical utility.
The theoretical analysis is similarly limited to properties of the allocation mapping and idealized within-batch integration, and does not provide guarantees on classifier accuracy or schedule gap.

\end{document}